\documentclass{article}
\pdfoutput=1 

\usepackage{global_aliases}

\usepackage{iclr2027_conference,times}
\iclrfinalcopy 
\makeatletter
\let\iclr@addcontentsline\addcontentsline
\makeatother

\usepackage[utf8]{inputenc} 
\usepackage[T1]{fontenc}    
\usepackage{hyperref}       
\usepackage{url}            
\usepackage{booktabs}       
\usepackage{amsfonts}       
\usepackage{nicefrac}       
\usepackage{nicefrac}       
\usepackage{placeins}       
\usepackage{microtype}      
\usepackage{xcolor}         
\usepackage{colortbl,hhline} 
\usepackage{etoc}

\usepackage{tikz}
\usetikzlibrary{calc,patterns,shapes.geometric}

\usepackage[textsize=tiny]{todonotes}

\title{Improved Regret Bounds for Stochastic Contextual Bandits with General Constraints}

\author{Ahmed Ben~Yahmed \\
Criteo AI Lab, Paris, France \\
CREST, ENSAE, Institut Polytechnique de Paris, France \\
FairPlay joint team, Inria, France \\
\texttt{a.benyahmed@criteo.com}
}

\begin{document}

\etocdepthtag.toc{main} 

\maketitle

\begin{abstract}
We consider the contextual bandit problem with general constraints, in which the learner sequentially observes contexts and seeks to maximize cumulative reward subject to a broad class of feasibility requirements. We operate under a general realizability assumption, positing that the expected reward and cost functions belong to rich function classes. Prevailing approaches predominantly employ primal--dual methods, which generally yield $\tilde{\mathcal{O}}(\sqrt{T})$ bounds on both regret and cumulative constraint violation. By contrast, we develop a purely primal framework that exploits online regression oracles to estimate the reward and cost functions, and proceeds by sequentially solving approximations of the offline benchmark problem. We establish that the proposed algorithm attains logarithmic instance-dependent regret while simultaneously preserving $\tilde{\mathcal{O}}(\sqrt{T})$ guarantees on constraint violation. These results hinge on a refined analysis of the offline benchmark structure.

\end{abstract}

\section{Introduction}

Stochastic contextual bandits provide a general online learning framework for interactive decision-making in uncertain environments~\citep{Yasin,pmlr-v15-chu11a,pmlr-v70-li17c,lattimore2020bandit}. At each step of a $T$-round horizon, the learner observes a context and selects an action accordingly, receiving a payoff that depends on both the context and the chosen action through an unknown function. A central challenge is to balance \emph{exploration}, i.e., acquiring information about the unknown reward structure, with \emph{exploitation}, i.e., leveraging current knowledge to optimize performance. Numerous extensions of the bandit framework have been proposed to address practical constraints arising in real-world applications. In clinical trials, for instance, safety requirements impose strict constraints on treatment--dosage combinations in order to balance efficacy against adverse effects~\citep{SafeMAB,MohamedGhav,SafeLinearAMANI}. Budget-constrained settings give rise to \emph{knapsack bandits}, in which the learner seeks to maximize cumulative reward subject to limited resources~\citep{Knapsacks,chzhen2023small}. Fairness considerations further motivate constraints such as equitable exposure across arms~\citep{FairnessExp,Exposure} or guaranteed minimum revenue levels~\citep{yahmed2025MABConstraint}. These applications necessitate extending the classical bandit framework to incorporate reward maximization under diverse constraints.

In this work, we study stochastic contextual bandits with general constraints, accommodating a wide range of constraint structures. Rewards and costs both belong to rich function classes, and the learner seeks to maximize cumulative reward while minimizing cumulative constraint violation, relying solely on a realizability assumption and access to online regression oracles.

\section{Related Work and Contributions}
Constrained bandit problems have been studied from two main perspectives.

\paragraph{Hard constraints.}
A first line of work considers \emph{hard constraints}, under which constraint violations are strictly forbidden. This includes the extensive literature on \emph{knapsack bandits}~\citep{tranthanh2012,pmlr-v35-badanidiyuru14,Agrawal_2016,pmlr-v162-sivakumar22a,10.5555/3600270.3601669,pmlr-v206-han23b,chzhen2023small,guo2025knapsack,pmlr-v258-liu25g,deb2023thinkduelunderstandingcomplexities}, in which the constraint corresponds to the consumption of a known initial budget $B$, and the interaction terminates once the budget is exhausted, thereby ensuring zero violation. \citet{Chen_NEURIPS2024} study a related contextual decision-making framework with knapsack constraints under a different feedback structure, in which the reward and cost functions are known and depend on a random request---an external stochastic variable---and on the chosen action. Leveraging techniques from network revenue management~\citep{chen2022improvedanalysislpbasedcontrol,survey-resolving}, they employ a re-solving strategy conceptually similar to ours and provide guarantees in both full- and partial-information regimes, including beyond worst-case analyses. \emph{Conservative bandits}~\citep{10.5555/3294996.3295147,deb2025conservative,deb2025thompson} provide another instance of hard constraints, in which at each round the agent's policy must yield a reward at least as high as that of a known baseline policy. A further stream of hard-constrained bandit work assumes prior knowledge of a feasible (safe) policy and relies on optimistic--pessimistic confidence sets to guarantee zero constraint violation while achieving $\tilde{\cO}(\sqrt{T})$ regret. Representative examples include \citet{SafeLinearAMANI} and \citet{MohamedGhav}, which focus on linear reward and cost models, and their extension to nonlinear settings in~\citet{JMLR:Mohamed}.

\paragraph{Soft constraints.}
In the absence of external information---such as a known initial budget or a pre-specified safe policy/baseline---soft-constrained bandit settings allow for round-wise constraint violations and focus on the fundamental trade-off between performance and constraint satisfaction, the two central metrics in constrained bandit problems. Notably, \citet{yahmed2025MABConstraint} extend the minimum-revenue constraint framework of~\citet{pmlr-v238-baudry24a} to the contextual setting and study the resulting trade-off between performance and constraint satisfaction. \citet{SafePolytopes} propose an algorithm for safe linear bandits that learns the optimal action
\(
\argmax_{x \in \mathbb{R}^d} x^\top \theta^\star \quad \text{s.t.} \quad Ax \le b,
\)
achieving poly-logarithmic regret with $\tilde{\cO}(\sqrt{T})$ cumulative constraint violation. The constraint formulation most closely related to ours (i.e., with general functions) is studied in~\citet{slivkins2024contextualbanditspackingcovering}: assuming strict feasibility characterized by a \emph{known} Slater constant $\nu$, the authors introduce a primal--dual algorithm and establish $\tilde{\cO}(\sqrt{T}/\nu)$ bounds on both regret and constraint violation. \citet{guo_2024} remove the Slater condition, obtaining $\tilde{\cO}(T^{3/4})$ bounds for both metrics; when Slater's condition holds, their method improves to $\tilde{\cO}(\sqrt{T}/\nu^2)$ without requiring prior knowledge of $\nu$. More recently, \citet{guo_2025} consider the same setting and assumptions as~\citet{guo_2024} but combine a primal--dual approach with optimistic estimation to achieve $\tilde{\cO}(\sqrt{T})$ bounds on both regret and constraint violation, without requiring Slater's condition. Table~\ref{tab:related_comparison} summarizes and compares these results with ours under the same general constraint formulation. The settings are however not identical: the methods differ in the context space and context distribution they assume.

\paragraph{Problem-dependent guarantees.}
Instance-dependent rates beyond $\sqrt{T}$ have so far been obtained only for specific constraint structures. In the non-contextual knapsack setting, \citet{flajolet2017logarithmicregretboundsbandits} and \citet{NEURIPS2021_c3395dd4} derive logarithmic regret under non-degeneracy-type conditions on the underlying LP, the latter also characterizing the instances for which such rates are achievable, and \citet{10.5555/3600270.3601669} obtain logarithmic regret against the LP relaxation in a variant with non-monotonic resource consumption. Closest in spirit to our approach, \citet{wu2015algorithmslogarithmicsublinearregret} study contextual bandits with a budget constraint, finitely many contexts, and a known context distribution, and show that an LP-based policy re-solved with optimistic reward estimates achieves logarithmic regret outside degenerate ``boundary'' cases, where the rate falls back to $\sqrt{T}$. \citet{li2021symmetry} obtain a logarithmic bound for non-contextual bandits with several knapsacks, and \citet{Chen_NEURIPS2024} constant or logarithmic regret for contextual decision-making with \emph{known} reward and consumption functions, both when the underlying LP has a unique, non-degenerate optimal solution; the latter also show that an $\Omega(\sqrt{T})$ gap to the LP benchmark is unavoidable when this solution is degenerate. In the safe-bandit literature, \citet{SafeMAB} obtain logarithmic regret and risk for non-contextual arms under round-wise constraints. Our work extends this problem-dependent perspective to general soft constraints with rewards and costs in general function classes accessed through regression oracles: the gap $\Delta^\star$ we introduce is read directly off the geometry of the policy LP, without assuming a budget structure, unit or known costs, or linearity, and yields logarithmic regret alongside $\tilde{\cO}(\sqrt{T})$ violation. Like ours, the analyses of~\citet{li2021symmetry} and~\citet{Chen_NEURIPS2024} exploit the stability of the optimal basis of a non-degenerate LP, but for hard budgets, with an LP re-solved on the \emph{remaining} budget; \textbf{OPALP} solves one optimistic LP per round, with a static constraint and no identification phase, and attains the logarithmic and worst-case rates simultaneously (see also~\cref{sec:CBwk}).

\begin{table*}[h]
\centering
\begin{tabular}{|l|c|c|}
\hline
Reference & \makecell{Regret/Violation } & \makecell{Slater's condition free/ \\ Slater constant agnostic} \\
\hline
\cite{slivkins2024contextualbanditspackingcovering} & $\tilde{\cO}\!\left(\frac{\sqrt{T}}{\nu}\right)$, $\tilde{\cO}\!\left(\frac{\sqrt{T}}{\nu}\right)$ & \textbf{\ding{55}}, \textbf{\ding{55}} \\
\hline
\cite{guo_2024} & $\tilde{\cO}\left(T^{\frac{3}{4}}\right)$, $\tilde{\cO}\left(T^{\frac{3}{4}}\right)$ & $\checkmark$, $\checkmark$ \\
\cline{2-3}
& $\tilde{\cO}\!\left(\frac{\sqrt{T}}{\nu^{2}}\right)$, $\tilde{\cO}\!\left(\frac{\sqrt{T}}{\nu^{2}}\right)$ & \textbf{\ding{55}}, $\checkmark$ \\
\hline
\cite{guo_2025} & $\tilde{\cO}\left(\sqrt{T}\right)$, $\tilde{\cO}\left(\sqrt{T}\right)$ & $\checkmark$, $\checkmark$ \\
\hline
\rowcolor{gray!30}
\textbf{OPALP} (Ours) & $\tilde{\cO}\left(\sqrt{T}\right)$, $\tilde{\cO}\left(\sqrt{T}\right)$ & $\checkmark$, $\checkmark$ \\
\hhline{|>{\arrayrulecolor{gray!30}}->{\arrayrulecolor{black}}|-|-|}
\rowcolor{gray!30}
& $ \cO\!\left(\frac{\log T}{\Delta^\star}\right)$, $\tilde{\cO}(\sqrt{T})$ & \textbf{\ding{55}}$^{\dagger}$, $\checkmark$ \\
\hline
\end{tabular}
\vspace{1em}
\caption{Comparison with related work under general constraints. Both \textbf{OPALP} rows hold for the same algorithm, without knowledge of the Slater constant or of $\Delta^\star$. $^{\dagger}$Requires non-degeneracy, which implies Slater's condition (\cref{prop:nondegeneracy_slater}).}
\label{tab:related_comparison}
\end{table*}

\paragraph{Contributions.}
\phantomsection\label{sec:Contribution}
Existing approaches to stochastic contextual bandits with general constraints predominantly rely on primal--dual methods, yielding $\widetilde{\cO}(\sqrt{T})$ bounds for both regret and cumulative constraint violation. Differences across methods stem mainly from how Slater's condition is assumed or relaxed, and all these guarantees are worst-case. This naturally raises the following question:
\begin{center}
\emph{Is it possible to obtain instance-dependent regret bounds, beyond the $\sqrt{T}$ regime, for stochastic contextual bandits with general constraints?}
\end{center}
To the best of our knowledge, our work provides the first affirmative answer to this question, through a primal approach: under a non-degeneracy condition on the benchmark LP, which holds for almost every instance and implies Slater's condition, \textbf{OPALP} achieves $\cO(\log T/\Delta^\star)$ regret for an instance-dependent gap $\Delta^\star$; on every feasible instance, with or without Slater's condition, it retains the $\tilde{\cO}(\sqrt{T})$ bounds on regret and violation of~\citet{guo_2025}. Our main contributions are summarized as follows. We reduce the contextual bandit problem with general constraints to a linear program (LP) defined over the policy space. By exploiting the structure of this LP, we introduce a tailored notion of sub-optimality gap that identifies the optimal policy via a geometric duality between active sets and policy localization. We then propose the \textbf{OPALP} algorithm, which leverages reward and cost estimates supplied by external online regression oracles to solve a noisy approximation of the benchmark LP. Through a refined analysis of how estimation errors propagate into the localization of the optimal policy, we establish problem-dependent logarithmic regret guarantees together with $\sqrt{T}$ bounds on cumulative constraint violation. We further instantiate our approach in the celebrated contextual knapsack bandit setting. We additionally discuss the computational complexity of our method and propose strategies to mitigate it, as it proves more demanding than primal--dual approaches. Finally, we corroborate our theoretical results through several numerical experiments.

In doing so, we highlight a trade-off between improved regret guarantees and computational cost, and we fill a gap in the existing literature -- which has primarily addressed either very large contextual systems or non-contextual ones -- by establishing sharper results for the moderately large contextual regime delineated by the available computational resources.

\section{Setting}

\paragraph{Formulation.}
We study a stochastic constrained contextual bandit problem defined by the tuple $(\cC, \cA, \cR, \Psi)$, where $\cC$ denotes the context set, $\cA$ the action set, $\cR$ a class of reward functions, and $\Psi$ a class of cost functions. At each round $t \in [T]$, a context $c_t \in \cC$ is observed, drawn independently from a distribution $\cP_{\cC}$. An action $a_t \in \cA$ is then selected, after which a stochastic reward $r_t(c_t, a_t) \in [0, 1]$ and a stochastic cost $\psi_t(c_t, a_t) \in [-1, 1]$ are observed. Note that we consider a single constraint for ease of exposition, and our results are readily generalized to multiple
constraints. We assume a stochastic environment in which the arrival of contexts is i.i.d., and rewards and costs are generated from i.i.d.\ unknown distributions conditioned on the selected context--action pair. The resulting sequential interaction protocol is summarized below.

{
  \renewcommand{\thealgocf}{}
  \begin{algorithm2e}[h]
    \SetAlgorithmName{Stochastic Constrained Contextual Bandits with General Constraints}{}{}
    \caption{}
    \label{Model}
    \DontPrintSemicolon
    Initialize history $\mathcal{H}_0 \gets \emptyset$. \;
    \For{$t = 1$ \KwTo $T$}{
        Observe the context $c_t$. \;
        Select an action $a_t \in \cA$. \;
        Observe the reward $r_t(c_t, a_t)$ and the cost $\psi_t(c_t, a_t)$. \;
        Update the history $\mathcal{H}_t \gets \mathcal{H}_{t-1} \cup \{c_t, a_t, r_t(c_t, a_t), \psi_t(c_t, a_t)\}$. \;
    }
  \end{algorithm2e}
}

We further impose a standard realizability condition on the reward and cost functions~\citep{slivkins2024contextualbanditspackingcovering,pmlr-v206-han23b,guo_2024,chzhen2023small,guo_2025}.

\begin{assumption}
\phantomsection\label{Asp:mean_value_function}
There exist a mean reward function $r \in \cR$ and a mean cost function $\psi \in \Psi$ such that, for all $c \in \cC$, all $a \in \cA$, and all $t \in [T]$,
\[
r(c, a) = \mathbb{E}\!\left[r_t(c, a) \mid c, a\right],
\quad
\psi(c, a) = \mathbb{E}\!\left[\psi_t(c, a) \mid c, a\right].
\]
\end{assumption}

We denote by $\bd{r}(c)$ and $\bd{\psi}(c)$ the reward and cost vectors, respectively, over the action set $\cA$ given context $c$. In the main text, following~\citet{guo_2025}, we assume for ease of presentation that the context distribution is known; we discuss in~\cref{sec:unknown_context_distrib} that this assumption is mild and can be readily relaxed.

\vspace{-1.3em}
\paragraph{Planning problem.}
We consider a policy space $\Pi$, where each policy is defined as a mapping $\pi: \cC \to \Delta_{\cA}$ that assigns to every context $c \in \cC$ a probability distribution over the action set $\cA$. Throughout the paper, $\bd{\pi}(c)$ denotes the probability distribution vector under context $c$, and $\pi(c, a)$ represents the probability of selecting action $a$ under context $c$. The learner's objective is to design a (dynamic) policy $\pi$ that maximizes the cumulative reward while ensuring a non-positive cumulative cost:
\begin{equation}\label{eq:planning_problem}
   \max_{\pi} \; \sum_{t=1}^{T} r_{t}(c_t, a_t)
   \quad \text{s.t.} \quad
   \sum_{t=1}^{T} \psi_t(c_t, a_t) \le 0.
\end{equation}
This formulation is general enough to encompass a variety of constraints, including, for example:
\begin{itemize}
    \item[(i)] \emph{Fairness constraints}, obtained by defining $\psi_t(c, a) = \lambda_k - r_t(c, a) \indicator{a = k}$, in which case the cumulative constraint reads
    \(
    \sum_{t=1}^{T} r_t(c_t, a_t) \, \indicator{a_t = k} \geq \lambda_k T,
    \)
    thereby guaranteeing a minimum cumulative revenue of $\lambda_k T$ for each arm $k$.
    \item[(ii)] \emph{Budget or resource constraints}, obtained by setting
    \(
    \psi_t(c, a) = w_t(c, a) - \frac{B}{T},
    \)
    where $w_t(c, a)$ denotes the budget consumed by action $a$ in context $c$ at time $t$, and $B$ is the total available budget. The cumulative constraint reads $\sum_{t=1}^{T} w_t(c_t, a_t) \leq B$. If the interaction terminates once the initial budget is exhausted, this formulation recovers the classical bandits-with-knapsacks setting, studied in detail in~\cref{sec:CBwk}. Note that the standard knapsack setting~\citep{Knapsacks} involves multiple resource consumption costs subject to multiple budget constraints; as mentioned earlier, this poses no difficulty, since our approach readily generalizes to multiple constraints as discussed in~\cref{sec:extending_to_multi_constraints}.
\end{itemize}
\paragraph{Offline benchmark problem.}
To benchmark any learning strategy, we consider the offline setting in which the learner has full knowledge of the mean reward and cost functions, as well as of the context distribution (nothing is learned); this static relaxation of the planning problem~\eqref{eq:planning_problem}, with the constraint imposed in expectation, is not solved by the learner. The corresponding benchmark policy $\pi^\star$ is defined as the solution to the following optimization problem:
\begin{equation}\label{eq:oracle}
     \max_{\pi} \;
     \underset{c \, \sim \, \cP_\cC}{\lE} \!\left[ \langle \bd{\pi}(c), \bd{r}(c) \rangle \right]
     \quad \text{s.t.} \quad
     \underset{c \, \sim \, \cP_\cC}{\lE} \!\left[ \langle \bd{\pi}(c), \bd{\psi}(c) \rangle \right] \le 0.
\end{equation}
Throughout the paper, we adopt the following technical assumption, which ensures the well-posedness of our problem.
\begin{assumption}
\phantomsection\label{Asp:oracle_feasibility}
The benchmark problem~\eqref{eq:oracle} is feasible and non-degenerate.
\end{assumption}
The offline benchmark~\eqref{eq:oracle} is a linear program in the decision variable $\pi$. Explicitly, it can be written as
\begin{equation}\label{eq:fluid_lp}
\begin{aligned}
    \mathrm{LP}(r, \psi) := \max_{\pi \in \lR^{\abs{\cA} \times \abs{\cC}}} \;
     \sum_{c \in \cC} p_c \, \langle \bd{\pi}(c), \bd{r}(c) \rangle \quad
    \text{s.t.} \quad
    & \sum_{c \in \cC} p_c \, \langle \bd{\pi}(c), \bd{\psi}(c) \rangle \leq 0, \\
    & \sum_{a \in \cA} \pi(c, a) = 1, \quad \forall\, c \in \cC, \\
    & \pi(c, a) \geq 0, \quad \forall\, c \in \cC,\; \forall\, a \in \cA,
\end{aligned}
\end{equation}
where $p_c$ denotes the probability of observing context $c$ under $\cP_{\cC}$. With a slight abuse of notation, we let $\pi^\star \in \argmax \mathrm{LP}(r, \psi)$ denote the optimal benchmark policy and $v^\star = \mathrm{LP}(r, \psi)$ the corresponding optimal value. As established in Lemma~\ref{Lem:OracUpperboundsObj} (the proof is deferred to~\cref{sec:proof_lem_Orac_Obj}), the quantity $v^\star$ provides an upper bound on the optimal value of the online problem~\eqref{eq:planning_problem}.
\begin{restatable}[]{lemma}{LemOracUpperboundsObj}
\phantomsection\label{Lem:OracUpperboundsObj}
Under Assumptions~\ref{Asp:mean_value_function} and~\ref{Asp:oracle_feasibility}, let $\pi$ denote the optimal policy of problem~\eqref{eq:planning_problem}. Then,
\[
\lE \!\left[ \sum_{t=1}^T \langle \bd{\pi}(c_t), \bd{r}(c_t) \rangle \right] \leq T \, v^\star.
\]
\end{restatable}

\paragraph{Learning Problem.} \label{sec:metrics_discussion}
At each round $t$, the learner exploits the available information $\cH_{t-1}$ to select an action according to a learned policy. To assess the performance of the learner's algorithm, we consider two key metrics: the cumulative regret and the cumulative constraint violation.
\begin{definition}
\phantomsection\label{def:metrics}
The cumulative regret $\mathcal{R}_T$ and the cumulative constraint violation $\mathcal{V}_T$ are defined, respectively, as
\[
    \mathcal{R}_T := T \, v^\star - \lE \!\left[\sum_{t=1}^{T} r_t(c_t, a_t)\right],
    \qquad
    \mathcal{V}_T := \lE \!\left[\sum_{t=1}^{T} \psi_t(c_t, a_t)\right].
\]
\end{definition}
The regret measures the expected cumulative loss incurred by the learner relative to a benchmark that plays the optimal offline policy $\pi^\star$ at every round. The cumulative constraint violation quantifies the expected total cost accumulated along the learning trajectory, thereby capturing the extent to which the algorithm violates the prescribed constraint.

\paragraph{Online regression oracles.} Following~\citet{Foster_Oracl_reg,pmlr-v119-foster20a,chzhen2023small,slivkins2024contextualbanditspackingcovering,guo2025knapsack}, under the realizability assumption we further assume access to efficient reward and cost estimators, which are essential for learning.
\begin{assumption}
\label{Asp:estimation_oracl}
We have access to online regression oracles $\{\Omega_r, \Omega_\psi\}$ for the reward and cost functions, producing estimators $\hat{r}_t$ and $\check{\psi}_t$ such that, with probability at least $1 - \delta$, the event
\[
\xi := \left\{
\begin{aligned}
&\forall\, t \in [T],\ \forall\, c \in \cC,\ \forall\, a \in \cA:\\
&\quad 0 \leq \hat{r}_t(c, a) - r(c, a) \leq \varepsilon_t(c, a, \delta), \\
&\quad 0 \leq \psi(c, a) - \check{\psi}_t(c, a) \leq \varepsilon_t(c, a, \delta)
\end{aligned}
\right\}
\]
holds. Moreover, the estimation errors satisfy
\(
\sum_{t=1}^{T} \varepsilon_t(c_t, a_t, \delta)^2
= \mathcal{O}\!\left(\log\!\left(\frac{\max\{\lvert \cR \rvert, \lvert \Psi \rvert\}}{\delta}\right)\right)
\).\footnote{Following the convention in the contextual bandit literature~\citep{foster2021efficientfirstordercontextualbandits}, we focus on finite function classes, i.e., $\max\{\lvert \cR \rvert, \lvert \Psi \rvert\} < \infty$. Handling infinite classes requires more involved complexity notions, such as the eluder dimension~\citep{Eluder_russo}, which lies beyond the scope of this paper.}
\end{assumption}

This is a standard assumption in prior work: it appears in the same form in~\citet[Assumption~3.2]{guo_2025} and in closely related forms in~\citet[Assumption~2]{chzhen2023small} and~\citet[Assumption~2]{guo2025knapsack}. \citet{Foster_Oracl_reg} show that, for general function classes under a realizability assumption, weighted online regression estimators satisfy this condition; moreover, the associated error bounds can be computed efficiently via a binary search procedure. Here, ``online'' only means that the estimates are updated as data arrive; plug-in offline regression oracles~\citep{simchilevi2022bypassing,qin2026taming} are discussed in~\cref{sec:assumption_discussion}. For completeness, in~\cref{sec:assumption_discussion} we provide a theoretical justification of~\cref{Asp:estimation_oracl}. Throughout the paper, we fix $\delta = 1/T^2$.

\begin{remark}
    A detailed discussion of all assumptions---\ref{Asp:mean_value_function}, \ref{Asp:oracle_feasibility} and~\ref{Asp:estimation_oracl}---including their limitations and possible relaxations, is provided in Appendix~\ref{sec:assumption_discussion}. We reiterate that, in the main text, we restrict our attention to the case of a known context distribution and a single global constraint in order to present our contribution and technical novelty more clearly; in \cref{sec:relaxed_assumptions}, however, we show that our method extends naturally to the setting with an unknown context distribution and multiple constraints.
\end{remark}

\section{Suboptimality Characterization}
Previous primal--dual optimization approaches~\citep{slivkins2024contextualbanditspackingcovering,guo_2024,guo_2025} primarily rely on efficiently controlling a Lyapunov drift, a technique inherited from the mirror descent literature. Such methods typically yield bounds of order $\widetilde{\cO}(\sqrt{T})$. In contrast, we adopt a purely primal approach that consists of solving a carefully designed linear program at each round. A key theoretical contribution of our work is to exploit the structural properties of this LP and introduce a tailored notion of sub-optimality gap that distinguishes optimal from suboptimal policies, thereby enabling problem-dependent regret bounds.

The offline benchmark problem $\mathrm{LP}(r, \psi)$ defined in~\eqref{eq:fluid_lp} is a linear program over the policy space, constrained by the intersection of the simplex with the feasible region induced by the general constraint. For convenience, we refer to the generic constraint as \textbf{GC} and define
\(
\cJ := \{(c, a) \mid c \in \cC,\; a \in \cA\}
\)
to be the set of all context--action pairs, so that the inequality constraints of $\mathrm{LP}(r, \psi)$ are indexed by $\{\textbf{GC}\} \cup \cJ$: the index $(c, a) \in \cJ$ stands for the non-negativity constraint $\pi(c, a) \geq 0$, which is active when $\pi(c, a) = 0$, i.e., when the policy never plays action $a$ in context $c$. Our analysis rests on the classical correspondence between vertices of the feasible polytope and the sets of constraints they saturate; the relevant combinatorial objects are formalized as follows.

\begin{definition}[Candidate sets]
\label{def:candidate_sets}
A \emph{candidate set} is a subset $\cI \subseteq \{\textbf{GC}\} \cup \cJ$ of
$|\cI| = |\cC|\,(|\cA|-1)$ constraint indices defining, jointly with the
simplex equalities of~\eqref{eq:fluid_lp}, a basic index set. We denote by $\mathfrak{B}$ the (finite) family of candidate
sets, and by $\pi_\cI \in \lR^{|\cA| \times |\cC|}$ a
policy that activates $\cI$.
\end{definition}

Under~\cref{Asp:oracle_feasibility}, the optimal policy $\pi^\star$ is a non-degenerate vertex of~\eqref{eq:fluid_lp} and is therefore characterized by a \emph{unique} optimal basis $\cI^\star \in \mathfrak{B}$ of active (or binding) constraints, interpreted as follows:
\begin{itemize}
    \item[(i)] If $\textbf{GC} \in \cI^\star$, then
    \(
    \sum\limits_{c \in \cC} p_c \left\langle \bd{\pi}^\star(c), \bd{{\psi}}(c) \right\rangle = 0,
    \)
    indicating that the policy $\pi^\star$ saturates the generic constraint.

    \item[(ii)] If $(c,a) \in \cI^\star \cap \cJ$, then $\pi^\star(c,a) = 0$, indicating that the policy $\pi^\star$ never selects action $a$ in context $c$.
\end{itemize}
There is thus a geometric duality between a basic policy and the candidate set $\cI \in \mathfrak{B}$ of constraints of $\mathrm{LP}(r, \psi)$ that it saturates. Introducing the intermediate object $\cI$ allows us to recover a notion of gap analogous to that of standard multi-armed bandit problems. Specifically, we define $\Delta(\cI)$ to quantify the sub-optimality of a candidate set, i.e., the extent to which $\cI \neq \cI^\star$ within $\mathfrak{B}$. This quantity will play a central role in establishing that $\cI^\star$ can be efficiently identified by our algorithm.

\paragraph{Optimality Characterization.}
The sub-optimality of a candidate set $\cI \in \mathfrak{B}$ may arise from its infeasibility; that is, no policy may saturate the set under the true parameters. This notion is formalized in the following definition.

\begin{definition}[Infeasibility gap]
\label{def:infeasibility_gap}
For any candidate set $\cI \in \mathfrak{B}$, let
\(
s(\cI) := \min\{ s \ge 0 : \Gamma(s, \cI) \neq \emptyset \},
\)
where
{\small
\[
\Gamma(s, \cI) :=
\left\{
\pi \in \Pi :
\begin{aligned}
&\sum_{c \in \cC} p_c \, \langle \bd{\pi}(c), \bd{\psi}(c) \rangle \le s, \\
&
\sum_{c \in \cC} p_c \, \langle \bd{\pi}(c), \bd{\psi}(c) \rangle \ge -s \; \text{if }\, \textbf{GC} \in \cI, \\
&\pi(c, a) = 0 \quad \forall\, (c, a) \in \cJ \cap \cI
\end{aligned}
\right\}.
\]
}
\end{definition}

The quantity $s(\cI)$ captures the minimum slack required to render the general constraint feasible, as well as the minimum margin needed to relax its saturation while satisfying the policy sparsity prescribed by $\cJ \cap \cI$ (i.e., the set of pairs $(c, a) \in \cJ$ at which $\pi(c, a)$ is constrained to vanish). It is immediate that, if $s(\cI) = 0$, then $\Gamma(0, \cI) \neq \emptyset$, and every $\pi \in \Gamma(0, \cI)$ is feasible for the benchmark problem~\eqref{eq:oracle}. Furthermore, if $\textbf{GC} \in \cI$, then for every $\pi \in \Gamma(0, \cI)$,
\(
\sum_{c \in \cC} p_c \, \langle \bd{\pi}(c), \bd{\psi}(c) \rangle = 0
\)
.

Beyond infeasibility, we also quantify sub-optimality from a performance standpoint.

\begin{definition}[Performance gap]
\label{def:Perf_I}
For any candidate set $\cI \in \mathfrak{B}$, define
\(
f(\bd{\pi}, \bd{r}) := \mathbb{E}_{c \sim \cP_\cC} \!\left[ \langle \bd{\pi}(c), \bd{r}(c) \rangle \right].
\)
The \emph{performance sensitivity} $\cL(\cI)$ is given by
\[
\begin{aligned}
\cL(\cI) := \min \Bigl\{
\cL \ge 0 \;:\;\; & \forall\, s(\cI) \le s_1 < s_2, \\
& \max_{\pi \in \Gamma(s_2, \cI)} f(\bd{\pi}, \bd{r})
- \max_{\pi \in \Gamma(s_1, \cI)} f(\bd{\pi}, \bd{r})
\le \cL\,(s_2 - s_1)
\Bigr\},
\end{aligned}
\]
and the \emph{performance gap} is defined as
\(
\rho(\cI) := \frac{v^\star - \max_{\pi \in \Gamma(s(\cI), \cI)} f(\bd{\pi}, \bd{r})}{1 + \cL(\cI)}.
\)
\end{definition}

The performance sensitivity $\cL(\cI)$ quantifies how much the performance is affected by a relaxation of the constraint for a given set $\cI$.~\cref{Prop:L(I)} in~\cref{sec:proof_of_suboptimality_gap_Delta} establishes that $\cL(\cI)$ is finite for every candidate $\cI \in \mathfrak{B}$. It is the shadow price of the constraint in the program restricted to $\cI$ and admits an explicit bound (\cref{prop:explicit_L}): $\cL(\cI) = 0$ if $\textbf{GC} \notin \cI$; otherwise, $\cI$ leaves one context $c$ with two actions $a, a'$ not forced to zero, and $\cL(\cI) \leq \abs{r(c, a) - r(c, a')} / \abs{\psi(c, a) - \psi(c, a')}$, their reward-to-cost exchange rate. The quantity $\rho(\cI)$ measures the gap between the optimal value $v^\star$ and the maximum performance attainable over policies in $\Gamma(s(\cI), \cI)$. The denominator of $\rho(\cI)$ acts as a scaling factor that reflects the geometry of the candidate set $\cI$ via the problem's sensitivity to perturbations and plays a technical role in the subsequent analysis. Combining feasibility and performance considerations, we define the overall sub-optimality gap as follows.

\begin{definition}[\textbf{Sub-optimality Gap}]
\label{def:suboptimality_gap}
For a candidate set $\cI \in \mathfrak{B}$, the \emph{sub-optimality gap} is defined as
\(
\Delta(\cI) := \max\bigl( s(\cI),\, \rho(\cI) \bigr),
\)
with the corresponding worst-case sub-optimality given by
\(
\Delta^\star := \min_{\cI \in \mathfrak{B} :\, \cI \neq \cI^\star} \Delta(\cI).
\)
\end{definition}
Since the family $\mathfrak{B}$ is finite, $\Delta^\star$ is well defined.
This characterization enables us to distinguish the optimal basis from all suboptimal ones.~\cref{lem:subotimality_characterisation} formalizes this, showing that $\Delta(\cI)$ plays a role analogous to the gap in classical multi-armed bandit problems; the proof is provided in~\cref{sec:proof_of_suboptimality_gap_Delta}.

\vspace{0.3em}
\begin{restatable}[\textbf{Suboptimality Characterization}]{lemma}{LemDeltaGap}
\label{lem:subotimality_characterisation}
Under~\cref{Asp:oracle_feasibility},
\(
\Delta(\cI^\star) = 0, \, \text{and} \, \Delta^\star > 0.
\)
\end{restatable}

\begin{example}\label{egs:toy_example}
We provide a simple constrained toy example to illustrate these notions. We consider a single context (suppressing the dependence on $c$) and two arms with rewards and costs: $r_1 = a_1$, $\psi_1 = b$ and $r_2 = a_2$, $\psi_2 = -b$, where $a_1 > a_2$ and $b \in (0, 1]$. The offline problem reads
\begin{align*}
\max_{\pi \in \lR^2} \quad & a_1 \pi_1 + a_2 \pi_2 \\
\text{s.t.} \quad
& (1):\; b \pi_1 - b \pi_2 \leq 0, \quad (2):\; \pi_1 + \pi_2 = 1, \quad
(3):\; \pi_1 \geq 0, \quad (4):\; \pi_2 \geq 0.
\end{align*}
Here $|\cC|\,(|\cA|-1) = 1$, so candidate sets are singletons:
$\mathfrak{B} = \{\cI_1, \cI_2, \cI_3\}$ with $\cI_1 = \{(1)\}$,
$\cI_2 = \{(3)\}$, and $\cI_3 = \{(4)\}$, and enforcing the simplex
equality~(2) together with any single constraint among (1), (3), (4) at
equality pins down a unique point, namely $\pi_{\cI_1} = (1/2, 1/2)$,
$\pi_{\cI_2} = (0, 1)$, and $\pi_{\cI_3} = (1, 0)$.
The optimal policy is $\pi^\star = (1/2, 1/2)$, with $\cI^\star = \cI_1$ and
$v^\star = (a_1 + a_2)/2$.
\begin{itemize}
    \item For $\cI_2$, we have $\Gamma(s, \cI_2) = \{\pi : b\pi_1 - b\pi_2 \leq s,\; \pi_1 = 0,\; \pi_1 + \pi_2 = 1\}$. Clearly, $s(\cI_2) = 0$ and the only feasible policy is $\pi = (0, 1)$, yielding $\cL(\cI_2) = 0$. Hence $\rho(\cI_2) = \frac{(a_1 + a_2)/2 - a_2}{1 + 0} = (a_1 - a_2)/2$ and $\Delta(\cI_2) = \max\bigl(0,\, (a_1 - a_2)/2\bigr) = (a_1 - a_2)/2$, reflecting performance suboptimality.
    \item For $\cI_3$, we have $\Gamma(s, \cI_3) = \{\pi : b\pi_1 - b\pi_2 \leq s,\; \pi_2 = 0,\; \pi_1 + \pi_2 = 1\}$. Clearly, $s(\cI_3) = b$ and the only feasible policy is $\pi = (1, 0)$, yielding $\cL(\cI_3) = 0$. Hence $\rho(\cI_3) = \frac{(a_1 + a_2)/2 - a_1}{1 + 0} = (a_2 - a_1)/2 < 0$ and $\Delta(\cI_3) = \max\bigl(b,\, (a_2 - a_1)/2\bigr) = b$, reflecting infeasibility.
\end{itemize}
Therefore, $\Delta^\star = \min\bigl( \Delta(\cI_2),\, \Delta(\cI_3) \bigr) = \min\bigl( (a_1 - a_2)/2,\, b \bigr)$ captures both performance and infeasibility effects. As either the performance gap $a_1 - a_2$ or the infeasibility gap $b$ shrinks, $\Delta^\star \to 0$, making it inherently difficult to distinguish optimal from suboptimal active sets. In this regime, logarithmic regret can no longer be expected, and the problem transitions from a problem-dependent (logarithmic) regime to a worst-case regime.
\end{example}

\section{Algorithm and Theoretical Results}

In contrast to prior work~\citep{slivkins2024contextualbanditspackingcovering,guo_2024,guo_2025}, which relies on primal--dual methods, our approach is purely primal, solving at each round an approximation of the benchmark problem~\eqref{eq:oracle}.

{
  \renewcommand{\thealgocf}{}
  \begin{algorithm2e}[]
    \SetAlgorithmName{OPALP}{}{}
    \caption{\underline{OP}timistic \underline{A}pproximation of \underline{L}inear \underline{P}rogramming}
    \label{Model}
    \DontPrintSemicolon
    \textbf{Inputs:} Action set $\cA$, context set $\cC$, distribution $\cP_\cC$. \\
    \For{$t = 1$ \KwTo $T$}{
        Observe context $c_t$.\;
        \textbf{Estimation:} Construct estimators $ \{\hat{r}_t, \check{\psi}_t\}$ from the learning oracles $\{\Omega_r, \Omega_\psi\}$.\;
        \textbf{Policy Optimization:} Compute the policy $\pi_t$ as follows:
    \begin{equation}
    \begin{aligned}\label{eq:optimistic-LP}
        \pi_t
        &= \argmax \; LP(\hat{r}_t, \check{\psi}_t).
    \end{aligned}
    \end{equation}

        \textbf{Sampling:} Play an arm $a_t \sim \bd{\pi}_t(c_t)$.\;
        \textbf{Feedback Observation:} Observe reward $r_t(c_t, a_t)$ and cost $\psi_t(c_t, a_t)$.\;
        \textbf{History Update:} $\mathcal{H}_t \leftarrow \mathcal{H}_{t-1} \cup \{c_t, a_t, r_t(c_t, a_t), \psi_t(c_t, a_t)\}$.\;
    }
  \end{algorithm2e}
}
Upon observing a context $c_t$ and leveraging the estimators $\{\hat{r}_t, \check{\psi}_t\}$ provided by the estimation procedure (see~\cref{Asp:estimation_oracl}), the \textbf{OPALP} algorithm constructs and solves a linear program~\eqref{eq:optimistic-LP} that approximates the offline benchmark problem~\eqref{eq:oracle}. This approximation is \emph{optimistic} in nature, employing an optimistic reward estimator together with a cost estimator that makes the constraint easier to satisfy. The resulting policy is then used to select the action $a_t$. Finally, the history is updated with the new observations, which are subsequently leveraged by the estimation procedure in future rounds. Because the algorithm relies on estimated quantities, it is essential to verify that the linear program~\eqref{eq:optimistic-LP}, which forms its algorithmic core, remains feasible. This property is established in the following lemma, proved in~\cref{sec:Proof_of_Lemma~_feasible_approx_LP}.

\begin{restatable}[]{lemma}{lemFeasibleApproxLP}
\label{lem:feasible_approx_LP}
Under Assumptions~\ref{Asp:mean_value_function}, \ref{Asp:oracle_feasibility}, and~\ref{Asp:estimation_oracl}, with probability at least $1 - \delta$, the optimistic linear program in~\eqref{eq:optimistic-LP} is feasible for all $t \in [T]$.
\end{restatable}

With the above in hand, we now evaluate the performance of Algorithm \textbf{OPALP} in terms of regret and constraint violation. The result is stated in the following theorem, whose proof is deferred to~\cref{sec:OPALP_Theoretical_Guarantees_Proof}.

\begin{restatable}[]{theorem}{ThmOPALPPerf}
\label{Thm:OPALP-Perf}
Under Assumptions~\ref{Asp:mean_value_function}, \ref{Asp:oracle_feasibility}, and~\ref{Asp:estimation_oracl}, the regret and cumulative constraint violation of \textbf{OPALP} satisfy
\begin{align*}
    \cR_T = \cO\!\left(\min\!\left\{\frac{\log(T)}{\Delta^\star},\ \sqrt{T\log(T)}\right\}\right),
    \quad
    \cV_T = \tilde{\cO}\!\left(\sqrt{T}\right).
\end{align*}
In particular, \textbf{OPALP} attains logarithmic regret $\cO\!\big(\log(T)/\Delta^\star\big)$ whenever the gap $\Delta^\star$ is bounded away from zero, while never exceeding the previous work rate $\tilde{\cO}(\sqrt{T})$, irrespective of $\Delta^\star$. Moreover, the worst-case bounds $\cR_T = \cO\big(\sqrt{T\log(T)}\big)$ and $\cV_T = \tilde{\cO}\big(\sqrt{T}\big)$ only require Assumptions~\ref{Asp:mean_value_function} and~\ref{Asp:estimation_oracl} and the feasibility of the benchmark problem~\eqref{eq:oracle}: neither non-degeneracy nor Slater's condition is needed.
\end{restatable}

As shown in~\cref{Thm:OPALP-Perf}, the cumulative constraint violation of our algorithm scales as $\widetilde{\cO}(\sqrt{T})$, matching the best-known rates in prior work~\citep{guo_2025}. The primary contribution lies instead in the regret analysis: to the best of our knowledge, this is the first work to establish problem-dependent regret bounds for stochastic contextual bandits with general constraints. The primal approach adopted by \textbf{OPALP} enables the introduction of a tailored gap parameter $\Delta^\star$, which characterizes the optimal active set $\cI^\star$. In practice, \textbf{OPALP} solves an approximation of the benchmark problem based on estimated rewards and costs; consequently, estimation errors may give rise to two issues: (i) the algorithm may activate an incorrect set, that is, $\cI_t \neq \cI^\star$; and (ii) even when the correct set is activated, that is, $\cI_t = \cI^\star$, the resulting policy is computed from the estimated problem and may therefore still incur regret. Notably, \textbf{OPALP} addresses both issues effectively: we show that the event $I_t \neq I^\star$ occurs only when the global
estimation error (defined in~\cref{def:global_error}) exceeds $\Delta^\star$ (see~\cref{prop:OPALP_Delta_star_and_error}), and that the cumulative regret contribution of such rounds
is at most $\cO\!\big(\log(T)/\Delta^\star\big)$; whenever $\cI_t = \cI^\star$, we establish that the per-round regret vanishes (see~\cref{prop:IeqIstarNoregret}).

Two remarks complete this picture. First, the inverse dependence on the gap cannot be removed in general: with a single context and a constraint that never binds ($\psi \equiv -1$), $\Delta^\star$ is exactly the minimal reward gap of a multi-armed bandit, for which a regret of order $\log(T)/\Delta^\star$ is unavoidable for any consistent algorithm~\citep{lai1985asymptotically}; we do not claim that $\Delta^\star$ is the sharpest instance-dependent quantity. Second, the violation bound does not rely on cancellations: the stronger metric $\lE\big[\big(\sum_{t} \psi_t(c_t, a_t)\big)_{+}\big]$ is also $\tilde{\cO}(\sqrt{T})$ (\cref{prop:stronger_violation}).

A natural question is why the active-set characterization based on $\Delta^\star$ does not also lead to improved rates for the constraint violation. The reason lies in the use of optimistic estimates in~\cref{Asp:estimation_oracl}. Whenever \textbf{OPALP} saturates the optimal active set $\cI^\star$, the resulting policy $\pi_t$ may intentionally relax the constraint, estimated in a lower-confidence-bound fashion that is inherently easier to satisfy than the true constraint, in order to achieve no round-wise regret and thus stronger performance guarantees. Equivalently, $\pi_t$ belongs to the class of policies that saturate $\cI^\star$ while improving reward at the expense of constraint satisfaction. Consequently, under the estimation framework of~\cref{Asp:estimation_oracl}, refined problem-dependent guarantees for the constraint violation cannot be expected. One might instead consider pessimistic cost estimates of the form
\(
0 \le \hat{\psi}_t(c, a) - \psi(c, a) \le \varepsilon_t(c, a, \delta).
\)
Such conservative estimates would place greater emphasis on constraint satisfaction. However, this approach raises fundamental difficulties. First, without additional strong assumptions, there is no guarantee that the approximate problem $\mathrm{LP}(\hat{r}_t, \hat{\psi}_t)$ remains feasible; in particular, an analogue of~\cref{lem:feasible_approx_LP} cannot be established in general. Second, even when feasibility holds, there is no guarantee that the optimal policy $\pi^\star$ belongs to the plausibly safe set: if $\pi^\star$ saturates the global constraint \textbf{GC}, pessimistic cost estimates may incorrectly deem it infeasible and exclude it from consideration.

\paragraph{Lazy-OPALP:} as shown in~\eqref{eq:optimistic-LP}, \textbf{OPALP} repeatedly solves a linear program, which is more computationally demanding than the gradient-based updates used by primal--dual methods~\citep{guo_2025}. While the latter are more efficient computationally, they typically offer weaker theoretical guarantees, resulting in a trade-off between regret performance and runtime. The appropriate choice therefore depends on the priorities of the application. To reduce computational cost, a lazy update scheme can be used (as in~\cite{Yasin}): the linear program is solved only when estimation errors change significantly, and the current policy is reused otherwise. This limits the number of LP solves to logarithmic in~$T$, while preserving the original guarantees up to constant factors. Implementation details of \textbf{Lazy-OPALP}, and its theoretical justification are provided in~\cref{sec:saving_computation}.

\section{OPALP and Contextual Bandits with Knapsacks (CBwK)}
\phantomsection\label{sec:CBwk}
For budget or resource constraints, it may be appealing from a practitioner's perspective to enforce the budget strictly, as in the CBwK paradigm---that is, without allowing any overconsumption. To align with the CBwK setting, we define $\psi_t(c, a) = w_t(c, a) - b$,
where $w_t(c, a) \in [0,1]$ denotes the random budget consumption of action
$a$ in context $c$ at time $t$ (so that $\psi_t \in [-1,1]$, consistently
with the setting of Section~3), and $b = B/T \in (0,1]$, with $B$ the total
initial budget. Once the cumulative consumption exceeds $B$ at some stopping time $\tau$, the interaction is terminated. As a result, the total budget constraint is always satisfied and the constraint violation is identically zero, i.e., $\cV_T^{\mathrm{CBwK}} \equiv 0$. The corresponding regret is defined as
\(
\cR_T^{\mathrm{CBwK}} := \lE \!\left[ \sum_{t=1}^{\tau} \bigl( v^\star - r(c_t, a_t) \bigr) + (T - \tau)\, v^\star \right],
\)
where $v^\star$ denotes the optimal value in the standard CBwK setting (see~\citet{agrawal2016linearcontextualbanditsknapsacks}). This naturally raises the question: what regret guarantees can still be established for \textbf{OPALP} in this setting, where the interaction terminates once the budget is exhausted? The answer is provided by~\cref{thm:OPALP_perf_CBwK}, whose proof is deferred to~\cref{sec:OPALP_perf_CBwK_proof}.

\begin{restatable}[]{corollary}{ThmOPALPCBwK}
\label{thm:OPALP_perf_CBwK}
Under~\cref{Asp:mean_value_function,Asp:oracle_feasibility,Asp:estimation_oracl}, within the CBwK framework, \textbf{OPALP} achieves
\[
\cR_T^{\mathrm{CBwK}} = \widetilde{\cO}\!\left( \left(1 + \frac{v^\star}{b}\right) \sqrt{T} \right).
\]
\end{restatable}

The resulting regret bound mirrors the guarantee established
in~\citet{agrawal2016linearcontextualbanditsknapsacks} and is meaningful in the regime
$B = \Omega(v^\star \sqrt{T})$. Note that the standard knapsack setting~\citep{Knapsacks} involves multiple resource consumption costs subject to multiple budget constraints; this poses no difficulty, since our approach readily generalizes to multiple constraints.

The $\sqrt{T}$ rate of~\cref{thm:OPALP_perf_CBwK} comes only from early stopping under a \emph{static} constraint: the regret accumulated before the budget is exhausted is still $\cO\big(\min\{\log(T)/\Delta^\star,\, \sqrt{T\log(T)}\}\big)$. Whether instance-dependent rates are achievable under hard budgets with unknown costs in general function classes is, to our knowledge, open; see the discussion in~\cref{sec:OPALP_perf_CBwK_proof}.

\section{Experiments}
To corroborate our theoretical results, we conduct several numerical experiments. Owing to space constraints, the detailed experimental setup and results are deferred to~\cref{sec:XP_details}. First, to confirm the theoretical bounds and the claimed improvement over prior work, we benchmark \textbf{OPALP} against three primal--dual baselines, \textbf{Optimistic}$^{3}$~\citep{guo_2025}, \textbf{LOE2D}~\citep{guo_2024}, and \textbf{LagrangeCBwLC}~\citep{slivkins2024contextualbanditspackingcovering}, on synthetic data, and against \textbf{Optimistic}$^{3}$ on a real-world dataset (\cref{sec:VSexp3}). Second, to better understand the sub-optimality gap $\Delta^\star$, we evaluate the regret on a sequence of instances with decreasing $\Delta^\star$ (\cref{sec:deltastar}). Third, to illustrate that the known-context-distribution assumption is not necessary, we compare \textbf{OPALP} with a variant that estimates the context distribution from data (\cref{sec:unknownpc}). Fourth, to evaluate the computational burden of \textbf{OPALP} relative to \textbf{Optimistic}$^{3}$, we measure their average per-round runtimes on instances of increasing size, and verify that \textbf{Lazy-OPALP} matches the empirical performance of \textbf{OPALP} at a reduced computational cost (\cref{sec:XPcomput}; larger instances and real data in~\cref{sec:XPcomput_additional}). Finally, to validate our CBwK result, we benchmark \textbf{OPALP} against the method of~\citet{agrawal2016linearcontextualbanditsknapsacks} (\cref{sec:xbCBwk}).

\section*{Conclusion}

In this paper, we study stochastic constrained contextual bandits with general reward and cost function classes, thereby capturing a broad range of practical problems. We propose the \textbf{OPALP} algorithm, which leverages reward and cost estimates supplied by external online regression oracles to solve a noisy approximation of the benchmark LP and significantly improves the theoretical guarantees by achieving logarithmic, problem-dependent regret on non-degenerate instances, while retaining the Slater-free worst-case rates otherwise. This improvement stems from a refined analysis exploiting the structure of the problem, together with a geometric duality between the optimal solution of the associated linear program and its active set. We further corroborate our theoretical results through several numerical experiments.

In doing so, we highlight a trade-off between improved theoretical guarantees (our method) and lighter computational overhead (prior primal--dual approaches), the choice between which is left to the practitioner depending on their priorities and available computational resources.

\newpage
\section*{AI use statement}
In this work, we used generative AI tools to edit the manuscript for readability and to check spelling, grammar, and the consistency of notation and citations. We have not used generative AI tools to develop theoretical models or conceptual frameworks, formulate mathematical claims, provide ingredients for or write proofs, propose or refine hypotheses, design or provide feedback on the methodology or experiments, implement methods, or interpret results; the remaining tasks with required disclosure (generating synthetic data, translation, dataset cleaning, and qualitative data analysis) are not applicable to this work. We have reviewed all AI-assisted work: every suggested edit was checked by the authors against the original text and the mathematical content. We take responsibility for the final content of this work, including text, claims, or artifacts produced with the aid of generative AI.

\section*{Reproducibility Statement}
This work is primarily theoretical. All assumptions required to derive our results are precisely stated and discussed in the main text (\cref{Asp:mean_value_function,Asp:oracle_feasibility,Asp:estimation_oracl}), and are further examined in \cref{sec:assumption_discussion,sec:relaxed_assumptions}. Proof sketches are provided in the main text, and complete proofs are included in the appendices. The full protocol of the simulations (instance, parameters, number of replications) is specified in~\cref{sec:XP_details}.

\bibliography{Library}

\begin{thebibliography}{54}
\providecommand{\natexlab}[1]{#1}
\providecommand{\url}[1]{\texttt{#1}}
\expandafter\ifx\csname urlstyle\endcsname\relax
  \providecommand{\doi}[1]{doi: #1}\else
  \providecommand{\doi}{doi: \begingroup \urlstyle{rm}\Url}\fi

\bibitem[Abbasi-Yadkori et~al.(2011)Abbasi-Yadkori, Pal, and Szepesvari]{Yasin}
Yasin Abbasi-Yadkori, David Pal, and Csaba Szepesvari.
\newblock Online least squares estimation with self-normalized processes: An
  application to bandit problems, 2011.

\bibitem[Agrawal \& Devanur(2016)Agrawal and
  Devanur]{agrawal2016linearcontextualbanditsknapsacks}
Shipra Agrawal and Nikhil~R. Devanur.
\newblock Linear contextual bandits with knapsacks, 2016.
\newblock URL \url{https://arxiv.org/abs/1507.06738}.

\bibitem[Agrawal et~al.(2016)Agrawal, Devanur, and Li]{Agrawal_2016}
Shipra Agrawal, Nikhil~R. Devanur, and Lihong Li.
\newblock An efficient algorithm for contextual bandits with knapsacks, and an
  extension to concave objectives.
\newblock In Vitaly Feldman, Alexander Rakhlin, and Ohad Shamir (eds.),
  \emph{29th Annual Conference on Learning Theory}, volume~49 of
  \emph{Proceedings of Machine Learning Research}, pp.\  4--18, Columbia
  University, New York, New York, USA, 23--26 Jun 2016. PMLR.
\newblock URL \url{https://proceedings.mlr.press/v49/agrawal16.html}.

\bibitem[Amani et~al.(2019)Amani, Alizadeh, and Thrampoulidis]{SafeLinearAMANI}
Sanae Amani, Mahnoosh Alizadeh, and Christos Thrampoulidis.
\newblock Linear stochastic bandits under safety constraints.
\newblock In H.~Wallach, H.~Larochelle, A.~Beygelzimer, F.~d\textquotesingle
  Alch\'{e}-Buc, E.~Fox, and R.~Garnett (eds.), \emph{Advances in Neural
  Information Processing Systems}, volume~32. Curran Associates, Inc., 2019.
\newblock URL
  \url{https://proceedings.neurips.cc/paper_files/paper/2019/file/09a8a8976abcdfdee15128b4cc02f33a-Paper.pdf}.

\bibitem[Badanidiyuru et~al.(2014)Badanidiyuru, Langford, and
  Slivkins]{pmlr-v35-badanidiyuru14}
Ashwinkumar Badanidiyuru, John Langford, and Aleksandrs Slivkins.
\newblock Resourceful contextual bandits.
\newblock In Maria~Florina Balcan, Vitaly Feldman, and Csaba Szepesvári
  (eds.), \emph{Proceedings of The 27th Conference on Learning Theory},
  volume~35 of \emph{Proceedings of Machine Learning Research}, pp.\
  1109--1134, Barcelona, Spain, 13--15 Jun 2014. PMLR.
\newblock URL \url{https://proceedings.mlr.press/v35/badanidiyuru14.html}.

\bibitem[Badanidiyuru et~al.(2018)Badanidiyuru, Kleinberg, and
  Slivkins]{Knapsacks}
Ashwinkumar Badanidiyuru, Robert Kleinberg, and Aleksandrs Slivkins.
\newblock Bandits with knapsacks.
\newblock \emph{J. ACM}, 65\penalty0 (3), March 2018.
\newblock ISSN 0004-5411.
\newblock \doi{10.1145/3164539}.
\newblock URL \url{https://doi.org/10.1145/3164539}.

\bibitem[Balseiro et~al.(2024)Balseiro, Besbes, and Pizarro]{survey-resolving}
Santiago~R. Balseiro, Omar Besbes, and Dana Pizarro.
\newblock Survey of dynamic resource-constrained reward collection problems:
  Unified model and analysis.
\newblock \emph{Operations Research}, 72\penalty0 (5):\penalty0 2168--2189,
  September 2024.
\newblock \doi{10.1287/opre.2023.2441}.
\newblock URL
  \url{https://ideas.repec.org/a/inm/oropre/v72y2024i5p2168-2189.html}.

\bibitem[Baudry et~al.(2024)Baudry, Merlis, Benjamin~Molina, Richard, and
  Perchet]{pmlr-v238-baudry24a}
Dorian Baudry, Nadav Merlis, Mathieu Benjamin~Molina, Hugo Richard, and Vianney
  Perchet.
\newblock Multi-armed bandits with guaranteed revenue per arm.
\newblock In Sanjoy Dasgupta, Stephan Mandt, and Yingzhen Li (eds.),
  \emph{Proceedings of The 27th International Conference on Artificial
  Intelligence and Statistics}, volume 238 of \emph{Proceedings of Machine
  Learning Research}, pp.\  379--387. PMLR, 02--04 May 2024.
\newblock URL \url{https://proceedings.mlr.press/v238/baudry24a.html}.

\bibitem[Ben~Yahmed et~al.(2026)Ben~Yahmed, Ferchichi, Abeille, and
  Perchet]{yahmed2025MABConstraint}
Ahmed Ben~Yahmed, Hafedh~El Ferchichi, Marc Abeille, and Vianney Perchet.
\newblock Contextual multi-armed bandits with minimum aggregated revenue
  constraints.
\newblock In \emph{The Fourteenth International Conference on Learning
  Representations}, 2026.
\newblock URL \url{https://openreview.net/forum?id=qbhPULMkuQ}.

\bibitem[Bertsimas \& Tsitsiklis(1997)Bertsimas and
  Tsitsiklis]{bertsimas1997introduction}
Dimitris Bertsimas and John~N. Tsitsiklis.
\newblock \emph{Introduction to Linear Optimization}.
\newblock Athena Scientific, Belmont, MA, 1997.

\bibitem[Chen et~al.(2022{\natexlab{a}})Chen, Li, and
  Ye]{chen2022improvedanalysislpbasedcontrol}
Guanting Chen, Xiaocheng Li, and Yinyu Ye.
\newblock An improved analysis of lp-based control for revenue management,
  2022{\natexlab{a}}.
\newblock URL \url{https://arxiv.org/abs/2101.11092}.

\bibitem[Chen et~al.(2022{\natexlab{b}})Chen, Gangrade, and Saligrama]{SafeMAB}
Tianrui Chen, Aditya Gangrade, and Venkatesh Saligrama.
\newblock Strategies for safe multi-armed bandits with logarithmic regret and
  risk.
\newblock In Kamalika Chaudhuri, Stefanie Jegelka, Le~Song, Csaba Szepesvari,
  Gang Niu, and Sivan Sabato (eds.), \emph{Proceedings of the 39th
  International Conference on Machine Learning}, volume 162 of
  \emph{Proceedings of Machine Learning Research}, pp.\  3123--3148. PMLR,
  17--23 Jul 2022{\natexlab{b}}.
\newblock URL \url{https://proceedings.mlr.press/v162/chen22e.html}.

\bibitem[Chen et~al.(2024)Chen, Ai, Yang, Pan, Wang, and
  Deng]{Chen_NEURIPS2024}
Zhaohua Chen, Rui Ai, Mingwei Yang, Yuqi Pan, Chang Wang, and Xiaotie Deng.
\newblock Contextual decision-making with knapsacks beyond the worst case.
\newblock In A.~Globerson, L.~Mackey, D.~Belgrave, A.~Fan, U.~Paquet,
  J.~Tomczak, and C.~Zhang (eds.), \emph{Advances in Neural Information
  Processing Systems}, volume~37, pp.\  88147--88193. Curran Associates, Inc.,
  2024.
\newblock \doi{10.52202/079017-2798}.
\newblock URL
  \url{https://proceedings.neurips.cc/paper_files/paper/2024/file/a0e1c2c40fc245b5fe7251ea33fbb045-Paper-Conference.pdf}.

\bibitem[Chu et~al.(2011)Chu, Li, Reyzin, and Schapire]{pmlr-v15-chu11a}
Wei Chu, Lihong Li, Lev Reyzin, and Robert Schapire.
\newblock Contextual bandits with linear payoff functions.
\newblock In Geoffrey Gordon, David Dunson, and Miroslav Dudík (eds.),
  \emph{Proceedings of the Fourteenth International Conference on Artificial
  Intelligence and Statistics}, volume~15 of \emph{Proceedings of Machine
  Learning Research}, pp.\  208--214, Fort Lauderdale, FL, USA, 11--13 Apr
  2011. PMLR.
\newblock URL \url{https://proceedings.mlr.press/v15/chu11a.html}.

\bibitem[Chzhen et~al.(2023)Chzhen, Giraud, LI, and Stoltz]{chzhen2023small}
Evgenii~E Chzhen, Christophe Giraud, Zhen LI, and Gilles Stoltz.
\newblock Small total-cost constraints in contextual bandits with knapsacks,
  with application to fairness.
\newblock In \emph{Thirty-seventh Conference on Neural Information Processing
  Systems}, 2023.
\newblock URL \url{https://openreview.net/forum?id=uZvG0HLkOB}.

\bibitem[Croissant et~al.(2023)Croissant, Abeille, and
  Bouchard]{croissant2023nearcontinuoustimereinforcementlearning}
Lorenzo Croissant, Marc Abeille, and Bruno Bouchard.
\newblock Near-continuous time reinforcement learning for continuous
  state-action spaces, 2023.
\newblock URL \url{https://arxiv.org/abs/2309.02815}.

\bibitem[Deb \& Saha(2023)Deb and
  Saha]{deb2023thinkduelunderstandingcomplexities}
Rohan Deb and Aadirupa Saha.
\newblock Think before you duel: Understanding complexities of preference
  learning under constrained resources, 2023.
\newblock URL \url{https://arxiv.org/abs/2312.17229}.

\bibitem[Deb et~al.(2025{\natexlab{a}})Deb, Ghavamzadeh, and
  Banerjee]{deb2025conservative}
Rohan Deb, Mohammad Ghavamzadeh, and Arindam Banerjee.
\newblock Conservative contextual bandits: Beyond linear representations.
\newblock In \emph{The Thirteenth International Conference on Learning
  Representations}, 2025{\natexlab{a}}.
\newblock URL \url{https://openreview.net/forum?id=SThJXvucjQ}.

\bibitem[Deb et~al.(2025{\natexlab{b}})Deb, Ghavamzadeh, and
  Banerjee]{deb2025thompson}
Rohan Deb, Mohammad Ghavamzadeh, and Arindam Banerjee.
\newblock Thompson sampling for constrained bandits.
\newblock In \emph{Reinforcement Learning Conference}, 2025{\natexlab{b}}.
\newblock URL \url{https://openreview.net/forum?id=5HL4QaNQcf}.

\bibitem[Dyer(1984)]{dyer1984multiplechoice}
Martin~E. Dyer.
\newblock An {$O(n)$} algorithm for the multiple-choice knapsack linear
  program.
\newblock \emph{Mathematical Programming}, 29\penalty0 (1):\penalty0 57--63,
  1984.
\newblock \doi{10.1007/BF02591729}.

\bibitem[Flajolet \& Jaillet(2017)Flajolet and
  Jaillet]{flajolet2017logarithmicregretboundsbandits}
Arthur Flajolet and Patrick Jaillet.
\newblock Logarithmic regret bounds for bandits with knapsacks, 2017.
\newblock URL \url{https://arxiv.org/abs/1510.01800}.

\bibitem[Foster \& Rakhlin(2020)Foster and Rakhlin]{pmlr-v119-foster20a}
Dylan Foster and Alexander Rakhlin.
\newblock Beyond {UCB}: Optimal and efficient contextual bandits with
  regression oracles.
\newblock In Hal~Daumé III and Aarti Singh (eds.), \emph{Proceedings of the
  37th International Conference on Machine Learning}, volume 119 of
  \emph{Proceedings of Machine Learning Research}, pp.\  3199--3210. PMLR,
  13--18 Jul 2020.
\newblock URL \url{https://proceedings.mlr.press/v119/foster20a.html}.

\bibitem[Foster \& Krishnamurthy(2021)Foster and
  Krishnamurthy]{foster2021efficientfirstordercontextualbandits}
Dylan~J. Foster and Akshay Krishnamurthy.
\newblock Efficient first-order contextual bandits: Prediction, allocation, and
  triangular discrimination, 2021.
\newblock URL \url{https://arxiv.org/abs/2107.02237}.

\bibitem[Foster \& Rakhlin(2023)Foster and
  Rakhlin]{foster2023foundationsreinforcementlearninginteractive}
Dylan~J. Foster and Alexander Rakhlin.
\newblock Foundations of reinforcement learning and interactive decision
  making, 2023.
\newblock URL \url{https://arxiv.org/abs/2312.16730}.

\bibitem[Foster et~al.(2018)Foster, Agarwal, Dudik, Haipeng, and
  Schapire]{Foster_Oracl_reg}
\{Dylan J.\} Foster, Alekh Agarwal, Miroslav Dudik, Luo Haipeng, and \{Robert
  E.\} Schapire.
\newblock Practical contextual bandits with regression oracles.
\newblock In Jennifer Dy and Andreas Krause (eds.), \emph{35th International
  Conference on Machine Learning, ICML 2018}, 35th International Conference on
  Machine Learning, ICML 2018, pp.\  2482--2517. International Machine Learning
  Society (IMLS), 2018.
\newblock Publisher Copyright: {\textcopyright} 2018 35th International
  Conference on Machine Learning, ICML 2018. All rights reserved.; 35th
  International Conference on Machine Learning, ICML 2018 ; Conference date:
  10-07-2018 Through 15-07-2018.

\bibitem[Foster et~al.(2020)Foster, Rakhlin, Simchi-Levi, and
  Xu]{foster2020instancedependent}
Dylan~J. Foster, Alexander Rakhlin, David Simchi-Levi, and Yunzong Xu.
\newblock Instance-dependent complexity of contextual bandits and reinforcement
  learning: A disagreement-based perspective, 2020.
\newblock URL \url{https://arxiv.org/abs/2010.03104}.
\newblock Extended abstract in the Proceedings of the 34th Conference on
  Learning Theory (COLT), 2021.

\bibitem[Gangrade et~al.(2024)Gangrade, Chen, and Saligrama]{SafePolytopes}
Aditya Gangrade, Tianrui Chen, and Venkatesh Saligrama.
\newblock Safe linear bandits over unknown polytopes.
\newblock In Shipra Agrawal and Aaron Roth (eds.), \emph{Proceedings of Thirty
  Seventh Conference on Learning Theory}, volume 247 of \emph{Proceedings of
  Machine Learning Research}, pp.\  1755--1795. PMLR, 30 Jun--03 Jul 2024.
\newblock URL \url{https://proceedings.mlr.press/v247/gangrade24a.html}.

\bibitem[Guo \& Liu(2024)Guo and Liu]{guo_2024}
Hengquan Guo and Xin Liu.
\newblock Stochastic constrained contextual bandits via lyapunov optimization
  based estimation to decision framework.
\newblock In Shipra Agrawal and Aaron Roth (eds.), \emph{Proceedings of Thirty
  Seventh Conference on Learning Theory}, volume 247 of \emph{Proceedings of
  Machine Learning Research}, pp.\  2204--2231. PMLR, 30 Jun--03 Jul 2024.
\newblock URL \url{https://proceedings.mlr.press/v247/guo24a.html}.

\bibitem[Guo \& Liu(2025)Guo and Liu]{guo2025knapsack}
Hengquan Guo and Xin Liu.
\newblock On stochastic contextual bandits with knapsacks in small budget
  regime.
\newblock In \emph{The Thirteenth International Conference on Learning
  Representations}, 2025.
\newblock URL \url{https://openreview.net/forum?id=FCMpUOZkxi}.

\bibitem[Guo et~al.(2025)Guo, Zu, and Liu]{guo_2025}
Hengquan Guo, Lingkai Zu, and Xin Liu.
\newblock Triple-optimistic learning for stochastic contextual bandits with
  general constraints.
\newblock In \emph{Forty-second International Conference on Machine Learning},
  2025.
\newblock URL \url{https://openreview.net/forum?id=NhJ4cCifqF}.

\bibitem[Han et~al.(2023)Han, Zeng, Wang, Xiang, and Zhang]{pmlr-v206-han23b}
Yuxuan Han, Jialin Zeng, Yang Wang, Yang Xiang, and Jiheng Zhang.
\newblock Optimal contextual bandits with knapsacks under realizability via
  regression oracles.
\newblock In Francisco Ruiz, Jennifer Dy, and Jan-Willem van~de Meent (eds.),
  \emph{Proceedings of The 26th International Conference on Artificial
  Intelligence and Statistics}, volume 206 of \emph{Proceedings of Machine
  Learning Research}, pp.\  5011--5035. PMLR, 25--27 Apr 2023.
\newblock URL \url{https://proceedings.mlr.press/v206/han23b.html}.

\bibitem[Kazerouni et~al.(2017)Kazerouni, Ghavamzadeh, Abbasi-Yadkori, and
  Van~Roy]{10.5555/3294996.3295147}
Abbas Kazerouni, Mohammad Ghavamzadeh, Yasin Abbasi-Yadkori, and Benjamin
  Van~Roy.
\newblock Conservative contextual linear bandits.
\newblock In \emph{Proceedings of the 31st International Conference on Neural
  Information Processing Systems}, NIPS'17, pp.\  3913–3922, Red Hook, NY,
  USA, 2017. Curran Associates Inc.
\newblock ISBN 9781510860964.

\bibitem[Kumar \& Kleinberg(2022)Kumar and Kleinberg]{10.5555/3600270.3601669}
Raunak Kumar and Robert~D. Kleinberg.
\newblock Non-monotonic resource utilization in the bandits with knapsacks
  problem.
\newblock In \emph{Proceedings of the 36th International Conference on Neural
  Information Processing Systems}, NIPS '22, Red Hook, NY, USA, 2022. Curran
  Associates Inc.
\newblock ISBN 9781713871088.

\bibitem[Lai \& Robbins(1985)Lai and Robbins]{lai1985asymptotically}
Tze~Leung Lai and Herbert Robbins.
\newblock Asymptotically efficient adaptive allocation rules.
\newblock \emph{Advances in Applied Mathematics}, 6\penalty0 (1):\penalty0
  4--22, 1985.
\newblock \doi{10.1016/0196-8858(85)90002-8}.

\bibitem[Lattimore \& Szepesv{\'a}ri(2020)Lattimore and
  Szepesv{\'a}ri]{lattimore2020bandit}
T.~Lattimore and C.~Szepesv{\'a}ri.
\newblock \emph{Bandit Algorithms}.
\newblock Cambridge University Press, 2020.
\newblock ISBN 9781108486828.
\newblock URL \url{https://books.google.fr/books?id=bydXzAEACAAJ}.

\bibitem[Li et~al.(2020)Li, Liu, and Ji]{Exposure}
Fengjiao Li, Jia Liu, and Bo~Ji.
\newblock Combinatorial sleeping bandits with fairness constraints.
\newblock \emph{IEEE Transactions on Network Science and Engineering},
  7\penalty0 (3):\penalty0 1799--1813, 2020.
\newblock \doi{10.1109/TNSE.2019.2954310}.

\bibitem[Li et~al.(2017)Li, Lu, and Zhou]{pmlr-v70-li17c}
Lihong Li, Yu~Lu, and Dengyong Zhou.
\newblock Provably optimal algorithms for generalized linear contextual
  bandits.
\newblock In Doina Precup and Yee~Whye Teh (eds.), \emph{Proceedings of the
  34th International Conference on Machine Learning}, volume~70 of
  \emph{Proceedings of Machine Learning Research}, pp.\  2071--2080. PMLR,
  06--11 Aug 2017.
\newblock URL \url{https://proceedings.mlr.press/v70/li17c.html}.

\bibitem[Li et~al.(2021)Li, Sun, and Ye]{li2021symmetry}
Xiaocheng Li, Chunlin Sun, and Yinyu Ye.
\newblock The symmetry between arms and knapsacks: A primal-dual approach for
  bandits with knapsacks.
\newblock In Marina Meila and Tong Zhang (eds.), \emph{Proceedings of the 38th
  International Conference on Machine Learning}, volume 139 of
  \emph{Proceedings of Machine Learning Research}, pp.\  6483--6492. PMLR,
  18--24 Jul 2021.
\newblock URL \url{https://proceedings.mlr.press/v139/li21s.html}.

\bibitem[Liu(2025)]{pmlr-v258-liu25g}
Xin Liu.
\newblock On preference-based stochastic linear contextual bandits with
  knapsacks.
\newblock In Yingzhen Li, Stephan Mandt, Shipra Agrawal, and Emtiyaz Khan
  (eds.), \emph{Proceedings of The 28th International Conference on Artificial
  Intelligence and Statistics}, volume 258 of \emph{Proceedings of Machine
  Learning Research}, pp.\  2890--2898. PMLR, 03--05 May 2025.
\newblock URL \url{https://proceedings.mlr.press/v258/liu25g.html}.

\bibitem[Pacchiano et~al.(2021)Pacchiano, Ghavamzadeh, Bartlett, and
  Jiang]{MohamedGhav}
Aldo Pacchiano, Mohammad Ghavamzadeh, Peter Bartlett, and Heinrich Jiang.
\newblock Stochastic bandits with linear constraints.
\newblock In Arindam Banerjee and Kenji Fukumizu (eds.), \emph{Proceedings of
  The 24th International Conference on Artificial Intelligence and Statistics},
  volume 130 of \emph{Proceedings of Machine Learning Research}, pp.\
  2827--2835. PMLR, 13--15 Apr 2021.
\newblock URL \url{https://proceedings.mlr.press/v130/pacchiano21a.html}.

\bibitem[Pacchiano et~al.(2025)Pacchiano, Ghavamzadeh, and
  Bartlett]{JMLR:Mohamed}
Aldo Pacchiano, Mohammad Ghavamzadeh, and Peter Bartlett.
\newblock Contextual bandits with stage-wise constraints.
\newblock \emph{Journal of Machine Learning Research}, 26\penalty0
  (170):\penalty0 1--57, 2025.
\newblock URL \url{http://jmlr.org/papers/v26/24-0267.html}.

\bibitem[Qin \& Zhang(2026)Qin and Zhang]{qin2026taming}
Hao Qin and Chicheng Zhang.
\newblock Taming the monster every context: Complexity measure and unified
  framework for offline-oracle efficient contextual bandits.
\newblock In Steve Hanneke and Tor Lattimore (eds.), \emph{Proceedings of
  Thirty Ninth Conference on Learning Theory}, volume 336 of \emph{Proceedings
  of Machine Learning Research}, pp.\  5399--5464. PMLR, 2026.
\newblock URL \url{https://proceedings.mlr.press/v336/qin26a.html}.

\bibitem[Qin \& Liu(2013)Qin and Liu]{qin2013introducingletor40datasets}
Tao Qin and Tie-Yan Liu.
\newblock Introducing letor 4.0 datasets, 2013.
\newblock URL \url{https://arxiv.org/abs/1306.2597}.

\bibitem[Russo \& Van~Roy(2013)Russo and Van~Roy]{Eluder_russo}
Daniel Russo and Benjamin Van~Roy.
\newblock Eluder dimension and the sample complexity of optimistic exploration.
\newblock In C.J. Burges, L.~Bottou, M.~Welling, Z.~Ghahramani, and K.Q.
  Weinberger (eds.), \emph{Advances in Neural Information Processing Systems},
  volume~26. Curran Associates, Inc., 2013.
\newblock URL
  \url{https://proceedings.neurips.cc/paper_files/paper/2013/file/41bfd20a38bb1b0bec75acf0845530a7-Paper.pdf}.

\bibitem[Sankararaman \& Slivkins(2021)Sankararaman and
  Slivkins]{NEURIPS2021_c3395dd4}
Karthik~Abinav Sankararaman and Aleksandrs Slivkins.
\newblock Bandits with knapsacks beyond the worst case.
\newblock In M.~Ranzato, A.~Beygelzimer, Y.~Dauphin, P.S. Liang, and J.~Wortman
  Vaughan (eds.), \emph{Advances in Neural Information Processing Systems},
  volume~34, pp.\  23191--23204. Curran Associates, Inc., 2021.
\newblock URL
  \url{https://proceedings.neurips.cc/paper_files/paper/2021/file/c3395dd46c34fa7fd8d729d8cf88b7a8-Paper.pdf}.

\bibitem[Schrijver(1986)]{schrijver1986theory}
Alexander Schrijver.
\newblock \emph{Theory of Linear and Integer Programming}.
\newblock John Wiley \& Sons, Chichester, 1986.

\bibitem[Simchi-Levi \& Xu(2022)Simchi-Levi and Xu]{simchilevi2022bypassing}
David Simchi-Levi and Yunzong Xu.
\newblock Bypassing the monster: A faster and simpler optimal algorithm for
  contextual bandits under realizability.
\newblock \emph{Mathematics of Operations Research}, 47\penalty0 (3):\penalty0
  1904--1931, 2022.
\newblock \doi{10.1287/moor.2021.1193}.

\bibitem[Sivakumar et~al.(2022)Sivakumar, Zuo, and
  Banerjee]{pmlr-v162-sivakumar22a}
Vidyashankar Sivakumar, Shiliang Zuo, and Arindam Banerjee.
\newblock Smoothed adversarial linear contextual bandits with knapsacks.
\newblock In Kamalika Chaudhuri, Stefanie Jegelka, Le~Song, Csaba Szepesvari,
  Gang Niu, and Sivan Sabato (eds.), \emph{Proceedings of the 39th
  International Conference on Machine Learning}, volume 162 of
  \emph{Proceedings of Machine Learning Research}, pp.\  20253--20277. PMLR,
  17--23 Jul 2022.
\newblock URL \url{https://proceedings.mlr.press/v162/sivakumar22a.html}.

\bibitem[Slivkins et~al.(2024)Slivkins, Zhou, Sankararaman, and
  Foster]{slivkins2024contextualbanditspackingcovering}
Aleksandrs Slivkins, Xingyu Zhou, Karthik~Abinav Sankararaman, and Dylan~J.
  Foster.
\newblock Contextual bandits with packing and covering constraints: A modular
  lagrangian approach via regression.
\newblock \emph{Journal of Machine Learning Research}, 25\penalty0
  (394):\penalty0 1--37, 2024.
\newblock URL \url{http://jmlr.org/papers/v25/24-1220.html}.

\bibitem[Tran-Thanh et~al.(2012)Tran-Thanh, Chapman, Rogers, and
  Jennings]{tranthanh2012}
Long Tran-Thanh, Archie Chapman, Alex Rogers, and Nicholas~R. Jennings.
\newblock Knapsack based optimal policies for budget-limited multi-armed
  bandits, 2012.
\newblock URL \url{https://arxiv.org/abs/1204.1909}.

\bibitem[Wang et~al.(2021)Wang, Bai, Sun, and Joachims]{FairnessExp}
Lequn Wang, Yiwei Bai, Wen Sun, and Thorsten Joachims.
\newblock Fairness of exposure in stochastic bandits.
\newblock In Marina Meila and Tong Zhang (eds.), \emph{Proceedings of the 38th
  International Conference on Machine Learning}, volume 139 of
  \emph{Proceedings of Machine Learning Research}, pp.\  10686--10696. PMLR,
  18--24 Jul 2021.
\newblock URL \url{https://proceedings.mlr.press/v139/wang21b.html}.

\bibitem[Wasserman(2019)]{wasserman2019density}
Larry Wasserman.
\newblock Density estimation.
\newblock Lecture notes for 36-708: Statistical Methods for Machine Learning,
  Carnegie Mellon University, 2019.
\newblock URL \url{https://www.stat.cmu.edu/~larry/=sml/densityestimation.pdf}.

\bibitem[Wu et~al.(2015)Wu, Srikant, Liu, and
  Jiang]{wu2015algorithmslogarithmicsublinearregret}
Huasen Wu, R.~Srikant, Xin Liu, and Chong Jiang.
\newblock Algorithms with logarithmic or sublinear regret for constrained
  contextual bandits, 2015.
\newblock URL \url{https://arxiv.org/abs/1504.06937}.

\bibitem[Zemel(1984)]{zemel1984linear}
Eitan Zemel.
\newblock An {$O(n)$} algorithm for the linear multiple choice knapsack problem
  and related problems.
\newblock \emph{Information Processing Letters}, 18\penalty0 (3):\penalty0
  123--128, 1984.
\newblock \doi{10.1016/0020-0190(84)90014-0}.

\end{thebibliography}
\bibliographystyle{iclr2027_conference}

\newpage
\appendix

\etocdepthtag.toc{appendix}


\section*{Appendix Contents}

\etocsettagdepth{main}{none}
\etocsettagdepth{appendix}{subsection}

\etocsettocstyle{}{}
\tableofcontents

\newpage

\section{A Closer Look at The Assumptions}
\phantomsection\label{sec:assumption_discussion}

\paragraph{\cref{Asp:mean_value_function}:}
This assumption is standard and states that, although rewards and costs are modeled using general function classes, the observed realizations are noisy versions of underlying mean functions. Specifically, both reward and cost observations are assumed to be generated by adding centered (zero-mean) noise to nominal functions, which captures stochastic variability while preserving a well-defined expected structure.

\paragraph{\cref{Asp:oracle_feasibility}.}
This assumption guarantees that the offline benchmark problem is feasible. If this condition is violated, infeasibility can in principle be detected through the infeasibility of the optimization problem solved by \textbf{OPALP}. In such situations, there is no canonical way to proceed; depending on the application, a natural approach is to relax the constraints by introducing a positive slack variable and to redefine the problem accordingly. The non-degeneracy condition is standard in parametric linear programming: it requires the optimal vertex to be uniquely determined by linearly independent active constraints. It holds for generic problem data---degenerate instances form a Lebesgue-null set of parameters $(r, \psi, p)$---and is what renders the optimal basis $\cI^\star$ identifiable; at degenerate optima, ties between bases make the active set non-identifiable and the gap $\Delta^\star$ vanishes. In general, non-degeneracy can be enforced by a preprocessing step that slightly perturbs the problem data.

\paragraph{Non-degeneracy, Slater's condition, and what each guarantee requires.}
Only the feasibility part of~\cref{Asp:oracle_feasibility} is needed for the worst-case bounds of~\cref{Thm:OPALP-Perf} (see the last paragraph of its proof in~\cref{sec:OPALP_Theoretical_Guarantees_Proof}); non-degeneracy is needed for the logarithmic rate only. Non-degeneracy is the standard condition for instance-dependent rates in LP-based analyses. It is assumed by~\citet{li2021symmetry}, whose two-phase algorithm first identifies the optimal arms and the binding resources and then re-solves an LP with the remaining budget, with a bound scaling as $1/\delta^2$ in their sub-optimality measure $\delta$, and by~\citet{Chen_NEURIPS2024}, whose bounds scale as $1/D^2$ in a stability radius $D$ of the fluid LP; by comparison, our bound scales as $1/\Delta^\star$. \citet{flajolet2017logarithmicregretboundsbandits} impose it on all bases of the LP, whereas we only need it at the optimum; the degenerate ``boundary cases'' of~\citet{wu2015algorithmslogarithmicsublinearregret} fall back to a $\sqrt{T}$ rate; and~\citet[Theorem~2.1]{Chen_NEURIPS2024} show that, with knapsacks, an $\Omega(\sqrt{T})$ gap to the LP benchmark is unavoidable when its optimal solution is degenerate. It is, however, stronger than Slater's condition, as shown next. Consequently, the logarithmic rate of~\cref{Thm:OPALP-Perf} holds on instances that satisfy Slater's condition, whereas the worst-case rates do not require it; this is how Table~\ref{tab:related_comparison} should be read.

\begin{proposition}[Non-degeneracy implies Slater's condition]
\label{prop:nondegeneracy_slater}
Under~\cref{Asp:oracle_feasibility}, there exists a policy $\pi \in \Pi$ such that
\(
\sum_{c \in \cC} p_c \left\langle \bd{\pi}(c), \bd{\psi}(c) \right\rangle < 0.
\)
\end{proposition}

\begin{proof}[Proposition~\ref{prop:nondegeneracy_slater}]
Write $g(\pi) := \sum_{c \in \cC} p_c \langle \bd{\pi}(c), \bd{\psi}(c) \rangle$ and suppose, for contradiction, that $g(\pi) \geq 0$ for every $\pi \in \Pi$. Since~\eqref{eq:oracle} is feasible, its feasible set $\{\pi \in \Pi : g(\pi) \leq 0\}$ is nonempty and coincides with $F := \{\pi \in \Pi : g(\pi) = 0\}$, the set of minimizers of the linear function $g$ over the polytope $\Pi$; hence $F$ is a face of $\Pi$. By~\cref{Asp:oracle_feasibility}, $\pi^\star$ is the unique optimal solution of~\eqref{eq:fluid_lp}, hence a vertex of its feasible set $F$, and therefore a vertex of $\Pi$ (the vertices of a face of a polytope are vertices of the polytope). The vertices of $\Pi$, a product of simplices, are the deterministic policies, so $\pi^\star$ has exactly $\abs{\cC}\,(\abs{\cA} - 1)$ zero coordinates, i.e., $\abs{\cC}\,(\abs{\cA} - 1)$ non-negativity constraints are active at $\pi^\star$. The generic constraint is active as well, since $g(\pi^\star) = 0$. Together with the $\abs{\cC}$ simplex equalities, $\abs{\cC}\,\abs{\cA} + 1$ constraints are thus active at $\pi^\star$, in a space of dimension $\abs{\cC}\,\abs{\cA}$: they cannot be linearly independent, which contradicts the non-degeneracy of $\pi^\star$.
\end{proof}

The converse does not hold, since Slater's condition does not prevent ties between optimal bases. In Example~\ref{egs:toy_example}, for instance, the largest Slater margin is $b$ (attained by $\pi = (0, 1)$) and $\Delta^\star = \min\bigl( (a_1 - a_2)/2,\, b \bigr)$: the gap shrinks with the Slater margin when the constraint binds, but it enters the regret bound through $\log(T)/\Delta^\star$ rather than as a factor of $\sqrt{T}$, and the bound of~\cref{Thm:OPALP-Perf} never exceeds the Slater-free rate.

\paragraph{\cref{Asp:estimation_oracl}:} Under the noise model described in~\cref{Asp:mean_value_function} , it is well established in the literature~\cite{foster2023foundationsreinforcementlearninginteractive} that online regression oracles can be used to construct accurate estimators of the underlying reward and cost function. Such oracles leverage historical observations to produce estimators that control the cumulative estimation error under an appropriate loss function. Moreover, online regression oracles are often computationally efficient and enjoy strong theoretical guarantees~\cite{pmlr-v119-foster20a}.   Broadly speaking, when dealing with general function classes $\cF$ under an additive noise model (realizability assumption), the standard construction~\citep{Foster_Oracl_reg}---further discussed in~\citet{chzhen2023small}---proceeds as follows. One builds a sequence of confidence sets $\cF_t \subset \cF$ such that
\[
\mathbb{P}\bigl( \forall t,\; f^\star \in \cF_t \bigr) \geq 1 - \delta,
\]
where $f^\star$ denotes the true unknown function. Then, for any estimate $\hat{f}_t \in \cF_t$,
\[
\forall\, t, c, a : \quad
\bigl| f^\star(c, a) - \hat{f}_t(c, a) \bigr| \leq \omega_t(c, a, \delta) := \sup_{f, f' \in \cF_t} \bigl( f(c, a) - f'(c, a) \bigr).
\]
By Lemma~21 of~\citet{croissant2023nearcontinuoustimereinforcementlearning}, this yields
\(
\sum_{t=1}^{T} \omega_t^2(c_t, a_t, \delta) \lesssim \log\!\left( \frac{|\cF|}{\delta} \right).
\)
We apply this construction separately to the reward and cost classes:
\begin{itemize}
    \item For the reward class, choose, for all $(c, a)$, $\hat{r}_t(c, a) \in \argmax_{r' \in \cR_t} r'(c, a)$, and define $\omega^r_t(c, a, \delta)$ accordingly.
    \item For the cost class, choose, for all $(c, a)$, $\check{\psi}_t(c, a) \in \argmin_{\psi' \in \Psi_t} \psi'(c, a)$, and define $\omega^\psi_t(c, a, \delta)$ accordingly.
\end{itemize}
Letting $\varepsilon_t(c, a, \delta) := \max\bigl( \omega^r_t(c, a, \delta),\, \omega^\psi_t(c, a, \delta) \bigr)$, we obtain
\[
\sum_{t=1}^{T} \varepsilon_t^2(c_t, a_t, \delta)
\leq
\sum_{t=1}^{T} \bigl[ \bigl( \omega^r_t(c_t, a_t, \delta) \bigr)^2 + \bigl( \omega^\psi_t(c_t, a_t, \delta) \bigr)^2 \bigr]
\lesssim \log\!\left( \frac{\max\{|\cR|, |\Psi|\}}{\delta} \right).
\]
This confirms that~\cref{Asp:estimation_oracl} is standard in the literature: we have provided references for both how such estimates are computed in practice and the theoretical foundations underpinning the required per-round, one-sided, and uniform guarantees under realizability.

\paragraph{Offline regression oracles.}
What \textbf{OPALP} needs is not a plug-in estimate but one-sided estimates with confidence widths. As recalled above, these are derived from confidence sets, and they can be computed with an \emph{offline} weighted least-squares oracle by binary search~\citep{Foster_Oracl_reg}. In this sense, \textbf{OPALP} already runs on an offline oracle, with the guarantees of~\cref{Thm:OPALP-Perf} whenever the resulting estimates satisfy~\cref{Asp:estimation_oracl}; ``online'' in our terminology only means that the estimates are updated as data arrive.

A different line of work reduces contextual bandits to \emph{plug-in} offline regression: \textbf{FALCON}~\citep{simchilevi2022bypassing} and \textbf{OE2D}~\citep{qin2026taming} only assume a bound on the expected squared error of the fitted function and build no confidence bounds; they explore through a randomized action distribution computed from the plug-in estimate (inverse-gap weighting in \textbf{FALCON}, an exploitative F-design in \textbf{OE2D}). Our analysis uses optimism in three places: the feasibility of the per-round LP (\cref{lem:feasible_approx_LP}), the per-round regret bound (\cref{prop:optimism}), and the absence of regret on the optimal active set (\cref{prop:IeqIstarNoregret}). Without widths, optimism would have to be replaced by such explicit exploration around the plug-in LP solution, in epochs; one may expect $\sqrt{T}$-type guarantees, as for these methods, but we have not analyzed this variant. The logarithmic rate raises a further difficulty: these exploration schemes are calibrated for the minimax rate, and both works establish worst-case bounds only. For unconstrained contextual bandits, instance-dependent rates with a regression oracle are obtained by combining such exploration with confidence sets~\citep{foster2020instancedependent}, i.e., with the kind of widths we assume. Extending this to the constrained setting is, to our knowledge, open.

\section{Offline Benchmark}

\subsection{Proof of Lemma~\ref{Lem:OracUpperboundsObj}}\label{sec:proof_lem_Orac_Obj}

\LemOracUpperboundsObj*
\begin{proof}[Lemma~\ref{Lem:OracUpperboundsObj}]
Let $\pi = (\pi_t)_{t \in [T]}$ be the optimal policy of the planning
problem~(1); it is history-adapted, i.e., each
$\pi_t : \cC \to \Delta_{\cA}$ is $\cH_{t-1}$-measurable. Fix $t \in [T]$.
Since $c_t \sim \cP_\cC$ is independent of $\cH_{t-1}$, the tower rule and
Assumption~3.1 give
\[
\lE\big[r_t(c_t,a_t)\big]
= \lE\!\left[\sum_{a \in \cA} \pi_t(c_t,a)\, r(c_t,a)\right]
= \sum_{c \in \cC} p_c \sum_{a \in \cA} \lE\big[\pi_t(c,a)\big]\, r(c,a),
\]
where the last step uses the independence of $c_t$ and $\pi_t$. Define the
deterministic policy
$\bar{\pi}(c,a) := \frac{1}{T} \sum_{t=1}^T \lE\big[\pi_t(c,a)\big]$; each
$\bar{\pi}(c)$ is a probability vector, as a convex combination of
probability vectors. Summing the display over $t$, and arguing identically
for the cost,
\[
\lE\!\left[\sum_{t=1}^T r_t(c_t,a_t)\right]
= T \sum_{c \in \cC} p_c \left\langle \bd{\bar{\pi}}(c), \bd{r}(c)
\right\rangle,
\qquad
\lE\!\left[\sum_{t=1}^T \psi_t(c_t,a_t)\right]
= T \sum_{c \in \cC} p_c \left\langle \bd{\bar{\pi}}(c), \bd{\psi}(c)
\right\rangle \leq 0,
\]
where the inequality holds since $\pi$ is feasible for~(1) (almost-sure
feasibility implies feasibility in expectation). Thus $\bar{\pi}$ is feasible
for the offline problem~(2), whence
$\sum_{c \in \cC} p_c \langle \bd{\bar{\pi}}(c), \bd{r}(c)\rangle \leq
v^\star$, which is the claim.

\end{proof}

\section{Theoretical Results}

\subsection{Feasibility of the Optimistic LP}
\label{sec:Proof_of_Lemma~_feasible_approx_LP}
\lemFeasibleApproxLP*
\begin{proof}[Lemma~\ref{lem:feasible_approx_LP}]
    We recall that for all $t \in [T]$, the constraint of the approximated $LP(\hat{r}_t, \check{\psi}_t)$ is:
    \begin{align*}
    \sum_{c \in \cC} p_c\left\langle \bd{\pi}(c), \bd{\check{\psi}}_t(c) \right\rangle &\leq 0 \\
    \implies  \sum_{c \in \cC} \sum_{a \in \cA} p_c \pi(c,a) \check{\psi}_t(c,a) &\leq 0.
    \end{align*}
On the other hand, given Assumption~\ref{Asp:oracle_feasibility} and the definition of the benchmark problem~\eqref{eq:oracle}, we have:
\begin{align*}
    \sum_{c \in \cC} \sum_{a \in \cA} p_c\pi^\star(c,a) {}{\psi}(c,a) &\leq 0.
\end{align*}
In addition, Assumption~\ref{Asp:estimation_oracl} implies with probability at least $1-\delta$:
\begin{align*}
    \forall t \in [T],\; \forall c \in \cC, \forall a \in \cA: \, \check{\psi}_t(c,a) &\leq {}{\psi}(c,a) \\
    \implies \sum_{c \in \cC} \sum_{a \in \cA} p_c\pi^\star(c,a) \check{\psi}_t(c,a) &\leq  \sum_{c \in \cC} \sum_{a \in \cA} p_c\pi^\star(c,a) {}{\psi}(c,a) \\
    \implies \sum_{c \in \cC} \sum_{a \in \cA}p_c \pi^\star(c,a) \check{\psi}_t(c,a) &\leq 0.
\end{align*}
This shows that $\pi^\star$ is a feasible solution to $LP(\hat{r}_t, \check{\psi}_t)$, thereby establishing the feasibility of the latter and concluding the proof.
\end{proof}

\subsection{Sub-Optimality Characterisation}\label{sec:proof_of_suboptimality_gap_Delta}

\begin{restatable}[\textbf{$\cL(\cI)$ Property}]{proposition}{PropLI}\label{Prop:L(I)}
For any candidate set $\cI \in \mathfrak{B}$, the coefficient $\cL(\cI)$ given
in Definition~\ref{def:Perf_I} is nonnegative and finite, and the minimum in
its definition is attained. More precisely, the value function
\[
z_{\cI}(s) \;:=\; \max_{\pi \in \Gamma(s,\cI)}
\sum_{c \in \cC} p_c \left\langle \bd{\pi}(c), \bd{r}(c) \right\rangle,
\qquad s \geq s(\cI),
\]
is concave and piecewise linear with finitely many pieces on
$[s(\cI), \infty)$, and $\cL(\cI)$ equals its right derivative at $s(\cI)$.
\end{restatable}

\begin{proof}[Proposition~\ref{Prop:L(I)}]
Fix $\cI \in \mathfrak{B}$ and write
$\tilde{r}, \tilde{\psi} \in \lR^{\abs{\cA}\abs{\cC}}$ for the vectors with
entries $\tilde{r}_{(c,a)} := p_c\, r(c,a)$ and
$\tilde{\psi}_{(c,a)} := p_c\, \psi(c,a)$, so that
$z_{\cI}(s) = \max_{\pi \in \Gamma(s,\cI)} \tilde{r}^\top \pi$.

\smallskip
Step 0 (well-posedness). Let $\Pi_\cI := \{\pi \in \Pi : \pi(c,a) = 0 \
\forall (c,a) \in \cJ \cap \cI\}$. First, $\Pi_\cI \ne \emptyset$: if some
context $c$ had all its actions in $\cJ \cap \cI$, its $|\cA|$ zero
constraints together with its simplex equality would be $|\cA|+1$ vectors
supported on the $|\cA|$-dimensional coordinate block of context $c$ --
indeed, the simplex row is the sum of the zero rows -- hence linearly
dependent, contradicting that $\cI$ forms a basic index set
(Definition~\ref{def:candidate_sets}). Therefore every context retains at
least one free action, and placing unit mass on one free action per context
exhibits a point of $\Pi_\cI$. Second, define the continuous
function $h : \Pi_{\cI} \to \lR_{\geq 0}$ by
$h(\pi) := \abs{\tilde{\psi}^\top \pi}$ if $\textbf{GC} \in \cI$ and
$h(\pi) := (\tilde{\psi}^\top \pi)_{+}$ otherwise, so that for every
$s \geq 0$,
\[
\Gamma(s, \cI) \;=\; \{\pi \in \Pi_{\cI} : h(\pi) \leq s\}.
\]
Since $\Pi_{\cI}$ is nonempty and compact and $h$ is continuous,
$s(\cI) = \min_{\pi \in \Pi_{\cI}} h(\pi)$ is attained; consequently, for
every $s \geq s(\cI)$ the set $\Gamma(s,\cI)$ is a nonempty compact polytope,
$z_{\cI}(s)$ is attained, and $z_{\cI}(s) \in [0,1]$ since $r \in [0,1]$ and
each $\bd{\pi}(c)$ is a probability vector. Moreover
$\Gamma(s_1, \cI) \subseteq \Gamma(s_2, \cI)$ for
$s(\cI) \leq s_1 \leq s_2$, so $z_{\cI}$ is nondecreasing.

\smallskip
\noindent\emph{Step 1 (dual representation with an $s$-independent feasible
set).}
For each $s \geq s(\cI)$, the program defining $z_{\cI}(s)$ is a linear
program whose constraint matrix $A$ (encoding the constraint
$\tilde{\psi}^\top \pi \leq s$, the constraint
$-\tilde{\psi}^\top \pi \leq s$ when $\textbf{GC} \in \cI$, the equalities
$\pi(c,a) = 0$ on $\cJ \cap \cI$, the simplex equalities, and $\pi \geq 0$)
does not depend on $s$; only the right-hand side does, and it is affine in
$s$: $b(s) = b_0 + s\, d$ with $d \in \{0,1\}^{m}$ supported on the one or
two rows involving $s$. By Step~0 the primal is feasible with finite value,
so LP strong duality \citep[Theorem~4.4]{bertsimas1997introduction} gives
\[
z_{\cI}(s) \;=\; \min_{y \in D}\, b(s)^\top y,
\qquad s \geq s(\cI),
\]
where the dual feasible set $D \subseteq \lR^{m}$ is a nonempty polyhedron
determined by $A$ and $\tilde{r}$ alone, hence \emph{independent of $s$}.

\smallskip
\noindent\emph{Step 2 (finite minimum of affine functions).}
By the Minkowski--Weyl decomposition
\citep[Corollary~7.1b]{schrijver1986theory}, there exist finite sets
$V, R \subseteq \lR^{m}$ such that
$D = \operatorname{conv}(V) + \operatorname{cone}(R)$; no pointedness of $D$
is required (this matters here, as $D$ contains free dual variables
associated with the equality constraints). Fix $s \geq s(\cI)$. Since
$\min_{y \in D} b(s)^\top y = z_{\cI}(s)$ is finite, we must have
$b(s)^\top \rho \geq 0$ for every $\rho \in R$ (a recession direction with
$b(s)^\top \rho < 0$ would drive the infimum to $-\infty$). Consequently the
minimum over $D$ is achieved on $\operatorname{conv}(V)$, and by linearity on
$V$ itself:
\[
z_{\cI}(s) \;=\; \min_{v \in V}\, \big(b_0 + s\, d\big)^{\!\top} v,
\qquad s \geq s(\cI).
\]
As a pointwise minimum of finitely many affine functions of $s$, $z_{\cI}$
is concave and piecewise linear with at most $\abs{V}$ pieces on the closed
half-line $[s(\cI), \infty)$; in particular it is continuous at $s(\cI)$ and
admits there a finite right derivative
\[
(z_{\cI})'_{+}(s(\cI))
\;=\; \min\big\{\, d^\top v \,:\, v \in V \text{ active at } s(\cI) \,\big\}
\;<\; \infty .
\]

\smallskip
\noindent\emph{Step 3 (identification with $\cL(\cI)$).}
For $s(\cI) \leq s_1 < s_2$, let
$g(s_1, s_2) := \frac{z_{\cI}(s_2) - z_{\cI}(s_1)}{s_2 - s_1}$ denote the
chord slope. By concavity, $g$ is nonincreasing in each of its arguments, so
\[
\sup_{s(\cI) \leq s_1 < s_2} g(s_1, s_2)
\;=\; \lim_{h \downarrow 0}
\frac{z_{\cI}(s(\cI) + h) - z_{\cI}(s(\cI))}{h}
\;=\; (z_{\cI})'_{+}(s(\cI)),
\]
which is finite by Step~2 and nonnegative since $z_{\cI}$ is nondecreasing
(Step~0). By Definition~\ref{def:Perf_I}, a constant $L \geq 0$ is admissible
if and only if $L \geq g(s_1, s_2)$ for all $s(\cI) \leq s_1 < s_2$, i.e.,
if and only if $L \geq (z_{\cI})'_{+}(s(\cI))$. The admissible set is
therefore the closed half-line $[(z_{\cI})'_{+}(s(\cI)), \infty)$, whose
minimum is attained and equals $(z_{\cI})'_{+}(s(\cI))$. This proves
$\cL(\cI) = (z_{\cI})'_{+}(s(\cI)) \in [0, \infty)$.
\end{proof}

\LemDeltaGap*

\begin{proof}[~\cref{lem:subotimality_characterisation}]
By~\cref{Asp:oracle_feasibility}, $\pi^\star$ is the unique optimal
solution of~\eqref{eq:fluid_lp} and a non-degenerate vertex: the
constraints active at $\pi^\star$, jointly with the simplex equalities, are
linearly independent and determine $\pi^\star$ uniquely, hence number
exactly $|\cC|\,|\cA|$; the active inequality constraints therefore number
exactly $|\cC|\,(|\cA|-1)$ and form a candidate set. It is moreover the
only candidate set contained in the active set, since any candidate set is
a subset of the same cardinality and must coincide with it. This
establishes existence and uniqueness of $\cI^\star \in \mathfrak{B}$.
Moreover, $\pi^\star = \pi_{\cI^\star} \in \Gamma(0, \cI^\star)$, so
$s(\cI^\star) = 0$ and $v^\star = \max_{\pi \in \Gamma(0,\cI^\star)}
f(\pi, r)$, giving $\Delta(\cI^\star) = 0$.

Let $\cI \in \mathfrak{B}$ with $\cI \neq \cI^\star$. If
$\Gamma(0, \cI) = \emptyset$, then $s(\cI) > 0$ and thus
$\Delta(\cI) > 0$. Otherwise $s(\cI) = 0$, and we claim
$\Gamma(0, \cI) = \{\pi_\cI\}$: every $\pi \in \Gamma(0, \cI)$
satisfies the defining equalities of $\cI$ (when
$\textbf{GC} \in \cI$, the two inequalities of $\Gamma(0, \cI)$ pin
the generic constraint to equality), and this system has the unique
solution $\pi_\cI$ by~\cref{def:candidate_sets}. The policy
$\pi_\cI$ is feasible for~\eqref{eq:oracle}. Furthermore,
$\pi_\cI \neq \pi^\star$: otherwise all constraints of $\cI$ would be
active at $\pi^\star$, i.e., $\cI$ would be a candidate set contained
in the active set of $\pi^\star$, which by the uniqueness argument
above forces $\cI = \cI^\star$, a contradiction. Uniqueness of the
optimal solution then yields $f(\pi_\cI, \bd{r}) < v^\star$, hence
$\rho(\cI) > 0$ and $\Delta(\cI) > 0$. Since $\mathfrak{B}$ is
finite, $\Delta^\star > 0$ follows.
\end{proof}

\subsection{OPALP Theoretical Guarantees}
\label{sec:OPALP_Theoretical_Guarantees_Proof}

Before proceeding to the proof of Theorem~\ref{Thm:OPALP-Perf}, we require several preliminary results that will be used in the subsequent analysis.

\begin{definition}
\label{def:global_error}
  For all \( t \in [T] \), we define the averaged global estimation error:
\[
\xi_t(\pi_{t},\delta)= \sum_{c \in \cC} \sum_{a \in \cA} p_c \pi_t(c,a) \varepsilon_t(c,a,\delta)= \lE_{c \sim \cP_\cC , a \sim \pi_t} \left[ \varepsilon_t(c,a,\delta)\right].
\]
\end{definition}

Throughout this section, we denote by $\cG\cE$ the event of
Assumption~\ref{Asp:estimation_oracl} under which the one-sided estimation
guarantees hold uniformly over $t \in [T]$, $c \in \cC$, and $a \in \cA$; it
satisfies $\lP(\cG\cE) \geq 1-\delta$.
Propositions~\ref{prop:cost_erroR}, \ref{prop:optimism},
\ref{prop:OPALP_Delta_star_and_error} and~\ref{prop:IeqIstarNoregret} are all
consequences of this single event, so no union bound is required when they
are invoked jointly.

\begin{restatable}[]{proposition}{PropCostError}
\label{prop:cost_erroR}
With probability at least \(1-\delta\), the following holds:
\[
\forall t \in [T], \qquad
\sum_{c \in \cC} p_c \bigl\langle \bd{\pi}_t(c), \bd{\psi}(c) \bigr\rangle
\;\leq\;
\xi_t(\pi_t,\delta).
\]
\end{restatable}

\begin{proof}[Proposition~\ref{prop:cost_erroR}]
Given Assumption~\ref{Asp:estimation_oracl}, with probability at least $1-\delta$, we have:
\begin{align*}
    \forall t \in [T], \forall c \in \cC, \forall a \in \cA, \quad
     {}{\psi}(c,a)  &\leq  \check{\psi}_t(c,a) +\varepsilon_t(c,a,\delta)\nonumber \\
    \implies \pi_t(c,a){}{\psi}(c,a) &\leq \pi_t(c,a)\check{\psi}_t(c,a) + \pi_t(c,a)\varepsilon_t(c,a,\delta) \nonumber\\
    \implies\sum_{c,a} p_c \pi_t(c,a){}{\psi}(c,a) &\leq \sum_{c,a} p_c\pi_t(c,a)\check{\psi}_t(c,a) + \sum_{c,a} p_c \pi_t(c,a)\varepsilon_t(c,a,\delta) \nonumber\\
    \implies  \sum_{c \in \cC} p_c\left\langle \bd{\pi}_t(c), \bd{{}{\psi}}(c) \right\rangle  &\leq \sum_{c \in \cC} p_c \left\langle \bd{\pi}_t(c), \bd{\check{\psi}}_t(c) \right\rangle  + \xi_t(\pi_{t},\delta) \\
    \implies  \sum_{c \in \cC} p_c\left\langle \bd{\pi}_t(c), \bd{{}{\psi}}(c) \right\rangle  &\leq \xi_t(\pi_{t},\delta).
\end{align*}
The last inequality is due to $ \sum_{c \in \cC} p_c \left\langle \bd{\pi}_t(c), \bd{\check{\psi}}_t(c) \right\rangle  \leq 0$.
\end{proof}

\begin{restatable}[]{proposition}{PropoRegerErro}
\label{prop:optimism}
With probability at least \(1-\delta\), the following holds:
\[
\forall t \in [T], \qquad
\sum_{c \in \cC} p_c
\left\langle
\bd{\pi}^\star(c) - \bd{\pi}_t(c),
\bd{r}(c)
\right\rangle
\;\leq\;
\xi_t(\pi_t,\delta).
\]
\end{restatable}

\begin{proof}[Proposition~\ref{prop:optimism}]
Given Assumption~\ref{Asp:estimation_oracl}, with probability at least $1-\delta$, we have:
\begin{align}
    \forall t \in [T], \forall c \in \cC, \forall a \in \cA, \quad
    \hat{r}_t(c,a)  &\leq  {}{r}(c,a) +\varepsilon_t(c,a,\delta)\nonumber \\
    \implies p_c \pi_t(c,a)\hat{r}_t(c,a) &\leq p_c\pi_t(c,a){}{r}(c,a) + p_c\pi_t(c,a)\varepsilon_t(c,a,\delta) \nonumber\\
    \implies  \sum_{c,a} p_c\pi_t(c,a)\hat{r}_t(c,a) &\leq \sum_{c,a} p_c\pi_t(c,a){}{r}(c,a) + \sum_{c,a} p_c\pi_t(c,a)\varepsilon_t(c,a,\delta) \nonumber\\
    \implies  \sum_{c \in \cC} p_c\left\langle \bd{\pi}_t(c), \bd{\hat{r}}_t(c) \right\rangle  &\leq \sum_{c \in \cC} p_c \left\langle \bd{\pi}_t(c), \bd{{}{r}}(c) \right\rangle  + \xi_t(\pi_{t},\delta). \nonumber
\end{align}
In the proof of Lemma~\ref{lem:feasible_approx_LP}, we show that $\pi^\star$ is a feasible policy for the problem $LP(\hat{r}_t, \check{\psi}_t)$, hence we directly obtain:
\begin{align}
    \sum_{c \in \cC} p_c \left\langle \bd{\pi}^\star(c), \bd{\hat{r}}_t(c) \right\rangle \leq \sum_{c \in \cC} p_c  \left\langle \bd{\pi}_t(c), \bd{\hat{r}}_t(c) \right\rangle.
\end{align}
And noticing by Assumption~\ref{Asp:estimation_oracl}, that:
\begin{align*}
    \sum_{c \in \cC} p_c\left\langle \bd{\pi}^\star(c), \bd{{}{r}}(c) \right\rangle \leq \sum_{c \in \cC} p_c\left\langle \bd{\pi}^\star(c), \bd{\hat{r}}_t(c) \right\rangle,
\end{align*}
completes the proof.
\end{proof}

Knowing \( \cI^\star \) effectively localizes and defines the optimal allocation \( \pi^\star \). Hence, having a very tight estimate is strongly tied to activating \( \cI^\star \) and achieving the optimal policy. Conversely, activating a suboptimal set \( \cI_t \) is closely linked to the looseness of estimation.

\begin{restatable}[]{proposition}{OPALPDeltaStarError}
\label{prop:OPALP_Delta_star_and_error}
For any round \( t \) in which \textbf{OPALP} saturates a suboptimal active set, i.e., $\cI_t \neq \cI^\star$, the following holds with probability at least \(1-\delta\):
\[
\xi_t(\pi_t,\delta) \;\geq\; \Delta^\star .
\]
\end{restatable}

\begin{proof}[\cref{prop:OPALP_Delta_star_and_error}]
    We rely for the proof on the impact of saturating the wrong set $\cI_{t} \neq \cI^\star$ on feasibility and performance.

\paragraph{Infeasibility.} Recall the set \( \Gamma(s, \cI) \) given in Definition~\ref{def:infeasibility_gap}. At round $t$, this set effectively links the chosen allocation $\pi_t$, the set of activated constraints $\cI_{t}$, and $\xi_t(\pi_{t},\delta)$.

\begin{lemma} \label{lem:pi_t_in_Gamma}
If \( \pi_t \) is the policy chosen by \textbf{OPALP} at time $t$, then with probability at least $1-\delta$:
        \[
        \pi_t \in \Gamma(\xi_t(\pi_{t},\delta), \cI_t).
        \]
\end{lemma}

\begin{proof}[Lemma~\ref{lem:pi_t_in_Gamma}]
By definition $\pi_t$ is feasible to the problem $LP(\hat{r}_t, \check{\psi}_t)$ and activates $\cI_t$, hence we have:
\begin{align}
    \sum_{c \in \cC} p_c \left\langle \bd{\pi}_t(c), \bd{\check{\psi}}_t(c) \right\rangle &\leq 0 \label{eq1} \\
    \text{if } \textbf{GC} \in \cI_t, \; \sum_{c \in \cC} p_c\left\langle \bd{\pi}_t(c), \bd{\check{\psi}}_t(c) \right\rangle &= 0, \label{eq2} \\
    \pi_t &\in \Pi. \label{eq3}
\end{align}

Given Assumption~\ref{Asp:estimation_oracl}, with probability at least $1-\delta$, we have:
{\thickmuskip=3mu plus 2mu\medmuskip=2.5mu plus 1mu %
\begin{gather}
    \forall t \in [T], \forall c \in \cC, \forall a \in \cA, \quad
    \check{\psi}_t(c,a) -\varepsilon_t(c,a,\delta)\leq {}{\psi}(c,a)  \leq  \check{\psi}_t(c,a) +\varepsilon_t(c,a,\delta)\nonumber \\
    \implies \pi_t(c,a)\check{\psi}_t(c,a) - \pi_t(c,a)\varepsilon_t(c,a,\delta)\leq \pi_t(c,a){}{\psi}(c,a) \leq \pi_t(c,a)\check{\psi}_t(c,a) + \pi_t(c,a)\varepsilon_t(c,a,\delta) \nonumber\\
    \begin{aligned}
    \implies {} & \sum_{c,a} p_c \pi_t(c,a)\check{\psi}_t(c,a) - \sum_{c,a} p_c \pi_t(c,a)\varepsilon_t(c,a,\delta) \leq\sum_{c,a} p_c \pi_t(c,a){}{\psi}(c,a) \\
    & \qquad \leq \sum_{c,a} p_c\pi_t(c,a)\check{\psi}_t(c,a) + \sum_{c,a} p_c \pi_t(c,a)\varepsilon_t(c,a,\delta)
    \end{aligned} \nonumber\\
    \implies \sum_{c \in \cC} p_c \left\langle \bd{\pi}_t(c), \bd{\check{\psi}}_t(c) \right\rangle  - \xi_t(\pi_{t},\delta) \leq \sum_{c \in \cC} p_c\left\langle \bd{\pi}_t(c), \bd{{}{\psi}}(c) \right\rangle  \leq \sum_{c \in \cC} p_c \left\langle \bd{\pi}_t(c), \bd{\check{\psi}}_t(c) \right\rangle  + \xi_t(\pi_{t},\delta).\label{eq4}
\end{gather}
}%

From \eqref{eq1} and \eqref{eq4}, we conclude:
\[
\sum_{c \in \cC} p_c \left\langle \bd{\pi}_t(c), \bd{{}{\psi}}(c) \right\rangle  \leq  \xi_t(\pi_{t},\delta).
\]

Similarly, from \eqref{eq2} and \eqref{eq4}:
\[
\text{if } \textbf{GC} \in \cI_t, \quad   - \xi_t(\pi_{t},\delta) \leq \sum_{c \in \cC} p_c \left\langle \bd{\pi}_t(c), \bd{{}{\psi}}(c) \right\rangle.
\]

Finally, by the definition of \( \cI_t \), we also have:
\[
\forall (c, a) \in \cJ \cap \cI_t, \quad \pi_t(c,a) = 0,
\]
which completes the proof.
\end{proof}

The inclusion \( \pi_t \in \Gamma(\xi_t(\pi_{t},\delta), \cI_t) \) established in Lemma~\ref{lem:pi_t_in_Gamma} implies that the set \( \Gamma(\xi_t(\pi_{t},\delta), \cI_t) \) is nonempty. Since $s(\cI_t)$ is the minimal such slack (Definition~\ref{def:infeasibility_gap}), it must be the case that:
\begin{align}
    \xi_t(\pi_{t},\delta) \geq s(\cI_t),\label{eq:error_Infeasbility}
\end{align}
where \( s(\cI_t) \) is given in Definition~\ref{def:infeasibility_gap}.

\paragraph{Performance Gap.}  Another tension arises due to performance. We consider the following problem:
\begin{align*}
    z_s({}{r}, \cI) = \max_{\pi \in \Gamma(s, \cI)} \sum_{c \in \cC} p_c \left\langle \bd{\pi}(c), \bd{{}{r}}(c) \right\rangle .
\end{align*}

Given Definition~\ref{def:Perf_I}, we have:
\[
z_{\xi_t(\pi_{t},\delta) }({}{r}, \cI_t) - z_{s(\cI_t)}({}{r}, \cI_t)
\leq \cL(\cI_t) \left(\xi_t(\pi_{t},\delta)  - s(\cI_t) \right).
\]

On the other hand, it holds that:
\begin{align*}
    \sum_{c \in \cC} p_c \left\langle \bd{\pi}_t(c), \bd{{}{r}}(c) \right\rangle &\leq z_{\xi_t(\pi_{t},\delta) }({}{r}, \cI_t),
\end{align*}

and by Proposition~\ref{prop:optimism}, we have:
\[
\sum_{c \in \cC} p_c \left\langle \bd{\pi}^\star(c), \bd{{}{r}}(c) \right\rangle - \xi_t(\pi_{t},\delta)
\leq \sum_{c \in \cC} p_c \left\langle \bd{\pi}_t(c), \bd{{}{r}}(c) \right\rangle.
\]

Hence, we obtain:
\[
\underbrace{\sum_{c \in \cC} p_c \left\langle \bd{\pi}^\star(c), \bd{{}{r}}(c) \right\rangle}_{v^\star} - \xi_t(\pi_{t},\delta) - z_{s(\cI_t)}({}{r}, \cI_t)
\leq \cL(\cI_t) \left(\xi_t(\pi_{t},\delta)  - s(\cI_t) \right)  .
\]

This implies:
\begin{align}
 \frac{v^\star - z_{s(\cI_t)}({}{r}, \cI_t) + \cL(\cI_t)s(\cI_t)  }{1 + \cL(\cI_t)}
&\leq \xi_t(\pi_{t},\delta) \nonumber\\
\implies \frac{v^\star - z_{s(\cI_t)}({}{r}, \cI_t)   }{1 + \cL(\cI_t)}
&\leq \xi_t(\pi_{t},\delta) \nonumber \\
\implies \rho(\cI_t)
&\leq \xi_t(\pi_{t},\delta). \label{eq:error_perf}
\end{align}

Combining equations~\eqref{eq:error_Infeasbility} and \eqref{eq:error_perf}, we obtain that: $ \xi_t(\pi_{t},\delta) \geq \Delta(\cI_t)$.
Hence, if $\cI_t$ is sub-optimal then $\xi_t(\pi_{t},\delta) \geq \Delta^\star$, which completes the proof.
\end{proof}

\begin{restatable}[]{proposition}{IeqIstarNoregret}
\label{prop:IeqIstarNoregret}
On the good event $\cG\cE$ of Assumption~\ref{Asp:estimation_oracl} (which
holds with probability at least $1-\delta$): for any round \( t \) in which
\textbf{OPALP} saturates the optimal active set, i.e.,
$\cI_t =\cI^\star$, the following holds:
\[
\sum_{c \in \cC} p_c\left\langle \bd{\pi}^\star(c)-\bd{\pi}_t(c),\, \bd{r}(c) \right\rangle \leq 0 .
\]
\end{restatable}

\begin{proof}[\cref{prop:IeqIstarNoregret}]
 Associate to the generic constraint
$\sum_{c}p_c\left\langle\bd{\pi}(c),\bd{\psi}(c)\right\rangle\le 0$ of the fluid
program~\eqref{eq:fluid_lp} the Lagrangian, defined for $\lambda\ge 0$ by
\[
  \cL_\lambda(\bd{\pi})
    :=\sum_{c\in\cC}p_c\left\langle\bd{\pi}(c),\,\bd{r}(c)-\lambda\,\bd{\psi}(c)\right\rangle ,
  \qquad
  \cA^\star_\lambda(c):=\argmax_{a}\big\{\,r(c,a)-\lambda\,\psi(c,a)\,\big\},
\]
where $\cA^\star_\lambda(c)$ collects the Lagrange-optimal actions in context $c$.
By~\cref{Asp:oracle_feasibility}, the benchmark LP is
non-degenerate and admits a unique optimal basis
$\cI^\star$ together with an associated optimal dual multiplier
$\lambda^\star$. Strong LP duality and complementary
slackness then give
\begin{equation}\label{eq:cs-offline}
  v^\star=\max_{\bd{\pi}}\cL_{\lambda^\star}(\bd{\pi})=\cL_{\lambda^\star}(\bd{\pi}^\star),
  \qquad
  \lambda^\star\sum_{c\in\cC}p_c\left\langle\bd{\pi}^\star(c),\bd{\psi}(c)\right\rangle=0,
\end{equation}
the maximum being taken over all $\bd{\pi}$ with each $\bd{\pi}(c)$ a distribution over
actions. As $\cL_{\lambda^\star}$ separates across contexts, its maximizers are exactly
the policies whose per-context support is contained in $\cA^\star_{\lambda^\star}(c)$.

\smallskip
\noindent\emph{Step 1 (the active set pins the support).}
By non-degeneracy (\cref{Asp:oracle_feasibility}), the number of constraints
active at $\bd{\pi}^\star$ (jointly with the simplex equalities) equals the
dimension of the ambient space, so $\bd{\pi}^\star$ has no zero coordinate
outside $\cJ \cap \cI^\star$: if $\pi^\star(c,a) = 0$ for some
$(c,a) \notin \cI^\star$, the active set at $\bd{\pi}^\star$ would strictly
contain the linearly independent system determined by $\cI^\star$, a
contradiction. Hence $\operatorname{supp}(\bd{\pi}^\star) = \cJ \setminus \cI^\star$
exactly, and complementary slackness in the true LP yields
$\cJ \setminus \cI^\star \subseteq
\{(c,a) : a \in \cA^\star_{\lambda^\star}(c)\}$.
Since $\cI_t = \cI^\star$ forces $\pi_t(c,a) = 0$ on $\cJ \cap \cI^\star$, we
conclude $\operatorname{supp}(\bd{\pi}_t) \subseteq \cJ \setminus \cI^\star$, so
$\bd{\pi}_t$ maximizes $\cL_{\lambda^\star}$ context-wise, that is,
\begin{equation}\label{eq:lag-opt}
  \cL_{\lambda^\star}(\bd{\pi}_t)
  = \max_{\bd{\pi}} \cL_{\lambda^\star}(\bd{\pi}) = v^\star .
\end{equation}

\smallskip
\noindent\emph{Step 2 (optimism makes the true cost non-negative).}
Let $\check{\bd{\psi}}_t$ be the optimistic (lower-confidence) cost estimate with which
\textbf{OPALP} defines its round-$t$ program; on $\cG\cE$ we have
$\check{\bd{\psi}}_t\le\bd{\psi}$ componentwise. If $\lambda^\star=0$ the second term in
\eqref{eq:lag-id} below vanishes. If $\lambda^\star>0$, the generic constraint is active and
therefore belongs to $\cI^\star=\cI_t$, so $\bd{\pi}_t$ saturates it \emph{in the optimistic
program}, $\sum_{c}p_c\langle\bd{\pi}_t(c),\check{\bd{\psi}}_t(c)\rangle=0$. Since
$\check{\bd{\psi}}_t\le\bd{\psi}$ and $\bd{\pi}_t\ge 0$,

\begin{equation}\label{eq:cost-pos}
  \sum_{c\in\cC}p_c\left\langle\bd{\pi}_t(c),\bd{\psi}(c)\right\rangle
  \;\ge\;\sum_{c\in\cC}p_c\left\langle\bd{\pi}_t(c),\check{\bd{\psi}}_t(c)\right\rangle=0 .
\end{equation}

\smallskip
\noindent\emph{Step 3 (conclusion).}
By linearity of the value and constraint functionals,
\begin{equation}\label{eq:lag-id}
  \sum_{c\in\cC}p_c\left\langle\bd{\pi}_t(c),\bd{r}(c)\right\rangle
  =\cL_{\lambda^\star}(\bd{\pi}_t)
   +\lambda^\star\sum_{c\in\cC}p_c\left\langle\bd{\pi}_t(c),\bd{\psi}(c)\right\rangle .
\end{equation}
Substituting~\eqref{eq:lag-opt} and~\eqref{eq:cost-pos} and using $\lambda^\star\ge 0$,
\[
  \sum_{c\in\cC}p_c\left\langle\bd{\pi}_t(c),\bd{r}(c)\right\rangle
  = v^\star
    +\lambda^\star\underbrace{\sum_{c\in\cC}p_c\left\langle\bd{\pi}_t(c),\bd{\psi}(c)\right\rangle}_{\ge 0}
  \;\ge\; v^\star
  =\sum_{c\in\cC}p_c\left\langle\bd{\pi}^\star(c),\bd{r}(c)\right\rangle ,
\]
where the last equality is~\eqref{eq:cs-offline} (recall
$\cL_{\lambda^\star}(\bd{\pi}^\star)=v^\star$ and
$\lambda^\star\sum_{c\in\cC}p_c\langle\bd{\pi}^\star(c),\bd{\psi}(c)\rangle=0$).
Rearranging yields
$\sum_{c\in\cC}p_c\left\langle\bd{\pi}^\star(c)-\bd{\pi}_t(c),\bd{r}(c)\right\rangle\le 0$,
which is the claim.
\end{proof}

With all of this in hand we are ready to prove the main theorem.

\ThmOPALPPerf*

\begin{proof}[Theorem~\ref{Thm:OPALP-Perf}]
We assess each metric separately.

\paragraph{Regret.}
Recall the good event $\cG\cE$ of Assumption~\ref{Asp:estimation_oracl}. Then
\begin{align*}
   \cR_T
   &= T\,v^\star - \lE\!\left[\sum_{t=1}^{T} r_{t}(c_{t},a_t)\right] \\
   &= \lE\!\left[ \sum_{t=1}^T\sum_{c \in \cC} p_c\Big(\left\langle \bd{\pi}^\star(c), \bd{r}(c)\right\rangle - \left\langle \bd{\pi}_t(c), \bd{r}(c)\right\rangle \Big)\right] \\
   &= \lE\!\left[ \sum_{t=1}^T \sum_{c \in \cC} p_c \Big( \left\langle \bd{\pi}^\star(c), \bd{r}(c)\right\rangle - \left\langle \bd{\pi}_t(c), \bd{r}(c)\right\rangle \Big) \,\Big|\, \cG\cE\right]\lP(\cG\cE) \\
   &\qquad+ \lE\!\left[ \sum_{t=1}^T \sum_{c \in \cC} p_c \Big( \left\langle \bd{\pi}^\star(c), \bd{r}(c)\right\rangle - \left\langle \bd{\pi}_t(c), \bd{r}(c)\right\rangle \Big) \,\Big|\, \cG\cE^c\right]\lP(\cG\cE^c) \\
   &\leq \lE\!\left[ \sum_{t=1}^T \sum_{c \in \cC} p_c \Big( \left\langle \bd{\pi}^\star(c), \bd{r}(c)\right\rangle - \left\langle \bd{\pi}_t(c), \bd{r}(c)\right\rangle \Big) \,\Big|\, \cG\cE\right]  + T\delta \\
   &\overset{(a)}{\leq} \lE\!\left[ \sum_{t=1}^T \xi_t(\pi_{t},\delta)\, \indicator{ \xi_t(\pi_{t},\delta) \geq \Delta^\star}\right]  + \frac{1}{T},
\end{align*}
where $(a)$ follows from the choice $\delta = 1/T^2$, from~\cref{prop:optimism}, from~\cref{prop:OPALP_Delta_star_and_error}, and from~\cref{prop:IeqIstarNoregret}. We bound the last expression in two complementary ways.

\medskip
\noindent\textit{(i) Gap-dependent bound.}
Whenever $\xi_t(\pi_t,\delta)\geq\Delta^\star$ we have $\xi_t(\pi_t,\delta)\leq \xi_t(\pi_t,\delta)^2/\Delta^\star$; moreover, by Jensen's inequality,
\begin{align*}
   \xi_t(\pi_t,\delta)^2
   =\left(\lE_{\substack{c_t \sim \cP_c,\\ a_t \sim \pi_t}}\bigl[\varepsilon_t(c_t,a_t)\bigr]\right)^2
   \leq \lE_{\substack{c_t \sim \cP_c,\\ a_t \sim \pi_t}}\bigl[\varepsilon_t(c_t,a_t)^2\bigr].
\end{align*}
Therefore
\begin{align*}
   \cR_T
   &\leq \lE\!\left[\sum_{t=1}^T \frac{\xi_t(\pi_t,\delta)^2}{\Delta^\star}\right] + \frac{1}{T}
    \leq \frac{1}{\Delta^\star}\,\lE\!\left[\sum_{t=1}^T \varepsilon_t(c_t,a_t)^2\right] + \frac{1}{T}
    \leq \cO\!\left(\frac{\log(T)}{\Delta^\star}\right),
\end{align*}
where the last inequality uses Assumption~\ref{Asp:estimation_oracl}.

\medskip
\noindent\textit{(ii) Worst-case bound (independent of $\Delta^\star$).}
Dropping the indicator, $\xi_t(\pi_t,\delta)\,\indicator{\xi_t(\pi_t,\delta)\geq\Delta^\star}\leq \xi_t(\pi_t,\delta)$, and applying the Cauchy--Schwarz inequality exactly as in the constraint-violation bound below,
\begin{align*}
   \cR_T
   &\leq \lE\!\left[\sum_{t=1}^T \xi_t(\pi_t,\delta)\right] + \frac{1}{T}
    \leq \lE\!\left[\sqrt{T\sum_{t=1}^T \xi_t(\pi_t,\delta)^2}\right] + \frac{1}{T}
    \leq \Tilde{\cO}\!\left(\sqrt{T}\right),
\end{align*}
again by Assumption~\ref{Asp:estimation_oracl}. This bound holds for every value of $\Delta^\star$.

\medskip
\noindent Combining (i) and (ii) yields the stated regret bound,
\begin{align*}
   \cR_T \leq \cO\!\left(\min\!\left\{\frac{\log(T)}{\Delta^\star},\ \sqrt{T\log(T)}\right\}\right).
\end{align*}

\paragraph{Constraint violation.}
By~\cref{prop:cost_erroR}, the per-round expected cost of the policy played by \textbf{OPALP} is upper bounded by the global estimation error $\xi_t(\pi_t,\delta)$. The constraint-violation bound then follows:
\begin{align*}
    \cV_T &= \lE\!\left[ \sum_{t=1}^T \psi(c_t,a_t)\right] \\
          &= \lE\!\left[ \sum_{t=1}^T \sum_{c \in \cC} p_c\left\langle \bd{\pi}_t(c), \bd{\psi}(c) \right\rangle\right] \\
          &\leq \lE\!\left[ \sum_{t=1}^T \xi_t(\pi_{t},\delta) \right] && (\text{\cref{prop:cost_erroR}})\\
          &\leq \lE\!\left[ \sqrt{T \sum_{t=1}^T \xi_t(\pi_{t},\delta)^2 }\right] && (\text{Cauchy--Schwarz}) \\
          &\leq \Tilde{\cO}\!\left( \sqrt{T}\right) && (\text{Assumption~\ref{Asp:estimation_oracl}}).
\end{align*}

\paragraph{Role of non-degeneracy.}
\cref{lem:feasible_approx_LP} and~\cref{prop:cost_erroR,prop:optimism} only use the fact that the benchmark problem~\eqref{eq:oracle} is feasible: in their proofs, $\pi^\star$ may be any optimal solution of~\eqref{eq:fluid_lp}, and neither its uniqueness nor the linear independence of its active constraints is invoked. The worst-case regret bound (ii) follows from~\cref{prop:optimism} alone: on $\cG\cE$, every term of the sum defining the regret is at most $\xi_t(\pi_t,\delta) \geq 0$, while on $\cG\cE^c$ the sum is at most $T$, so that
\begin{align*}
   \cR_T \;\leq\; \lE\!\left[\sum_{t=1}^T \xi_t(\pi_t,\delta)\right] + T\delta
   \;=\; \lE\!\left[\sum_{t=1}^T \xi_t(\pi_t,\delta)\right] + \frac{1}{T},
\end{align*}
without resorting to the indicator, i.e., without~\cref{prop:OPALP_Delta_star_and_error,prop:IeqIstarNoregret}. Likewise, the constraint-violation bound only relies on~\cref{prop:cost_erroR}. Hence both worst-case bounds hold under Assumptions~\ref{Asp:mean_value_function} and~\ref{Asp:estimation_oracl} as soon as~\eqref{eq:oracle} is feasible, with or without Slater's condition. Non-degeneracy is used exclusively in the gap-dependent bound (i), through~\cref{lem:subotimality_characterisation} and~\cref{prop:OPALP_Delta_star_and_error,prop:IeqIstarNoregret}.
\end{proof}

\subsection{OPALP and Contextual Bandits with Knapsack (CBwK)}
\label{sec:OPALP_perf_CBwK_proof}
 \ThmOPALPCBwK*

\begin{proof}[Corollary~\ref{thm:OPALP_perf_CBwK}]
Let $\tau$ be the round at which the budget is exhausted, capped at the
horizon:
\begin{align*}
   \tau := \min \left\{ t \in [T] : \sum_{s=1}^t w_s(c_s,a_s) \geq B \right\}
   \wedge T .
\end{align*}
The regret decomposes as
\begin{align*}
     \cR^{\text{CBwK}}_T
     = \overbrace{\lE \left[\sum_{t=1}^{\tau}
       \bigl( v^\star - r(c_t,a_t) \bigr)\right]}^{\cR^{\mathrm{pre}}}
     + \overbrace{\lE \left[ (T-\tau)\, v^\star\right]}^{\cR^{\mathrm{post}}} .
\end{align*}
Throughout, write $v_t := \sum_{c \in \cC} p_c \dotprod{\bd{\pi}_t(c)}{\bd{\psi}(c)}$
for the expected cost of the policy played at round $t$, and let $\cG\cE$
denote the good event of Assumption~\ref{Asp:estimation_oracl}.

\paragraph{A martingale correction.}
Since $\pi_t$ is $\cH_{t-1}$-measurable and $c_t \sim \cP_\cC$ is independent
of $\cH_{t-1}$, we have $\lE\left[\psi_t(c_t,a_t) \mid \cH_{t-1}\right] = v_t$.
Hence $D_t := \psi_t(c_t,a_t) - v_t$ is a martingale difference sequence with
$\abs{D_t} \leq 2$ (as $\psi_t \in [-1,1]$), and $M_t := \sum_{s \leq t} D_s$
is a martingale. Since $\tau \leq T$ is a bounded stopping time, optional
stopping yields
$\lE\left[M_\tau^2\right] = \lE\left[\sum_{s \leq \tau} D_s^2\right] \leq 4T$,
whence
\begin{align}
    \lE \abs{M_\tau}
    \;\leq\; \sqrt{\lE\left[M_\tau^2\right]}
    \;\leq\; 2\sqrt{T} .
    \label{eq:CBwK_martingale}
\end{align}
This step is needed because feasibility of $\pi_t$ in
$LP(\hat r_t, \check\psi_t)$ controls only the expected cost $v_t$,
and not the realized sum $\sum_{s \leq \tau} \psi_s(c_s,a_s)$; the two differ
exactly by $M_\tau$.

\paragraph{For the $\cR^{\mathrm{post}}$ term:}
On the event $\{\tau < T\}$ the budget is exhausted, so
\begin{align*}
    \sum_{s=1}^{\tau} \psi_s(c_s,a_s)
    = \sum_{s=1}^{\tau} w_s(c_s,a_s) - b\tau
    \;\geq\; B - b\tau
    \;=\; b(T-\tau) ,
\end{align*}
while on $\{\tau = T\}$ we trivially have $b(T-\tau) = 0$. Hence, pathwise,
\begin{align*}
    b(T-\tau)
    \;\leq\; \left(\sum_{s=1}^{\tau} \psi_s(c_s,a_s)\right)_{\!+}
    \;\leq\; \abs{M_\tau} + \left(\sum_{s=1}^{\tau} v_s\right)_{\!+},
\end{align*}
using $(x+y)_+ \leq \abs{x} + (y)_+$. On the event $\cG\cE$,
Proposition~\ref{prop:cost_erroR}
gives $v_s \leq \xi_s(\pi_s,\delta)$ with $\xi_s(\pi_s,\delta) \geq 0$, so
that $\left(\sum_{s \leq \tau} v_s\right)_+ \leq
\sum_{s \leq T} \xi_s(\pi_s,\delta)$; on $\cG\cE^c$ we bound the sum crudely by
$T$, contributing $T\delta = 1/T$ for $\delta = 1/T^2$. Moreover,
\begin{align*}
    \lE \left[ \sum_{s=1}^{T} \xi_s(\pi_s,\delta) \right]
    &\leq \sqrt{T \, \lE \left[\sum_{s=1}^{T} \xi_s(\pi_s,\delta)^2\right]}
        && (\text{Cauchy--Schwarz})\\
    &\leq \sqrt{T \, \lE \left[\sum_{s=1}^{T}
        \varepsilon_s(c_s,a_s,\delta)^2\right]}
        && (\text{Jensen, Definition~\ref{def:global_error}})\\
    &\leq \Tilde{\cO}(\sqrt{T})
        && (\text{Assumption~\ref{Asp:estimation_oracl}}).
\end{align*}
Combining the last three displays with~\eqref{eq:CBwK_martingale},
\begin{align*}
     b \, \lE [T- \tau] \;\leq\; \Tilde{\cO}(\sqrt{T})
     \qquad \implies \qquad
     \cR^{\mathrm{post}} = \lE\left[(T-\tau)\,v^\star\right]
     \;\leq\; \frac{v^\star}{b}\, \Tilde{\cO}(\sqrt{T}) .
\end{align*}

\paragraph{For the $\cR^{\mathrm{pre}}$ term:}
Write
\begin{align*}
    v^\star - r(c_t,a_t)
    = \Bigl( v^\star - \sum_{c \in \cC} p_c \dotprod{\bd{\pi}_t(c)}{\bd{r}(c)} \Bigr)
    + \Bigl( \sum_{c \in \cC} p_c \dotprod{\bd{\pi}_t(c)}{\bd{r}(c)} - r(c_t,a_t) \Bigr).
\end{align*}
The second bracket is a bounded martingale difference (again since $\pi_t$ is
$\cH_{t-1}$-measurable and $c_t \perp \cH_{t-1}$), so by optional stopping its
sum up to the bounded stopping time $\tau$ has zero expectation. For the
first bracket, we bound its sum up to $\tau$ by the sum of its positive parts
up to $T$ and proceed exactly as in the proof of
Theorem~\ref{Thm:OPALP-Perf}: on $\cG\cE$,
Proposition~\ref{prop:IeqIstarNoregret} gives a zero contribution whenever
$\cI_t = \cI^\star$, while
Propositions~\ref{prop:optimism} and~\ref{prop:OPALP_Delta_star_and_error}
give the bound
$\xi_t(\pi_t,\delta)\,\indicator{\xi_t(\pi_t,\delta) \geq \Delta^\star}$
otherwise. This yields
\begin{align*}
    \cR^{\mathrm{pre}}
    = \cO\!\left(
      \min\left\{ \frac{\Log{T}}{\Delta^\star},\; \sqrt{T \Log{T}} \right\}
      \right)
    = \Tilde{\cO}(\sqrt{T}) .
\end{align*}
As a conclusion,
\begin{align*}
     \cR^{\text{CBwK}}_T
     = \Tilde{\cO} \left( \Bigl(1 + \frac{v^\star}{b}\Bigr) \sqrt{T}\right).
\end{align*}
\end{proof}

\paragraph{Discussion: why the logarithmic rate does not transfer to hard budgets.}
The $\sqrt{T}$ rate of~\cref{thm:OPALP_perf_CBwK} comes only from early stopping. In the proof above, the regret accumulated before the budget is exhausted, $\cR^{\mathrm{pre}}$, is still $\cO\big(\min\{\log(T)/\Delta^\star,\, \sqrt{T\log(T)}\}\big)$; the remaining term $\cR^{\mathrm{post}}$ is the cumulative overspending, converted at rate $v^\star/b$, which stems from cost fluctuations and from the optimistic cost estimates under a \emph{static} constraint. Indeed, on rounds where $\cI_t = \cI^\star$, \cref{prop:IeqIstarNoregret} yields no regret precisely because a binding constraint is saturated in its optimistic form, so that the true expected cost of the played policy may exceed the constraint by up to $\xi_t(\pi_t,\delta)$: under a soft constraint this is the $\tilde{\cO}(\sqrt{T})$ violation, and under a hard budget it becomes early stopping. This is consistent with~\citet{li2021symmetry}, who argue that a static right-hand side yields an $\Omega(\sqrt{T})$ term under hard budgets and therefore re-solve their LP with the remaining budget, as do~\citet{wu2015algorithmslogarithmicsublinearregret} and~\citet{Chen_NEURIPS2024}. Instance-dependent guarantees under hard budgets are known with known cost functions~\citep{wu2015algorithmslogarithmicsublinearregret,Chen_NEURIPS2024} and, in the linear case, under best-arm-optimality with a single resource~\citep{NEURIPS2021_c3395dd4}; with unknown rewards and costs in general function classes, the question is open to our knowledge. A natural route, left for future work, is to combine the optimistic LP of \textbf{OPALP} with re-solving on the remaining budget once the active set is stable.

\subsection{Complements: the Sensitivity $\cL(\cI)$ and a Stronger Violation Metric}
\label{sec:complements}

This section gathers two complements to the main analysis: an explicit bound on the performance sensitivity of~\cref{def:Perf_I}, and a bound on a violation metric stronger than $\cV_T$. For a candidate set $\cI \in \mathfrak{B}$, we say that action $a$ is \emph{free} in context $c$ if $(c,a) \notin \cI$, that is, if $\pi(c,a)$ is not forced to zero in $\Gamma(s,\cI)$.

\begin{proposition}[Explicit bound on $\cL(\cI)$]
\label{prop:explicit_L}
Consider the single-constraint program~\eqref{eq:fluid_lp} and let $\cI \in \mathfrak{B}$.
\begin{itemize}
    \item[(i)] If $\textbf{GC} \notin \cI$, then every context has exactly one free action, and $\cL(\cI) = 0$.
    \item[(ii)] If $\textbf{GC} \in \cI$, then every context has exactly one free action, except one context $c_\cI$, which has exactly two free actions $a \neq a'$. Moreover, $\psi(c_\cI,a) \neq \psi(c_\cI,a')$ and
    \[
    \cL(\cI) \;\leq\; \frac{\abs{r(c_\cI,a) - r(c_\cI,a')}}{\abs{\psi(c_\cI,a) - \psi(c_\cI,a')}} .
    \]
\end{itemize}
\end{proposition}

\begin{proof}[Proposition~\ref{prop:explicit_L}]
We use the notation of the proof of~\cref{Prop:L(I)}: $\Pi_\cI := \{\pi \in \Pi : \pi(c,a) = 0 \ \forall (c,a) \in \cJ \cap \cI\}$ and, for $s \geq s(\cI)$, $z_{\cI}(s) := \max_{\pi \in \Gamma(s,\cI)} \sum_{c \in \cC} p_c \langle \bd{\pi}(c), \bd{r}(c) \rangle$. Let $n_c$ denote the number of actions of context $c$ that are not free. By Step~0 of that proof, $n_c \leq \abs{\cA} - 1$ for every $c \in \cC$.

\smallskip
\noindent\emph{Case (i).} If $\textbf{GC} \notin \cI$, then $\sum_{c \in \cC} n_c = \abs{\cI} = \abs{\cC}\,(\abs{\cA} - 1)$, so that $n_c = \abs{\cA} - 1$ for every $c$: each context has a single free action, and $\Pi_\cI$ reduces to the deterministic policy $\pi_\cI$ that plays this action. Hence $\Gamma(s,\cI) = \{\pi_\cI\}$ for every $s \geq s(\cI)$, the function $z_{\cI}$ is constant, and $\cL(\cI) = 0$ by~\cref{def:Perf_I}.

\smallskip
\noindent\emph{Case (ii).} If $\textbf{GC} \in \cI$, then $\sum_{c \in \cC} n_c = \abs{\cC}\,(\abs{\cA} - 1) - 1$, so that $n_c = \abs{\cA} - 1$ for all contexts but one, denoted by $c_\cI$, for which $n_{c_\cI} = \abs{\cA} - 2$. Let $a \neq a'$ be the two free actions of $c_\cI$. Then $\Pi_\cI = \{\pi_\theta : \theta \in [0,1]\}$, where $\pi_\theta$ plays the unique free action in every context $c \neq c_\cI$ and, in context $c_\cI$, plays $a$ with probability $\theta$ and $a'$ with probability $1 - \theta$. Along this segment, the expected cost $g(\theta) := \sum_{c \in \cC} p_c \langle \bd{\pi}_\theta(c), \bd{\psi}(c) \rangle$ and the expected reward $f(\theta) := \sum_{c \in \cC} p_c \langle \bd{\pi}_\theta(c), \bd{r}(c) \rangle$ are affine in $\theta$, with respective slopes
\[
\sigma_\psi := p_{c_\cI} \bigl( \psi(c_\cI,a) - \psi(c_\cI,a') \bigr)
\qquad \text{and} \qquad
\sigma_r := p_{c_\cI} \bigl( r(c_\cI,a) - r(c_\cI,a') \bigr).
\]
Since $\cI$ forms a basic index set (\cref{def:candidate_sets}), the linear system made of the simplex equalities, of the equalities $\pi(c,a) = 0$ for $(c,a) \in \cJ \cap \cI$, and of the generic constraint taken at equality has a unique solution. Its solutions are exactly the points $\pi_\theta$, $\theta \in \lR$, such that $g(\theta) = 0$; uniqueness therefore requires $\sigma_\psi \neq 0$, that is, $p_{c_\cI} > 0$ and $\psi(c_\cI,a) \neq \psi(c_\cI,a')$. Let $\theta_0$ denote the root of $g$, so that $g(\theta) = \sigma_\psi (\theta - \theta_0)$. For every $s \geq s(\cI)$,
\begin{align*}
\Gamma(s,\cI) &= \bigl\{ \pi_\theta : \theta \in [0,1],\ \abs{g(\theta)} \leq s \bigr\} = \bigl\{ \pi_\theta : \theta \in \Theta(s) \bigr\}, \\
\text{where} \quad \Theta(s) &:= \Bigl[ \max\Bigl\{ 0,\ \theta_0 - \frac{s}{\abs{\sigma_\psi}} \Bigr\},\ \min\Bigl\{ 1,\ \theta_0 + \frac{s}{\abs{\sigma_\psi}} \Bigr\} \Bigr].
\end{align*}
Both endpoints of the nonempty interval $\Theta(s)$ are $1/\abs{\sigma_\psi}$-Lipschitz functions of $s$, and $z_{\cI}(s) = \max_{\theta \in \Theta(s)} f(\theta)$ is attained at the right endpoint if $\sigma_r \geq 0$ and at the left endpoint otherwise. Since $f$ is affine with slope $\sigma_r$, we obtain, for all $s(\cI) \leq s_1 < s_2$,
\[
z_{\cI}(s_2) - z_{\cI}(s_1) \;\leq\; \frac{\abs{\sigma_r}}{\abs{\sigma_\psi}}\, (s_2 - s_1),
\]
and~\cref{def:Perf_I} yields $\cL(\cI) \leq \abs{\sigma_r} / \abs{\sigma_\psi}$, which is the claim since $p_{c_\cI}$ cancels out.
\end{proof}

In words, $\cL(\cI)$ is at most the reward-to-cost exchange rate between the two actions among which $\cI$ lets the policy randomize, and it vanishes when $\cI$ pins down a deterministic policy. In Example~\ref{egs:toy_example}, case (i) gives $\cL(\cI_2) = \cL(\cI_3) = 0$, as computed there.

\begin{proposition}[A stronger violation metric]
\label{prop:stronger_violation}
Let $v_t := \sum_{c \in \cC} p_c \langle \bd{\pi}_t(c), \bd{\psi}(c) \rangle$ denote the expected cost of the policy played by \textbf{OPALP} at round $t$. Under Assumptions~\ref{Asp:mean_value_function} and~\ref{Asp:estimation_oracl}, if the benchmark problem~\eqref{eq:oracle} is feasible, then
\begin{align*}
\lE\!\left[ \sum_{t=1}^{T} (v_t)_{+} \right]
&\;\leq\; \lE\!\left[ \sum_{t=1}^{T} \xi_t(\pi_t,\delta) \right] + \frac{1}{T}, \\
\lE\!\left[ \Bigl( \sum_{t=1}^{T} \psi_t(c_t,a_t) \Bigr)_{\!+} \right]
&\;\leq\; \lE\!\left[ \sum_{t=1}^{T} \xi_t(\pi_t,\delta) \right] + 2\sqrt{T} + \frac{1}{T},
\end{align*}
and both right-hand sides are $\tilde{\cO}(\sqrt{T})$.
\end{proposition}

Since $\cV_T \leq \lE\bigl[ \bigl( \sum_{t=1}^{T} \psi_t(c_t,a_t) \bigr)_{+} \bigr]$, this result strengthens the violation bound of~\cref{Thm:OPALP-Perf}: the first inequality rules out cancellations between rounds with positive and negative expected costs, and the second one cancellations between trajectories that overspend and trajectories that underspend.

\begin{proof}[Proposition~\ref{prop:stronger_violation}]
Recall that the widths $\varepsilon_t$, hence the errors $\xi_t(\pi_t,\delta)$, are non-negative. On the event $\cG\cE$, \cref{prop:cost_erroR} gives $v_t \leq \xi_t(\pi_t,\delta)$, hence $(v_t)_+ \leq \xi_t(\pi_t,\delta)$, for all $t \in [T]$; on $\cG\cE^c$, we use $(v_t)_+ \leq 1$. Since $\lP(\cG\cE^c) \leq \delta = 1/T^2$, the first inequality follows. For the second one, let $D_t := \psi_t(c_t,a_t) - v_t$ and $M_T := \sum_{t=1}^{T} D_t$. As in the proof of~\cref{thm:OPALP_perf_CBwK}, $(D_t)_t$ is a martingale difference sequence with $\abs{D_t} \leq 2$, so that $\lE \abs{M_T} \leq \sqrt{\lE[M_T^2]} = \sqrt{\lE[\sum_{t=1}^{T} D_t^2]} \leq 2\sqrt{T}$; this is~\eqref{eq:CBwK_martingale} with $\tau = T$. Using $(x+y)_+ \leq \abs{x} + (y)_+$ and $\bigl( \sum_t v_t \bigr)_+ \leq \sum_t (v_t)_+$,
\[
\Bigl( \sum_{t=1}^{T} \psi_t(c_t,a_t) \Bigr)_{\!+}
= \Bigl( M_T + \sum_{t=1}^{T} v_t \Bigr)_{\!+}
\;\leq\; \abs{M_T} + \sum_{t=1}^{T} (v_t)_+ ,
\]
and taking expectations gives the second inequality. Finally, $\lE[\sum_{t=1}^{T} \xi_t(\pi_t,\delta)] = \tilde{\cO}(\sqrt{T})$ by the Cauchy--Schwarz inequality, Jensen's inequality and~\cref{Asp:estimation_oracl}, exactly as in the proof of~\cref{Thm:OPALP-Perf}.
\end{proof}

\section{Computational Complexity}
\label{sec:saving_computation}

$\textbf{Lazy-OPALP}$ employs a reduced update frequency compared to its
vanilla counterpart, $\textbf{OPALP}$. Define the \emph{clipped} estimation
errors
\[
\bar{\varepsilon}_t(c,a,\delta) := \max\left\{ \varepsilon_t(c,a,\delta),\; \frac{1}{T} \right\},
\qquad \forall (c,a) \in \cC \times \cA .
\]
The policy optimization step is triggered only when the clipped estimation
error at some context--action pair has shrunk by a factor of $\sqrt{2}$ since
the last update. Between such events, the policy and estimators
$\{\hat{r}_t, \check{\psi}_t\}$ from the most recent update are retained.
Since $\bar{\varepsilon}_t(c,a,\delta) \in [1/T,\, 2]$, each pair can trigger
at most $\log_{\sqrt{2}}(2T)$ updates, so this scheme reduces the number of
LP solves to at most $\cO(\log T)$ over the horizon $T$.

{
  \renewcommand{\thealgocf}{}
  \begin{algorithm2e}[h]
    \SetAlgorithmName{Lazy-OPALP}{}{}
    \caption{Lazy \underline{OP}timistic \underline{A}pproximation of \underline{L}inear \underline{P}rogramming}
    \label{alg:LazyOPALP}
    \DontPrintSemicolon
    \textbf{Inputs:} action set $\cA$, context set $\cC$, distribution $\cP_\cC$. \;
    Initialize $\tau \gets 1$ \tcp*{last round at which the policy was updated}
    \For{$t = 1$ \KwTo $T$}{
        Observe the context $c_t$.\;
        \textbf{Estimation:} Construct estimators $\{\hat{r}_t, \check{\psi}_t\}$ via the regression oracles $\{\Omega_r, \Omega_\psi\}$, and set $\bar{\varepsilon}_t(c,a,\delta) \gets \max\{\varepsilon_t(c,a,\delta),\, 1/T\}$ for all $(c,a) \in \cC \times \cA$.\;
        \textbf{Policy Optimization:} Compute the policy $\pi_t$ as follows: \;
        \uIf{$\exists\, (c, a) \in \cC \times \cA \;\text{such that}\; \bar{\varepsilon}_t(c, a, \delta) < \dfrac{\bar{\varepsilon}_\tau(c, a, \delta)}{\sqrt{2}}$}{
            $\pi_t \gets \argmax \; \mathrm{LP}(\hat{r}_t, \check{\psi}_t)$\;
            $\tau \gets t$\;
        }
        \Else{
            $\pi_t \gets \pi_\tau$\;
        }
        \textbf{Sampling:} Play an action $a_t \sim \bd{\pi}_t(c_t)$.\;
        \textbf{Feedback:} Observe reward $r_t(c_t, a_t)$ and cost $\psi_t(c_t, a_t)$.\;
        \textbf{History Update:} $\mathcal{H}_t \gets \mathcal{H}_{t-1} \cup \{c_t, a_t, r_t(c_t, a_t), \psi_t(c_t, a_t)\}$.\;
    }
  \end{algorithm2e}
}

\paragraph{Update count.}
Fix a pair $(c,a)$. Each update triggered by $(c,a)$ requires
$\bar{\varepsilon}_t(c,a,\delta) < \bar{\varepsilon}_\tau(c,a,\delta)/\sqrt{2}$,
i.e., the clipped width of that pair shrinks by a factor of at least
$\sqrt{2}$ relative to its value at the previous update. Since the clipped
width takes values in $[1/T, 2]$, the pair $(c,a)$ can trigger at most
$\log_{\sqrt{2}}(2T) = \cO(\log T)$ updates over the horizon. Summing over
the (finitely many) pairs, the total number of LP solves is $\cO(\log T)$.

\paragraph{Preservation of the guarantees.}
Notably, this reduction in update frequency does not deteriorate the
theoretical guarantees: the analysis and the characterization of the
saturating constraint set remain valid exactly as in the non-lazy case.
Consequently, the logarithmic and $\widetilde{\cO}(\sqrt{T})$ bounds are
intrinsically tied to the respective bounds of
\[
\mathbb{E} \!\left[ \sum_{t=1}^T \xi_t(\pi_t, \delta)^2 \right]
\quad \text{and} \quad
\mathbb{E} \!\left[ \sum_{t=1}^T \xi_t(\pi_t, \delta) \right],
\]
where
\[
\xi_t(\pi_t, \delta) := \sum_{c \in \cC} \sum_{a \in \cA} p_c \, \pi_t(c, a) \, \varepsilon_{\tau_t}(c, a, \delta) ,
\]
and $\tau_t$ denotes the most recent round prior to $t$ at which a policy
update occurred (so that $\pi_t = \pi_{\tau_t}$ is computed from the
estimators of round $\tau_t$, whose widths govern its guarantees). By
negation of the trigger condition at every non-update round between $\tau_t$
and $t$, we have
\[
\bar{\varepsilon}_{\tau_t}(c, a, \delta) \;\leq\; \sqrt{2}\, \bar{\varepsilon}_t(c, a, \delta),
\qquad \forall (c,a) \in \cC \times \cA ,
\]
and moreover $\varepsilon_{\tau_t} \leq \bar{\varepsilon}_{\tau_t}$ and
$\bar{\varepsilon}_t \leq \varepsilon_t + 1/T$ by the definition of the
clipping. Under $\textbf{Lazy-OPALP}$, using $(x+y)^2 \leq 2x^2 + 2y^2$, we
obtain
{\small\thickmuskip=3mu plus 2mu\medmuskip=2mu plus 1mu
\begin{align*}
    \mathbb{E} \!\left[ \sum_{t=1}^T \xi_t(\pi_t, \delta)^2 \right]
    &\leq \mathbb{E} \!\left[ \sum_{t=1}^T \sum_{c \in \cC} \sum_{a \in \cA} p_c \, \pi_t(c, a) \, \varepsilon_{\tau_t}(c, a, \delta)^2 \right]
    && (\text{Jensen's inequality}) \\
    &\leq \mathbb{E} \!\left[ 2 \sum_{t=1}^T \sum_{c \in \cC} \sum_{a \in \cA} p_c \, \pi_t(c, a) \, \bar{\varepsilon}_t(c, a, \delta)^2 \right]
    && (\varepsilon_{\tau_t}^2 \leq \bar{\varepsilon}_{\tau_t}^2 \leq 2 \bar{\varepsilon}_t^2) \\
    &\leq \mathbb{E} \!\left[ 4 \sum_{t=1}^T \sum_{c \in \cC} \sum_{a \in \cA} p_c \, \pi_t(c, a) \, \varepsilon_t(c, a, \delta)^2 \right] + \frac{4}{T}
    && (\bar{\varepsilon}_t^2 \leq 2\varepsilon_t^2 + 2/T^2) \\
    &= \mathbb{E} \!\left[ 4 \sum_{t=1}^T \varepsilon_t(c_t, a_t, \delta)^2 \right] + \frac{4}{T}
    && (\text{tower rule, } c_t \perp \cH_{t-1},\, a_t \sim \pi_t(c_t)) \\
    &\leq \cO(\log T)
    && (\cref{Asp:estimation_oracl}), \\[0.4em]
    \mathbb{E} \!\left[ \sum_{t=1}^T \xi_t(\pi_t, \delta) \right]
    &= \mathbb{E} \!\left[ \sum_{t=1}^T \sum_{c \in \cC} \sum_{a \in \cA} p_c \, \pi_t(c, a) \, \varepsilon_{\tau_t}(c, a, \delta) \right] \\
    &\leq \mathbb{E} \!\left[ \sqrt{2} \sum_{t=1}^T \sum_{c \in \cC} \sum_{a \in \cA} p_c \, \pi_t(c, a) \, \varepsilon_t(c, a, \delta) \right] + \sqrt{2}
    && (\varepsilon_{\tau_t} \leq \sqrt{2}\,\bar{\varepsilon}_t \leq \sqrt{2}\,\varepsilon_t + \sqrt{2}/T) \\
    &= \mathbb{E} \!\left[ \sqrt{2} \sum_{t=1}^T \varepsilon_t(c_t, a_t, \delta) \right] + \sqrt{2}
    && (\text{tower rule, } c_t \perp \cH_{t-1},\, a_t \sim \pi_t(c_t)) \\
    &\leq \mathbb{E} \!\left[ \sqrt{2} \, \sqrt{T \sum_{t=1}^T \varepsilon_t(c_t, a_t, \delta)^2} \right] + \sqrt{2}
    && (\text{Cauchy--Schwarz}) \\
    &\leq \widetilde{\cO}(\sqrt{T})
    && (\cref{Asp:estimation_oracl}).
\end{align*}
}%
As a result, the lazy version of the algorithm preserves the same theoretical
guarantees as its vanilla counterpart, up to constant factors.

\textbf{Practical Deployment:} from a practical perspective, the computational burden can be further reduced using standard optimization techniques. Modern LP solvers leverage presolve routines to simplify instances and warm-starting to reuse solutions from similar problems. Moreover, solver tolerances can be relaxed to match estimation accuracy, avoiding unnecessary numerical precision without affecting empirical performance.

\paragraph{Structure of the per-round linear program.}
With a single global constraint, the program~\eqref{eq:optimistic-LP} couples otherwise independent per-context simplices through one linear constraint. Up to a per-context shift of the costs, which makes them non-negative and turns the right-hand side into a capacity (non-negative whenever the program is feasible), it is a linear multiple-choice knapsack problem; this name refers to the form of the linear program, not to a budget setting, and it applies whatever the nature of the constraint (fairness, budget, etc.). Two consequences follow. First, by LP duality (as in the proof of~\cref{prop:IeqIstarNoregret}), there is a multiplier $\lambda_t \geq 0$, minimizing the one-dimensional convex function $\lambda \mapsto \sum_{c \in \cC} p_c \max_{a \in \cA} \{ \hat{r}_t(c,a) - \lambda\, \check{\psi}_t(c,a) \}$, such that every solution of~\eqref{eq:optimistic-LP} only plays, in each context $c$ with $p_c > 0$, actions maximizing the index $\hat{r}_t(c,a) - \lambda_t\, \check{\psi}_t(c,a)$; moreover, a basic solution randomizes in at most one context. Second, the program can be solved exactly without a generic LP solver: by a greedy procedure in $\cO\bigl( \abs{\cC}\,\abs{\cA} \log(\abs{\cC}\,\abs{\cA}) \bigr)$ time, and in $\cO(\abs{\cC}\,\abs{\cA})$ time by the algorithms of~\citet{dyer1984multiplechoice} and~\citet{zemel1984linear}. This lowers the cost of each solve, but it does not remove the trade-off with the lighter primal--dual updates discussed in the main text.

\section{Relaxed Assumptions}
\phantomsection\label{sec:relaxed_assumptions}

\subsection{From Known to Unknown Context Distribution}
\phantomsection\label{sec:unknown_context_distrib}
In the main text, we adopt the known-context-distribution assumption, which is also imposed by our baseline~\citep{guo_2025}, primarily for clarity of presentation; it is not a prerequisite of our approach. Indeed, our method operates entirely on estimated quantities, and the context distribution can be handled in the same manner, which is why this requirement is mild. As noted in~\citet{Chen_NEURIPS2024}, when the context distribution satisfies suitable smoothness properties---for instance, when it belongs to the $\beta_p$-order $L_p$-Hölder smoothness ~\citep{wasserman2019density}--- it can be efficiently estimated via empirical averaging. Concretely, \cref{Asp:estimation_oracl} would then concern estimators of the products $r'(c, a) = p_c \, r(c, a)$ and $\psi'(c, a) = p_c \, \psi(c, a)$, rather than of $r(c, a)$ and $\psi(c, a)$ alone. The remainder of the analysis proceeds in exactly the same spirit, both in the construction of the relevant quantities and in the regret decomposition.
Namely, the offline problem reads as follows:
\begin{equation}
\begin{aligned}
    \mathrm{LP}(r', \psi') := \max_{\pi \in \lR^{\abs{\cA} \times \abs{\cC}}} \;
     \sum_{c \in \cC}  \, \langle \bd{\pi}(c), \bd{r}'(c) \rangle \quad
    \text{s.t.} \quad
    & \sum_{c \in \cC} \, \langle \bd{\pi}(c), \bd{\psi}'(c) \rangle \leq 0, \\
    & \sum_{a \in \cA} \pi(c, a) = 1, \quad \forall\, c \in \cC, \\
    & \pi(c, a) \geq 0, \quad \forall\, c \in \cC,\; \forall\, a \in \cA.
\end{aligned}
\end{equation}
We then assume access to online regression oracles $\{\Omega_{r'}, \Omega_{\psi'}\}$ for the weighted reward and cost functions, producing estimators $\hat{r}'_t$ and $\check{\psi}'_t$ such that, with probability at least $1 - \delta$, the event
\[
\xi := \left\{
\begin{aligned}
&\forall\, t \in [T],\ \forall\, c \in \cC,\ \forall\, a \in \cA:\\
&\quad 0 \leq \hat{r}'_t(c, a) - r'(c, a) \leq \varepsilon_t(c, a, \delta), \\
&\quad 0 \leq \psi'(c, a) - \check{\psi}'_t(c, a) \leq \varepsilon_t(c, a, \delta)
\end{aligned}
\right\}
\]
holds.
We further adapt the key set used in the definitions of the infeasibility and sub-optimality gaps:
{\small
\[
\Gamma'(s, \cI) :=
\left\{
\pi \in \Pi :
\begin{aligned}
&\sum_{c \in \cC}  \, \langle \bd{\pi}(c), \bd{\psi}'(c) \rangle \le s, \\
&
\sum_{c \in \cC}  \, \langle \bd{\pi}(c), \bd{\psi}'(c) \rangle \ge -s \; \text{if }\, \textbf{GC} \in \cI, \\
&\pi(c, a) = 0 \quad \forall\, (c, a) \in \cJ \cap \cI
\end{aligned}
\right\},
\]
}
and the remainder of the analysis carries over unchanged. In particular, since context arrivals are fully observed, the products $r'$ and $\psi'$ are directly estimable from data without ever estimating $p_c$; the linear program written in the primed quantities is identical to~\eqref{eq:fluid_lp}, so the candidate sets (\cref{def:candidate_sets}), the gaps $s(\cI)$, $\rho(\cI)$, and $\Delta^\star$ (\cref{def:infeasibility_gap,def:Perf_I,def:suboptimality_gap}), as well as \cref{lem:feasible_approx_LP,lem:subotimality_characterisation}, \cref{Prop:L(I)}, and \cref{prop:cost_erroR,prop:optimism,prop:OPALP_Delta_star_and_error,prop:IeqIstarNoregret}, hold verbatim with $(r', \psi', \Gamma')$ in place of $(r, \psi, \Gamma)$, and the averaged global estimation error $\xi_t(\pi_t,\delta)$ of \cref{def:global_error} is unchanged. Consequently, \cref{Thm:OPALP-Perf} holds with the same rates: the context distribution is handled implicitly, agnostically, and at no cost in the guarantees. Hence, the known-context-distribution assumption adopted in the main text does not simplify the learning problem; it is made purely for expository purposes.

\subsection{Extension to Multiple Global Constraints}
\phantomsection\label{sec:extending_to_multi_constraints}
Our approach, and in particular the construction underlying the definition of the sub-optimality gap $\Delta^\star$, extends to the case of multiple constraints. Specifically, consider $d$ distinct generic constraints, indexed by $\{\textbf{GC}_1, \dots, \textbf{GC}_d\}$, so that the offline problem reads:
\begin{equation*}
\begin{aligned}
    \mathrm{LP}(r, \psi) := \max_{\pi \in \lR^{\abs{\cA} \times \abs{\cC}}} \;
     \sum_{c \in \cC} p_c \, \langle \bd{\pi}(c), \bd{r}(c) \rangle \quad
    \text{s.t.} \quad
    & \sum_{c \in \cC} p_c \, \langle \bd{\pi}(c), \bd{\psi}_i(c) \rangle \leq 0, \quad \forall\, i \in [d], \\
    & \sum_{a \in \cA} \pi(c, a) = 1, \quad \forall\, c \in \cC, \\
    & \pi(c, a) \geq 0, \quad \forall\, c \in \cC,\; \forall\, a \in \cA,
\end{aligned}
\end{equation*}
where $\bd{\psi}_i(c)$ denotes the mean cost vector of the $i$-th constraint under context $c$. We impose \cref{Asp:oracle_feasibility} on the linear program above, namely that it is feasible and non-degenerate. The estimation oracles now comprise one cost oracle per constraint, $\{\Omega_r, \Omega_{\psi_1}, \dots, \Omega_{\psi_d}\}$, producing estimators $\hat{r}_t$ and $\{\check{\psi}_{i,t}\}_{i \in [d]}$ such that, with probability at least $1-\delta$, the event
\[
\xi := \left\{
\begin{aligned}
&\forall\, t \in [T],\ \forall\, c \in \cC,\ \forall\, a \in \cA:\\
&\quad 0 \leq \hat{r}_t(c, a) - r(c, a) \leq \varepsilon_t(c, a, \delta), \\
&\quad 0 \leq \psi_i(c, a) - \check{\psi}_{i,t}(c, a) \leq \varepsilon_t(c, a, \delta), \quad \forall\, i \in [d]
\end{aligned}
\right\}
\]
holds, with $\sum_{t=1}^{T} \varepsilon_t(c_t, a_t, \delta)^2 = \cO\big(\log\big(\max\{\abs{\cR}, \abs{\Psi_1}, \dots, \abs{\Psi_d}\}/\delta\big)\big)$, where $\Psi_i$ denotes the function class of the $i$-th cost. At each round, \textbf{OPALP} solves $\mathrm{LP}(\hat{r}_t, \check{\psi}_{1,t}, \dots, \check{\psi}_{d,t})$; the feasibility argument of \cref{lem:feasible_approx_LP} applies constraint-wise, since $\check{\psi}_{i,t} \leq \psi_i$ componentwise on $\xi$ implies that $\pi^\star$ remains feasible for the optimistic program.

The combinatorial objects generalize as follows. The inequality constraints of the LP are now indexed by $\{\textbf{GC}_1, \dots, \textbf{GC}_d\} \cup \cJ$, and a candidate set $\cI$ is any subset of $\{\textbf{GC}_1, \dots, \textbf{GC}_d\} \cup \cJ$ that, jointly with the $\abs{\cC}$ simplex equalities, forms a basic index set (\cref{def:candidate_sets}); in particular, $\abs{\cI} = \abs{\cC}\abs{\cA} - \abs{\cC}$, of which up to $d$ indices may correspond to generic constraints. Under the non-degeneracy assumption, the optimal policy $\pi^\star$ remains a non-degenerate vertex characterized by a unique optimal basis $\cI^\star$, where $\textbf{GC}_i \in \cI^\star$ indicates that $\pi^\star$ saturates the $i$-th constraint, and $(c,a) \in \cI^\star \cap \cJ$ indicates that $\pi^\star(c,a) = 0$. The set of pseudo-feasible policies becomes:
{\small
\[
\Gamma(s, \cI) :=
\left\{
\pi \in \Pi :
\begin{aligned}
&\sum_{c \in \cC} p_c \, \langle \bd{\pi}(c), \bd{\psi}_i(c) \rangle \le s, \quad \forall\, i \in [d], \\
&\sum_{c \in \cC} p_c \, \langle \bd{\pi}(c), \bd{\psi}_i(c) \rangle \ge -s \quad \text{if }\, \textbf{GC}_i \in \cI, \\
&\pi(c, a) = 0 \quad \forall\, (c, a) \in \cJ \cap \cI
\end{aligned}
\right\},
\]
}
so that the slack $s$ now relaxes all $d$ constraints simultaneously, and saturation is required only for those constraints indexed in $\cI$. The infeasibility gap $s(\cI)$, the sensitivity $\cL(\cI)$, the performance gap $\rho(\cI)$, and the sub-optimality gap $\Delta(\cI) = \max\{s(\cI), \rho(\cI)\}$ are then defined verbatim from this modified $\Gamma(s, \cI)$, and $\Delta^\star := \min_{\cI \neq \cI^\star} \Delta(\cI)$ remains positive by the same argument as in \cref{lem:subotimality_characterisation}, since the family of candidate sets is finite and non-degeneracy ensures uniqueness of $\cI^\star$.

The analysis carries over with only notational changes. \cref{lem:pi_t_in_Gamma} holds with the multi-constraint $\Gamma$: the played policy $\pi_t$ satisfies each estimated constraint, and the one-sided estimation guarantees transfer this, constraint by constraint, to a $\xi_t(\pi_t,\delta)$-relaxation of each true constraint, yielding $\pi_t \in \Gamma(\xi_t(\pi_t,\delta), \cI_t)$ and hence \cref{prop:OPALP_Delta_star_and_error}. For \cref{prop:IeqIstarNoregret}, the scalar multiplier $\lambda^\star$ is replaced by the optimal dual vector $\bd{\lambda}^\star \in \lR_{\geq 0}^d$, the Lagrangian becomes $\cL_{\bd{\lambda}^\star}(\bd{\pi}) = \sum_{c} p_c \langle \bd{\pi}(c), \bd{r}(c) - \sum_{i \in [d]} \lambda_i^\star \bd{\psi}_i(c) \rangle$, and complementary slackness applies coordinate-wise: for each $i$ with $\lambda_i^\star > 0$, the constraint $\textbf{GC}_i$ is active, hence belongs to $\cI^\star = \cI_t$, and $\pi_t$ saturates it in the optimistic program, so that $\sum_c p_c \langle \bd{\pi}_t(c), \bd{\psi}_i(c) \rangle \geq 0$ term by term. The regret bound of \cref{Thm:OPALP-Perf} therefore holds unchanged, while the constraint-violation bound, applied to each of the $d$ constraints via \cref{prop:cost_erroR}, yields $\cV_T^{(i)} = \Tilde{\cO}(\sqrt{T})$ for every $i \in [d]$, i.e., an $\Tilde{\cO}(d\sqrt{T})$ bound on the aggregate violation. The dependence on $d$ is thus confined to the number of oracles, the cardinality of the candidate family, and this linear factor in the aggregate violation; the rates in $T$ are unaffected.

\subsection{Beyond Finite Context Spaces}
\phantomsection\label{sec:beyond_finite_contexts}
The finiteness of the context set is used in two places: to write the benchmark as the finite linear program~\eqref{eq:fluid_lp}, and to define $\Delta^\star$ as a minimum over its finitely many bases (\cref{def:suboptimality_gap}). We briefly discuss what survives without it, with a known context distribution as in~\citet{guo_2025}.

\paragraph{Algorithm and worst-case bounds.}
With a single constraint, the optimistic program has the threshold structure described in~\cref{sec:saving_computation}: in context $c$, its solution plays an action maximizing $\hat{r}_t(c,a) - \lambda_t\, \check{\psi}_t(c,a)$, up to a randomization on ties, where the scalar $\lambda_t \geq 0$ solves a one-dimensional convex problem. Computing the policy therefore requires expectations over the context distribution, but no enumeration of the contexts. Moreover, the proofs of~\cref{lem:feasible_approx_LP} and of~\cref{prop:cost_erroR,prop:optimism} only involve expectations over contexts, so that the $\tilde{\cO}(\sqrt{T})$ bounds on regret and violation carry over under the same assumptions, with expectations over the context distribution in place of the finite sums (see the last paragraph of the proof of~\cref{Thm:OPALP-Perf}).

\paragraph{Logarithmic rate.}
The instance-dependent rate does not extend directly. With a continuum of contexts, some contexts are typically arbitrarily close to indifference between two actions, so that any direct analogue of $\Delta^\star$ vanishes. This difficulty is not specific to constraints: with general function classes, instance-dependent rates in contextual bandits require additional complexity measures, such as disagreement coefficients, even under a uniform gap~\citep{foster2020instancedependent}. Identifying a continuous analogue of $\Delta^\star$, for instance a margin condition on the Lagrangian index $r(c,a) - \lambda^\star \psi(c,a)$, is an open question.

\section{Details of Experiments}
\label{sec:XP_details}
To corroborate our theoretical results, we conduct several numerical
experiments evaluating the performance of \textbf{OPALP}.

\subsection{Comparison with the State of the Art}
\label{sec:VSexp3}
We compare \textbf{OPALP} against three primal--dual baselines:
\textbf{Optimistic}$^{3}$~\citep{guo_2025},
\textbf{LOE2D}~\citep{guo_2024}, and
\textbf{LagrangeCBwLC}~\citep{slivkins2024contextualbanditspackingcovering},
the latter granted the \emph{true} Slater constant of the instance.
All methods share the same estimators (empirical means with standard
confidence widths); each baseline is tuned in its favor on held-out
seeds, selecting the configuration with the smallest final regret
among those whose final violation is within a fixed band around that
of \textbf{OPALP}.

\begin{figure}[!ht]
    \centering
    \includegraphics[width=\linewidth]{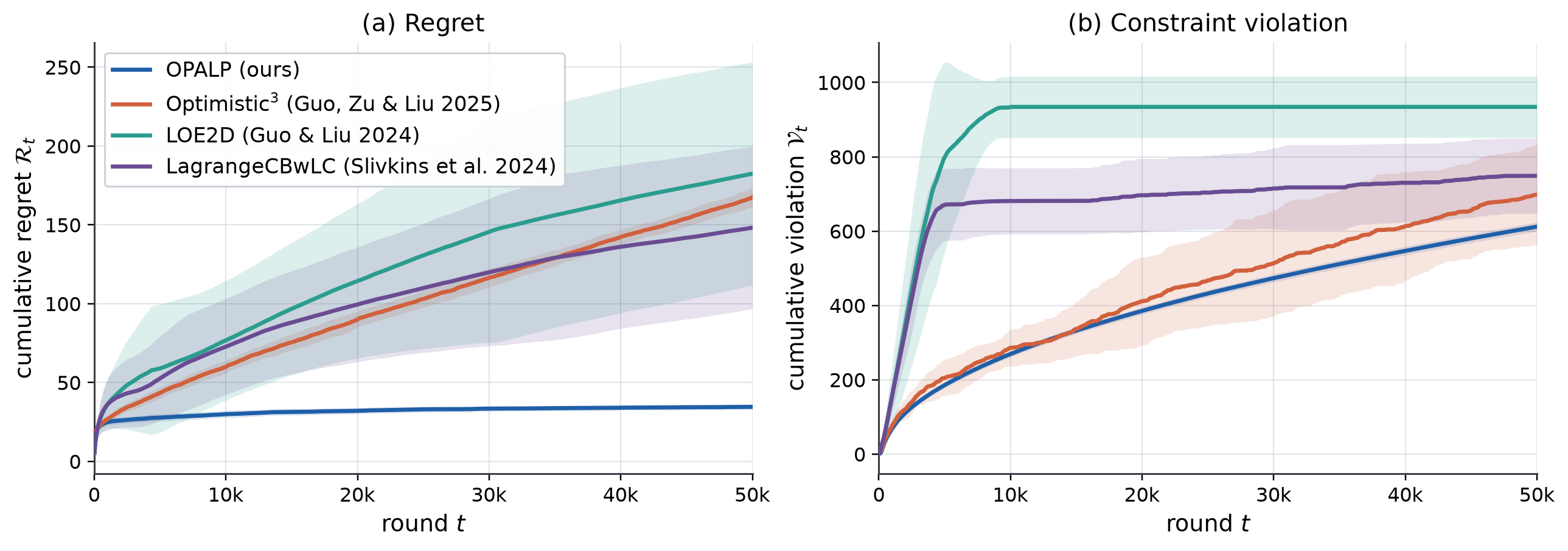}
    \caption{Cumulative regret (a) and cumulative constraint violation
    (b) of \textbf{OPALP} and three primal--dual
    baselines~\citep{guo_2025,guo_2024,slivkins2024contextualbanditspackingcovering}
    on synthetic data ($20$ contexts, $10$ arms; mean $\pm$ one
    standard deviation over $10$ runs).}
    \label{fig:opalp_results}
\end{figure}

\paragraph{Synthetic Data.}
We consider a setting with $20$ contexts and $10$ arms, with a randomly
generated context distribution. For each context--arm pair $(c,a)$, we
associate a Gaussian reward distribution with mean $r(c,a) \in [0,1]$
and a Gaussian cost distribution with mean $\psi(c,a) \in [-1,1]$,
both generated uniformly at random (noise level $\sigma = 0.5$);
instances are screened so that the general constraint is active at the
optimum. \Cref{fig:opalp_results}(a) shows that the regret of
\textbf{OPALP} flattens after an initial learning phase --- the
logarithmic regime of \cref{Thm:OPALP-Perf} --- whereas that of all
three baselines keeps growing at a $\sqrt{T}$ rate.
\Cref{fig:opalp_results}(b) reports the cumulative
violation;
all methods incur violations of the same order, with \textbf{OPALP}
attaining the smallest.

\begin{figure}[!ht]
    \centering
    \begin{subfigure}{0.45\textwidth}
        \centering
        \includegraphics[width=\linewidth]{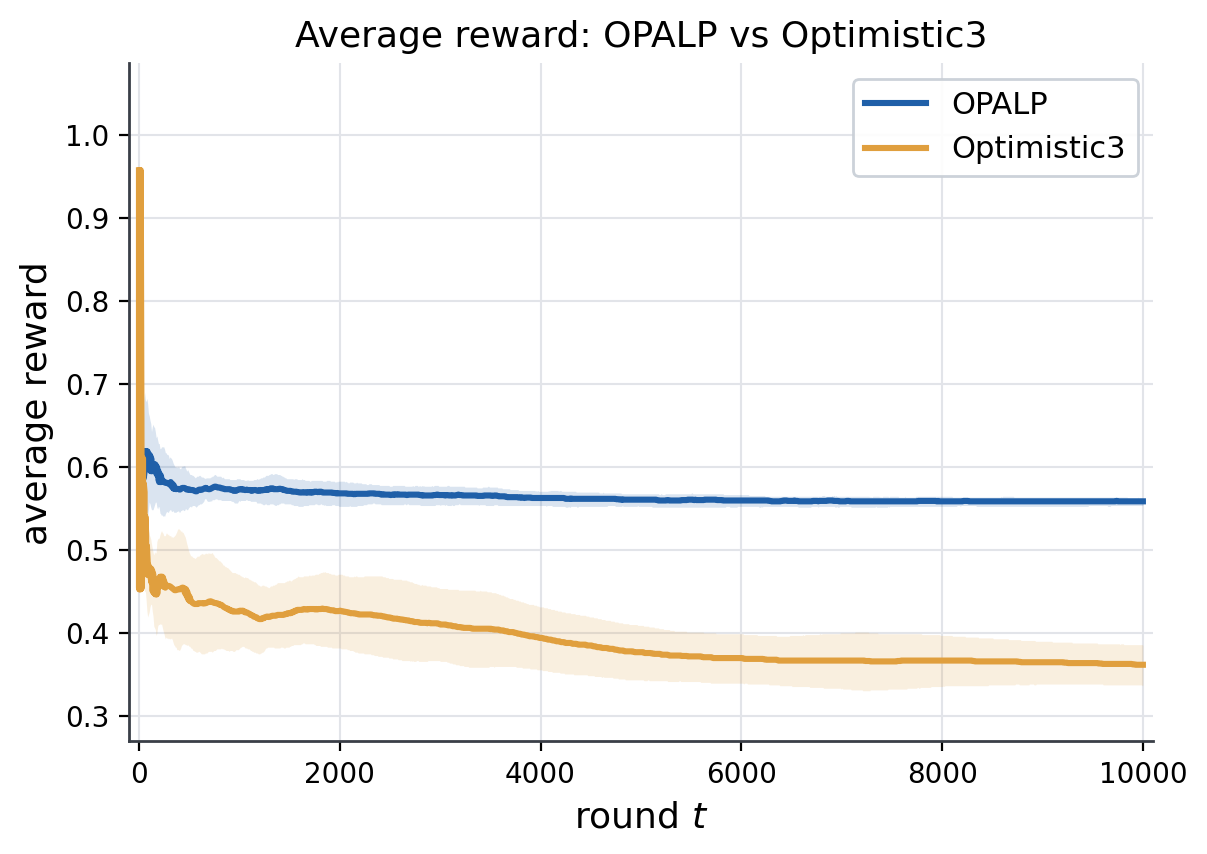}
        \caption{Average reward.}
        \label{fig:regretRWD}
    \end{subfigure}
    \hfill
    \begin{subfigure}{0.45\textwidth}
        \centering
        \includegraphics[width=\linewidth]{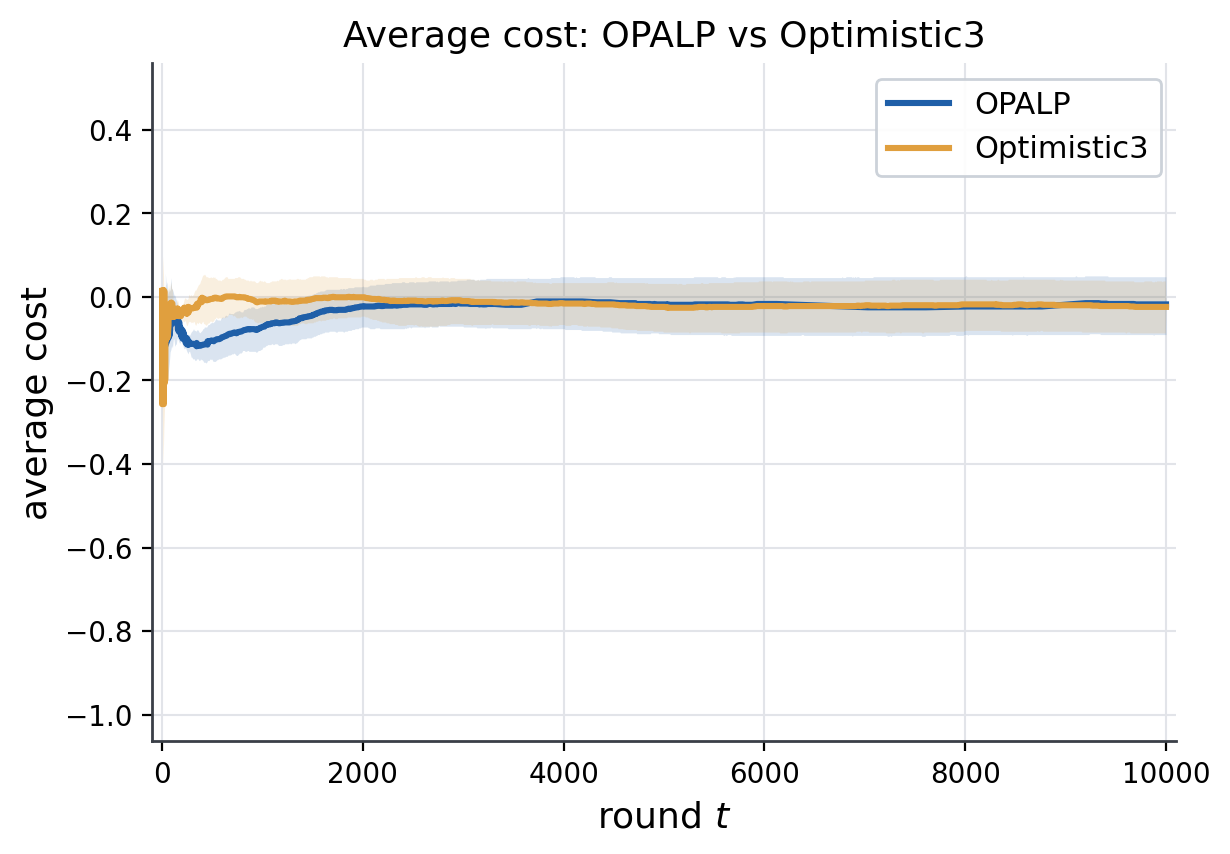}
        \caption{Average cost.}
        \label{fig:violationRWD}
    \end{subfigure}
    \caption{Average reward (a) and average cost (b) under
    \textbf{OPALP} and \textbf{Optimistic}$^{3}$ on MSLR-WEB30k (mean
    $\pm$ one standard deviation over $20$ trials).}
    \label{fig:opt3_opalp_results}
\end{figure}

\paragraph{Real-World Dataset.}
On real-world data we benchmark \textbf{OPALP} against
\textbf{Optimistic}$^{3}$, using the large-scale learning-to-rank
dataset Microsoft
MSLR-WEB30k~\citep{qin2013introducingletor40datasets}.
Following~\citet{guo_2025}, we adopt a similar general-constraint
setting, in which the reward $r(x,a)$ is the relevance score
(normalized to $[0,1]$) assigned to the recommended document for the
incoming user, and the cost $\psi(x,a)$ of each arm is drawn uniformly
at random from $[-0.5, 1]$ and remains fixed throughout each trial. We
employ gradient-boosted tree regression and the empirical mean to
estimate the reward and cost functions, respectively. Observations of
rewards and costs are perturbed by Gaussian noise $\cN(0, 0.05)$, and
the reported results are averaged over $20$ independent trials. As
shown in~\cref{fig:opt3_opalp_results}, \textbf{OPALP} attains a
higher average reward than \textbf{Optimistic}$^{3}$ at comparable
average cost; the early fluctuations correspond to the estimation
phase, during which both algorithms occasionally play infeasible
policies.

\FloatBarrier

\subsection{The Effect of $\Delta^\star$ on the Regret}
\label{sec:deltastar}
\begin{figure}[!ht]
    \centering
    \includegraphics[width=0.45\linewidth]{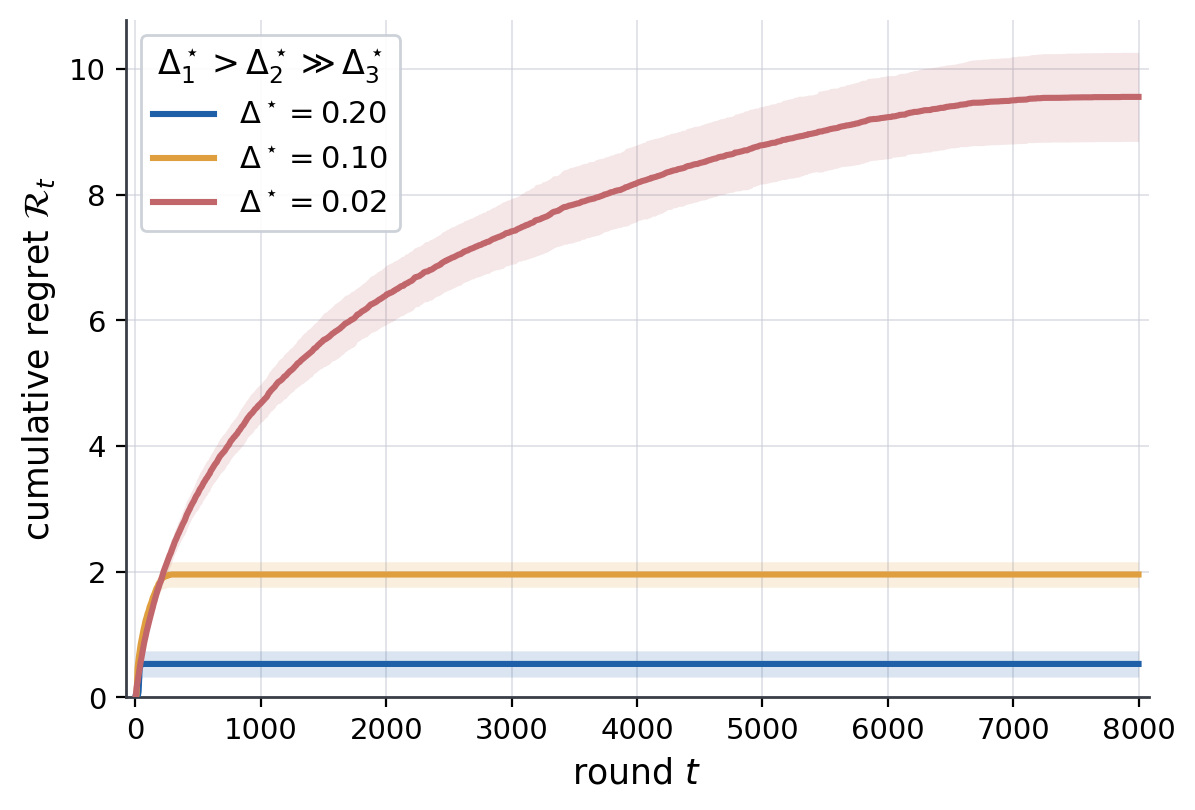}
    \caption{Cumulative regret of \textbf{OPALP} on instances of
    Example~1 with decreasing sub-optimality gap $\Delta^\star$ (mean
    $\pm$ one standard deviation over $30$ runs).}
    \label{fig:delta*}
\end{figure}

We assess the effect of $\Delta^\star$ on the regret using Example~1,
averaged over $30$ runs, varying the gap such that
$\Delta^\star_1 > \Delta^\star_2 \gg \Delta^\star_3$. As shown
in~\cref{fig:delta*}, the regret scales inversely with
$\Delta^\star$, at a rate consistent with the
$\cO(\log(T)/\Delta^\star)$ dependence of \cref{Thm:OPALP-Perf}, and
the flattening of the regret curve --- marking the identification of
$\cI^\star$ --- occurs later on smaller-gap instances. As
$\Delta^\star \to 0$, distinguishing optimal from sub-optimal active
sets becomes inherently difficult, and the regret behavior transitions
from the problem-dependent (logarithmic) regime to a worst-case
regime.

\FloatBarrier

\subsection{Unknown Context Distribution}
\label{sec:unknownpc}
\begin{figure}[!ht]
    \centering
    \includegraphics[width=\linewidth]{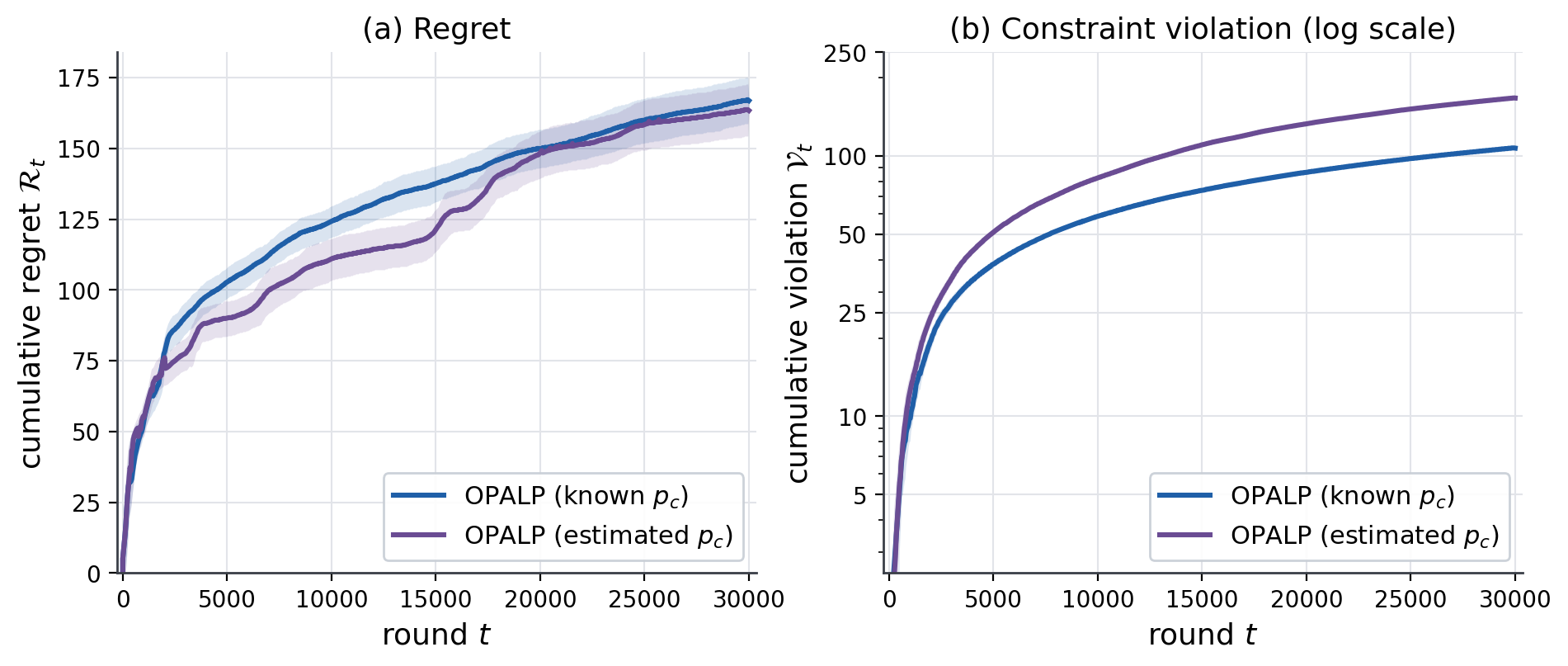}
    \caption{\textbf{Relaxing the known context distribution.}
    Cumulative regret (left) and constraint violation (right) for
    \textbf{OPALP} with known $p_c$ versus a variant that estimates
    $p_c$ directly through the weighted LP coefficients, on an
    instance with $10$ contexts and $5$ arms, averaged over $16$ runs
    (shaded: $\pm 1$ std). The regret curves coincide, while
    estimating $p_c$ incurs a modestly larger, but identically
    scaling, constraint violation.}
    \label{fig:unknown_pc}
\end{figure}

We provide empirical evidence that the assumption of a known
context distribution can be relaxed without affecting the regret.
Instead of plugging $p_c$ into the fluid LP, we estimate the weighted
coefficients $p_c\,r(c,a)$ and $p_c\,\psi(c,a)$ directly, forming a
UCB on the former and an LCB on the latter by propagating both the
empirical context-frequency uncertainty $\hat{p}_c \pm \delta_p$ and
the reward/cost uncertainty through the product; $p_c$ thus never
appears explicitly in the program. As shown
in~\cref{fig:unknown_pc}, the estimated-$p_c$ variant attains a regret
statistically indistinguishable from \textbf{OPALP} with known $p_c$,
while preserving the $\widetilde{\cO}(\sqrt{T})$ scaling of the
constraint violation; the additional uncertainty in $p_c$ surfaces
only as a slightly larger, but identically scaling, violation
constant.

\FloatBarrier

\subsection{Computational Complexity}
\label{sec:XPcomput}

\paragraph{Computational burden.}
We empirically compare the computational complexity of \textbf{OPALP}
with that of the recent method
\textbf{Optimistic}$^{3}$ of~\citet{guo_2025}. We fix the number of
arms at $\abs{\cA} = 10$ and vary the number of contexts
$\abs{\cC} \in \{10, 100, 500, 1000, 5000, 10000\}$, reporting the
average per-round runtime, in seconds, in~\cref{tab:Time_comparison}.
As the decision space grows, the per-round LP solve makes
\textbf{OPALP} significantly more expensive than the gradient-based
updates of \textbf{Optimistic}$^{3}$, motivating the lazy variant
evaluated next.

\begin{table}[!ht]
\centering
\begin{tabular}{lcccccc}
\toprule
Algorithm $\,\backslash\,\abs{\cC}$ & 10 & 100 & 500 & 1000 & 5000 & 10000 \\
\midrule
\textbf{OPALP}
& $5 \cdot 10^{-4}$ & $1.3 \cdot 10^{-3}$ & $1.1 \cdot 10^{-2}$
& $2.5 \cdot 10^{-2}$ & $0.5$ & $4$ \\
\textbf{Optimistic}$^{3}$
& $5 \cdot 10^{-4}$ & $7 \cdot 10^{-4}$ & $3 \cdot 10^{-3}$
& $8 \cdot 10^{-3}$ & $0.08$ & $0.2$ \\
\bottomrule
\end{tabular}
\caption{Average per-round runtime (in seconds) for \textbf{OPALP} and
\textbf{Optimistic}$^{3}$ across instances of varying size.}
\label{tab:Time_comparison}
\end{table}

\begin{figure}[!ht]
    \centering
    \includegraphics[width=\linewidth]{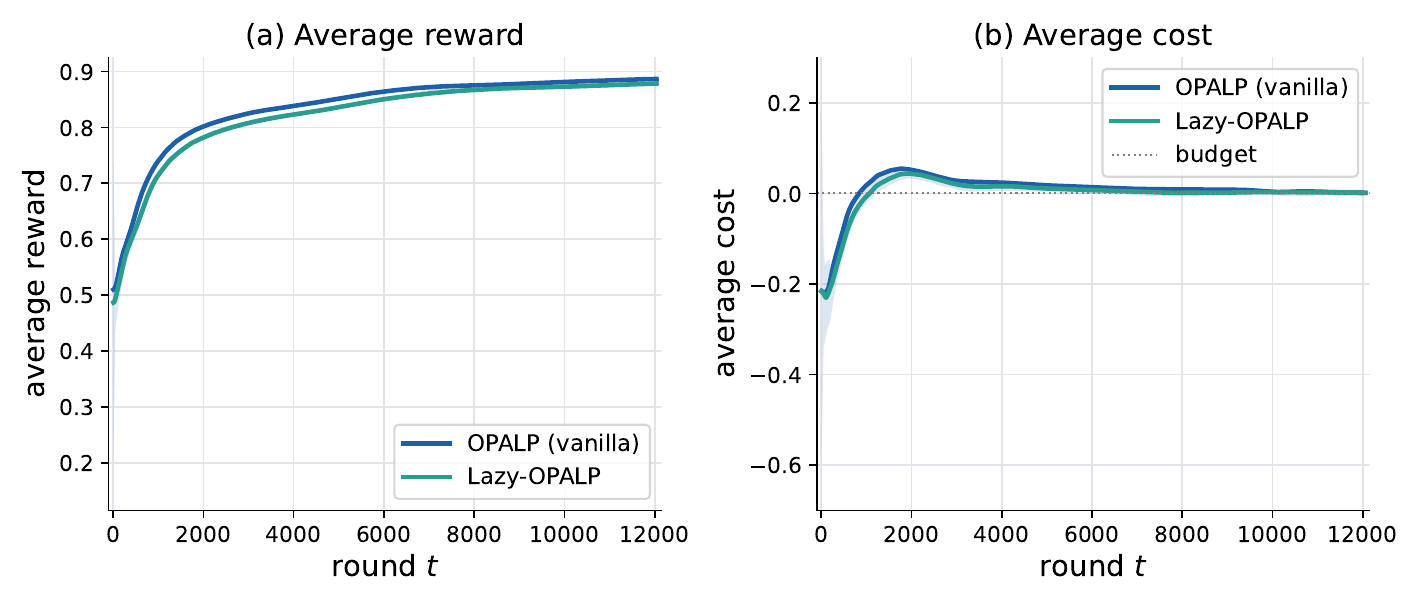}
    \caption{Average reward (a) and average cost (b) of \textbf{OPALP}
    and its lazy counterpart \textbf{Lazy-OPALP} ($20$ contexts, $10$
    arms; mean $\pm$ one standard deviation over $20$ runs).}
    \label{fig:lazy_opalp_results}
\end{figure}

\paragraph{Vanilla \textbf{OPALP} vs.\ \textbf{Lazy-OPALP}.}
As discussed in~\cref{sec:saving_computation},
\textbf{Lazy-OPALP} offers an attractive alternative to \textbf{OPALP}
for mitigating the computational burden: it re-solves the linear
program only when the estimation errors have shrunk significantly,
reducing the per-round cost while preserving performance. We compare
the two algorithms on an instance with $20$ contexts and $10$ arms,
using random Gaussian distributions and averaging over $20$ runs. As
shown in~\cref{fig:lazy_opalp_results}, we observe no significant
performance deterioration, consistent with the theoretical insights.
Larger synthetic instances and the MSLR-WEB30k dataset are considered
in~\cref{sec:XPcomput_additional}.

\FloatBarrier

\subsection{OPALP and Contextual Bandits with Knapsacks (CBwK)}
\label{sec:xbCBwk}
Following~\cref{sec:CBwk}, we instantiate \textbf{OPALP} in the CBwK
setting as described in the main text --- using a stopping time and
incorporating the budget into the cost samples --- with $20$ arms and
$10$ contexts. We consider budgets $B \in \{300, 500, 700, 900\}$ with
$T = 2000$ and average over $20$ runs. As reported
in~\cref{tab:cbwk_comparison}, \textbf{OPALP} achieves final
cumulative reward within $1$--$3\%$ of that of the algorithm
of~\citet{agrawal2016linearcontextualbanditsknapsacks}, which is
specifically designed for the CBwK setting --- despite \textbf{OPALP}
being a general-constraint method not tailored to knapsacks.

\begin{table}[!ht]
\centering
\begin{tabular}{lcccc}
\toprule
Algorithm $\,\backslash\,$ Budget & $300$ & $500$ & $700$ & $900$ \\
\midrule
\textbf{OPALP}
& $298.2$ & $484.7$ & $660.3$ & $838.9$ \\
\citet{agrawal2016linearcontextualbanditsknapsacks}
& $307.8$ & $489.6$ & $666.2$ & $840.0$ \\
\bottomrule
\end{tabular}
\caption{Final cumulative reward of \textbf{OPALP}
and~\citet{agrawal2016linearcontextualbanditsknapsacks} under the
vanilla CBwK setting for various initial budgets (average over $20$
runs, $T = 2000$).}
\label{tab:cbwk_comparison}
\end{table}
\FloatBarrier

\subsection{Additional Experiments on the Computational Cost}
\label{sec:XPcomput_additional}
This section complements~\cref{sec:XPcomput} in four directions: the
cost of one LP solve, \textbf{Lazy-OPALP} on larger synthetic
instances, \textbf{Lazy-OPALP} on real data, and the computational
cost of \textbf{Lazy-OPALP} against that of \textbf{Optimistic}$^{3}$.
Throughout, the per-round LP~\eqref{eq:optimistic-LP} is solved by the
sorting-based greedy procedure described at the end
of~\cref{sec:saving_computation}, and the algorithms under comparison
receive the same data and use the same estimators. Runtimes were
measured on a machine and with implementations different from those
of~\cref{tab:Time_comparison}, and are not directly comparable with
them.

\paragraph{Cost of one LP solve.}
\Cref{tab:lp_solve_time} reports the time of one solve
of~\eqref{eq:optimistic-LP} with $\abs{\cA} = 10$ (reward coefficients
uniform in $[0,1]$, cost coefficients uniform in $[-0.5,1]$, random
context distribution), for the sorting-based procedure and for a
general-purpose LP solver (HiGHS) on the same instances. Both return
the same optimal value, and the gap between them grows with the number
of contexts, from one to more than two orders of magnitude.

\begin{table}[!ht]
\centering
\small
\setlength{\tabcolsep}{4.5pt}
\begin{tabular}{lcccccc}
\toprule
Solver $\,\backslash\,\abs{\cC}$ & 10 & 100 & 500 & 1000 & 5000 & 10000 \\
\midrule
Sorting-based
& $1.9 \cdot 10^{-4}$ & $2.8 \cdot 10^{-4}$ & $7.3 \cdot 10^{-4}$
& $1.2 \cdot 10^{-3}$ & $5.5 \cdot 10^{-3}$ & $1.2 \cdot 10^{-2}$ \\
General-purpose
& $2.2 \cdot 10^{-3}$ & $4.9 \cdot 10^{-3}$ & $3.0 \cdot 10^{-2}$
& $8.3 \cdot 10^{-2}$ & $1.9$ & $4.6$ \\
\bottomrule
\end{tabular}
\caption{Time (in seconds) of one solve of the per-round
LP~\eqref{eq:optimistic-LP} with $\abs{\cA} = 10$.}
\label{tab:lp_solve_time}
\end{table}

\paragraph{Lazy-OPALP on larger synthetic instances.}
Instances are generated as in~\cref{sec:VSexp3} (random context
distribution, Gaussian rewards and costs, noise level $\sigma = 0.5$,
empirical means with confidence widths), with $\abs{\cA} = 10$ and
$\abs{\cC} \in \{20, 200, 1000\}$. Cost means are drawn uniformly in
$[-0.5, 1]$, as in the real-world experiment, rather than in
$[-1, 1]$: with the latter range, the expected cost of the
reward-greedy policy concentrates around $0$ as $\abs{\cC}$ grows and
the constraint becomes nearly inactive. \Cref{tab:lazy_synthetic}
reports the number of LP solves, the total time spent in LP solves, and
the average reward and cost for $T = 2 \cdot 10^{5}$.
\textbf{Lazy-OPALP} solves the LP in fewer than $0.2\%$ of the rounds,
far below the worst-case count
$\abs{\cC}\,\abs{\cA} \log_{\sqrt{2}}(2T)$
of~\cref{sec:saving_computation}. Its average reward is about $1\%$
below that of \textbf{OPALP} and its average cost within $0.01$ of it;
the ratio of the average regrets of the two algorithms is $1.48$,
$1.09$ and $1.02$ for the three sizes, consistent with guarantees that
are preserved up to constant factors (\cref{sec:saving_computation}).
For $\abs{\cC} = 20$, where the regret of \textbf{OPALP} is the
smallest, the two regrets differ by about $1{,}000$ in each run, and
their ratio ranges from $1.35$ to $2.70$ across runs. At this horizon,
both algorithms are still in their learning phase on the two larger
instances ($20$ samples per context--action pair for
$\abs{\cC} = 1000$), hence the lower rewards. Between two solves, a
round only samples from the stored policy, updates one empirical mean
and tests the update rule on the pair whose width has changed, at a
cost independent of $\abs{\cC}$. Over $T = 10^{7}$ rounds with
$\abs{\cC} = 1000$, \textbf{Lazy-OPALP} performs about $1{,}200$
solves, i.e., $1.9$ seconds of LP time in total.

\begin{table}[!ht]
\centering
\begin{tabular}{lcccc}
\toprule
$\abs{\cC} \times \abs{\cA}$ & LP solves & Total LP time (s) & Average reward & Average cost \\
\midrule
$20 \times 10$   & $200{,}000$ / $253$ & $61$ / $0.07$  & $0.897$ / $0.892$ & $0.063$ / $0.071$ \\
$200 \times 10$  & $200{,}000$ / $390$ & $87$ / $0.15$  & $0.792$ / $0.783$ & $0.081$ / $0.082$ \\
$1000 \times 10$ & $200{,}000$ / $265$ & $143$ / $0.19$ & $0.610$ / $0.604$ & $-0.015$ / $-0.008$ \\
\bottomrule
\end{tabular}
\caption{\textbf{OPALP} / \textbf{Lazy-OPALP} on synthetic instances of
increasing size ($T = 2 \cdot 10^{5}$; average over $3$ runs).}
\label{tab:lazy_synthetic}
\end{table}

\paragraph{Lazy-OPALP on real data.}
We finally compare the two algorithms on MSLR-WEB30k with the protocol
of~\cref{sec:VSexp3}: contexts are queries, arriving uniformly at
random; arms are candidate documents; the reward is the normalized
relevance of the recommended document; each arm has a cost drawn
uniformly in $[-0.5, 1]$ and fixed during the trial; observations are
perturbed by Gaussian noise of standard deviation $0.05$. We use $85$
queries of the first fold with $20$ documents each, drawn at random
among the documents of the query at each trial ($1{,}700$
context--action pairs), and two horizons: $T = 10^{4}$ ($20$ trials)
and $T = 10^{5}$ ($10$ trials). The reward is estimated by
gradient-boosted regression trees on the $136$ query--document
features, refitted each time the number of observations has grown by
$25\%$, with an optimistic bonus $\beta / \sqrt{n_t(c,a) + 1}$, where
$n_t(c,a)$ is the number of pulls of the pair; the cost of an arm is
estimated by its empirical mean minus $\beta / \sqrt{n_t(a)}$, where
$n_t(a)$ is the number of pulls of the arm; and
$\beta = 0.05 \sqrt{2 \log(\abs{\cC}\,\abs{\cA}\,T)}$. The width of a
pair, used by the update rule of \textbf{Lazy-OPALP}, is the larger of
these two bonuses; at each round, the rule is tested on the pairs whose
width has changed, namely those of the arm just played.

\begin{figure}[!ht]
    \centering
    \includegraphics[width=\linewidth]{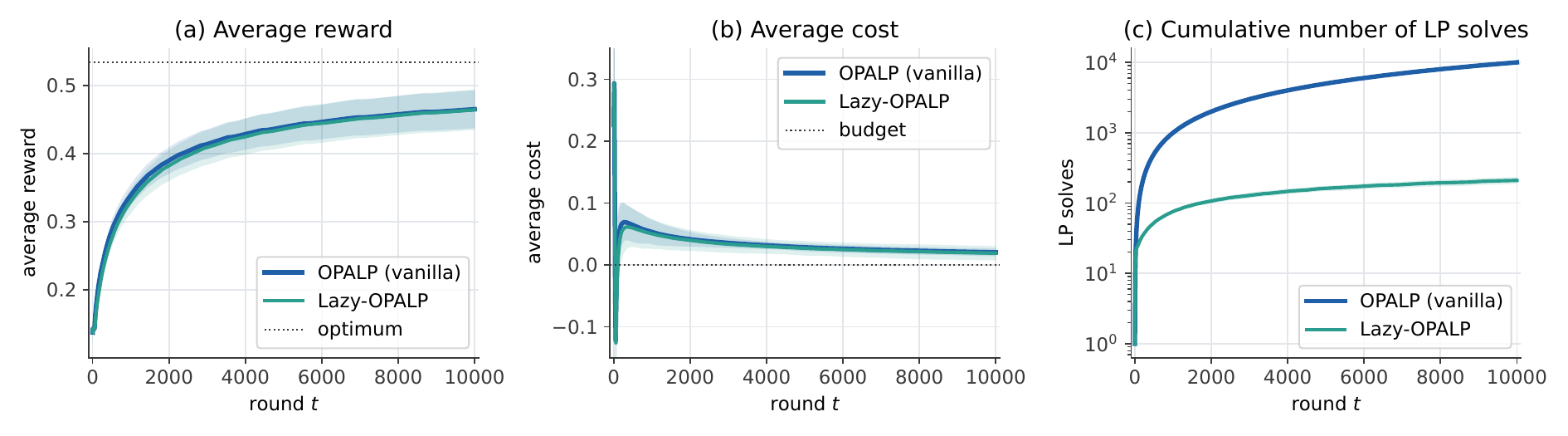}
    \caption{Average reward (a), average cost (b) and cumulative number
    of LP solves (c) of \textbf{OPALP} and \textbf{Lazy-OPALP} on
    MSLR-WEB30k ($85$ queries, $20$ documents per query, $T = 10^{4}$;
    mean $\pm$ one standard deviation over $20$ trials).}
    \label{fig:mslr_lazy_opalp}
\end{figure}

As shown in~\cref{fig:mslr_lazy_opalp} and~\cref{tab:mslr_lazy_opalp},
\textbf{Lazy-OPALP} matches the average reward and the average cost of
\textbf{OPALP} at both horizons, up to $0.003$ (paired differences in
average reward: $0.001 \pm 0.013$ for $T = 10^{4}$ and
$0.003 \pm 0.004$ for $T = 10^{5}$; in average cost:
$-0.001 \pm 0.005$ and $0.000 \pm 0.001$), while solving the LP $210$
times instead of $10{,}000$ and $443$ times instead of $100{,}000$. One
solve takes $0.4$ to $0.5$ milliseconds for both algorithms, which
solve LPs of the same size, so that the total LP time follows the
number of solves. For $T = 10^{4}$, the running time is dominated by
the refits of the regression model, a cost shared by any method relying
on this oracle: the LP accounts for $15\%$ of the running time of
\textbf{OPALP} and for $0.4\%$ of that of \textbf{Lazy-OPALP}. The
number of refits grows logarithmically with $T$ ($24$ for
$T = 10^{4}$, $34$ for $T = 10^{5}$), whereas \textbf{OPALP} solves one
LP per round: for $T = 10^{5}$, the LP represents half of the running
time of \textbf{OPALP}, and \textbf{Lazy-OPALP} halves the total
running time.

\begin{table}[!ht]
\centering
\small
\setlength{\tabcolsep}{3.5pt}
\begin{tabular}{lcccccc}
\toprule
Algorithm & LP solves & LP time (s) & Model refits (s) & Total time (s) & Avg.\ reward & Avg.\ cost \\
\midrule
\multicolumn{7}{l}{$T = 10^{4}$ ($20$ trials)} \\
\textbf{OPALP}      & $10{,}000$   & $3.80$ & $21.6$ & $25.6$ & $0.465 \pm 0.028$ & $0.020 \pm 0.006$ \\
\textbf{Lazy-OPALP} & $210 \pm 23$ & $0.09$ & $21.8$ & $22.0$ & $0.464 \pm 0.030$ & $0.019 \pm 0.011$ \\
\midrule
\multicolumn{7}{l}{$T = 10^{5}$ ($10$ trials)} \\
\textbf{OPALP}      & $100{,}000$  & $46.2$ & $44.8$ & $93.4$ & $0.523 \pm 0.017$ & $0.005 \pm 0.008$ \\
\textbf{Lazy-OPALP} & $443 \pm 30$ & $0.21$ & $43.7$ & $45.0$ & $0.520 \pm 0.017$ & $0.005 \pm 0.010$ \\
\bottomrule
\end{tabular}
\caption{\textbf{OPALP} and \textbf{Lazy-OPALP} on MSLR-WEB30k ($85$
queries, $20$ documents per query; mean $\pm$ one standard deviation
over the trials). The three times are totals over a run: time spent in
LP solves, time spent refitting the regression model, and running time.
The value of the benchmark problem is $0.534 \pm 0.038$ on the
instances of the first block and $0.548 \pm 0.013$ on those of the
second.}
\label{tab:mslr_lazy_opalp}
\end{table}

\FloatBarrier

\paragraph{Lazy-OPALP versus Optimistic$^{3}$.}
\Cref{tab:Time_comparison} compares \textbf{Optimistic}$^{3}$ with the
vanilla version of \textbf{OPALP}; we complete it with
\textbf{Lazy-OPALP}. \textbf{Optimistic}$^{3}$ solves no linear
program, but it updates its policy and its dual variable at every
round, whereas the policy of \textbf{Lazy-OPALP} changes only when the
LP is re-solved. As specified, both algorithms also go through all
context--action pairs at every round: \textbf{Optimistic}$^{3}$ because
its dual update involves the expected optimistic cost of the current
policy over the known context distribution \citep[Section~4; see also
Remark~5.8]{guo_2025}, and \textbf{Lazy-OPALP} because the test of its
update rule bears on the widths of all pairs
(\cref{sec:saving_computation}). When the estimators are count-based,
as on the synthetic instances, neither pass is needed: a single row of
the policy of \textbf{Optimistic}$^{3}$ and a single estimate change at
each round, so that its expectation can be maintained incrementally,
and the test of \textbf{Lazy-OPALP} only involves the pair whose width
has changed. \Cref{tab:opt3_vs_lazy} compares the two algorithms in
both versions, all implemented in the same vectorized simulator, on the
synthetic instances of~\cref{tab:lazy_synthetic} and on a larger one:
it reports the number of policy updates, the time spent in the updates
and the total running time. \textbf{Optimistic}$^{3}$ stores its policy
as a table over contexts, whose row for the observed context is updated
at each round, and is run with $\alpha = 2$, the smallest value allowed
by its analysis; this parameter does not affect its running time. This
comparison concerns computation only: the statistical performance of
\textbf{OPALP} and \textbf{Optimistic}$^{3}$ is compared
in~\cref{sec:VSexp3}, where the latter is tuned.

\textbf{Lazy-OPALP} updates its policy about $500$ to $2{,}700$ times
less often than \textbf{Optimistic}$^{3}$. Without the pass, its total
running time is $1.1$ to $1.4$ seconds at every size, against $2.9$ to
$3.0$ seconds, and its LP solves take $0.06$ to $0.22$ second, against
$1.6$ to $1.7$ seconds for the updates of \textbf{Optimistic}$^{3}$.
With one pass per round, the running time of both algorithms grows with
the number of contexts, and \textbf{Lazy-OPALP} remains the faster of
the two. On the MSLR-WEB30k instances of~\cref{tab:mslr_lazy_opalp},
where \textbf{Optimistic}$^{3}$ recomputes its expectation at every
round, it spends $0.08$ and $0.73$ second in its updates for
$T = 10^{4}$ and $T = 10^{5}$, and \textbf{Lazy-OPALP} $0.09$ and
$0.21$ second in LP solves; the running time of both is dominated by
the refits of the regression model.

\begin{table}[!ht]
\centering
\small
\setlength{\tabcolsep}{5pt}
\begin{tabular}{lccccc}
\toprule
 & & \multicolumn{2}{c}{No pass over the pairs} & \multicolumn{2}{c}{One pass per round} \\
\cmidrule(lr){3-4} \cmidrule(lr){5-6}
Instance & Policy updates & Updates (s) & Total (s) & Updates (s) & Total (s) \\
\midrule
$20 \times 10$    & $200{,}000$ / $253$ & $1.65$ / $0.06$ & $2.9$ / $1.1$ & $1.29$ / $0.41$   & $2.5$ / $1.6$ \\
$200 \times 10$   & $200{,}000$ / $390$ & $1.67$ / $0.12$ & $3.0$ / $1.2$ & $1.55$ / $0.73$   & $2.8$ / $1.9$ \\
$1000 \times 10$  & $200{,}000$ / $265$ & $1.64$ / $0.16$ & $2.9$ / $1.3$ & $2.53$ / $1.41$   & $3.9$ / $2.7$ \\
$10000 \times 10$ & $200{,}000$ / $74$  & $1.68$ / $0.22$ & $3.0$ / $1.4$ & $23.26$ / $18.22$ & $26.9$ / $22.4$ \\
\bottomrule
\end{tabular}
\caption{\textbf{Optimistic}$^{3}$ / \textbf{Lazy-OPALP} on synthetic
instances ($T = 2 \cdot 10^{5}$, $3$ runs; timings from an execution
separate from that of~\cref{tab:lazy_synthetic}): number of policy
updates, time spent in the updates and total running time, when no pass
over the context--action pairs is made (count-based estimators) and
when one pass is made at every round (as specified). Time in the
updates: policy and dual updates of \textbf{Optimistic}$^{3}$; LP
solves of \textbf{Lazy-OPALP}, together with the tests of its update
rule when one pass is made per round (without the pass, the test bears
on a single pair and is counted in the total).}
\label{tab:opt3_vs_lazy}
\end{table}
\FloatBarrier

These experiments also clarify how \textbf{Lazy-OPALP} is meant to be
used. Its policy is a stored table that changes only when the LP is
re-solved: in between, serving a round is a table lookup, and the LP
can be re-solved offline, for instance together with the periodic
retraining of the regression model.
\FloatBarrier

\end{document}